\documentclass[letterpaper]{article}
\usepackage{aaai2027}
\usepackage[hyphens]{url}
\usepackage{graphicx}
\usepackage{pdfpages}
\usepackage{natbib}
\usepackage{caption}
\usepackage{algorithm}
\usepackage{algorithmic}

\usepackage{amsmath,amssymb,amsthm}
\usepackage{booktabs}

\pdftrailerid{}

\newtheorem{theorem}{Theorem}

\newtheorem{corollary}{Corollary}
\newtheorem{proposition}{Proposition}

\newcommand{\KLd}[2]{\mathrm{KL}\!\left(#1\,\middle\|\,#2\right)}
\newcommand{\Fcal}{\mathcal{F}}
\newcommand{\Ccal}{\mathcal{C}}

\newcommand{\Acal}{\mathcal{A}}
\newcommand{\Dcal}{\mathfrak{D}}

\newcommand{\Rhel}{\mathcal{R}_{\mathrm{H}}}
\newcommand{\Rfac}{\mathcal{R}_{\mathrm{fac}}}
\newcommand{\Dhel}{\mathfrak{D}^{\mathrm{H}}}
\newcommand{\Dfac}{\mathfrak{D}^{\mathrm{fac}}}
\newcommand{\Scal}{\mathcal{S}}

\title{Optimality Diagnostics for Corrected Diffusion and Flow Models}
\author{Jialin Li\textsuperscript{1}, Zhuo Zhang\textsuperscript{1}\thanks{Corresponding authors.},
Guipeng Lan\textsuperscript{1}, Yue Cao\textsuperscript{1},
Shuai Xiao\textsuperscript{1}\footnotemark[1], Jiachen Yang\textsuperscript{1}}
\affiliations{
\textsuperscript{1}School of Electrical and Information Engineering, Tianjin University, Tianjin, China\\
lijialin\_3737@tju.edu.cn, z\_zhuo@tju.edu.cn, xs611@tju.edu.cn
}

\begin{document}
\maketitle
\begin{abstract}
Diffusion and flow models generate data through stochastic or deterministic transport. Guidance and projection
modify this transport to satisfy constraints, but terminal success does not show whether the modified process is
optimal for its induced endpoint distribution. We address how to test this own endpoint optimality in high
dimensions without reconstructing the unknown optimal bridge or flow. Our trajectory based framework computes
Hellinger endpoint factorization residuals for dominated stochastic laws, log ratio residuals for equivalent
transitions, and action duality gaps from deterministic velocities. We prove exactness of the Hellinger test,
derive the equivalent law log ratio test, and establish local, bounded global, and finite sample Gaussian
comparisons to the true defect. We also show convergence of scaled stochastic
defects to deterministic action defects as noise vanishes. Gaussian
experiments recover exact defects through dimension 1024 with 1.08 percent mean absolute relative error. Frozen
selection lowers ImageNet FID relative to relaxed correction
by 42.7 percent for inpainting and 21.7 percent for fourfold super resolution, and gives nondominated nonfull SD3
corrections on three tasks at 1024 pixels.
\end{abstract}

\section{Introduction}
\label{sec:intro}
Diffusion and flow models transport a simple source law through stochastic denoising or continuous deterministic
dynamics \citep{ho2020ddpm,song2021scoresde,karras2022edm,lipman2023flow,albergo2023flows,liu2023rectified,
albergo2025interpolants}. Practical samplers use semantic guidance
\citep{dhariwal2021guidance,ho2022cfg,bansal2023universal,song2023lossguided}, posterior updates
\citep{kawar2022ddrm,wang2023ddnm,chung2023dps,song2023pigdm,optcov2024}, reward controls
\citep{singhal2025fksteering}, or projection \citep{christopher2024projected}. Such corrections improve terminal
constraints but can alter the full path, control cost, and conditional diversity. Endpoint success therefore
does not establish minimum cost transport for the distribution that the correction produces.

\begin{figure*}[t]
\centering
\includegraphics[width=\textwidth]{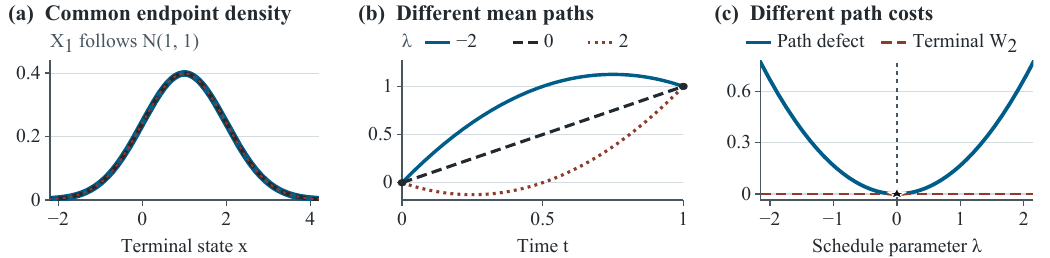}
\caption{Identical endpoint laws can conceal different path costs. Every control
$dX_t=[1+\lambda(2t-1)]dt+dW_t$ gives $P_1^\lambda=\mathcal N(1,1)$, but only $\lambda=0$ is entropy minimizing.
The exact own endpoint defect is $\Delta_{\mathrm{opt}}=\KLd{P^\lambda}{P^0}=\lambda^2/6$.}
\label{fig:sameendpointmotivation}
\end{figure*}

Schr\"odinger bridges and dynamic optimal transport identify minimum cost stochastic and deterministic paths
between specified endpoints \citep{leonard2014survey,chen2016sbcontrol,benamou2000dynamic,li2026geometrically}.
Neural bridge solvers inherit this setting
\citep{debortoli2021dsb,liu2023i2sb,shi2023dsbm,kim2024unsb,kim2026unifiedbridge}, whereas correction induces an
unknown terminal law. We call minimum cost transport among all paths with these induced endpoints the
\emph{own endpoint optimum}. Figure~\ref{fig:sameendpointmotivation} shows why terminal evaluation is insufficient:
every control has the same endpoint law, but its intermediate path and exact defect differ. This leads to our
central question:
\emph{How can one determine, across positive and zero noise, whether a recorded correction is the minimum cost
transport for the endpoints that it induces?}

We index the dynamics by noise intensity $\tau\geq0$. For $\tau>0$, own endpoint optimality holds exactly when the
path density ratio factorizes into nonnegative initial and terminal terms. Its logarithmic potential, when the
terminal factor is positive, satisfies a viscous
Hamilton Jacobi Bellman equation, and the scaled entropy defect is a squared drift gap. At $\tau=0$, dynamic
transport duality yields the inviscid equation and action defect. Proposition~\ref{prop:zero-noise} proves that the
scaled stochastic defect converges to this deterministic defect under variational convergence and recovery. The
same optimality question thus covers a stochastic sampler, its probability flow ordinary differential equation,
and intermediate noise levels.

Because the exact defect contains an unknown own endpoint optimum, we derive two computable diagnostics. At
positive noise, a Hellinger residual tests nonnegative endpoint factorization under domination. When candidate and
reference path laws are equivalent, a log ratio regression gives a computable corollary; both recover the local
second order defect, while bounded likelihood oscillation provides sufficient conditions for globally valid
ordering. At zero
noise, a learned potential supplies the action duality gap and Hamilton Jacobi Bellman violations.
Algorithm~\ref{alg:selector} first enforces a fixed constraint tolerance and then minimizes the normalized path
diagnostic, using recorded transitions or velocities instead of training a separate bridge.

Gaussian experiments recover exact defects through dimension 1024 with mean relative error $1.08$ percent. On one
frozen SiT ImageNet 256 backbone, policywise small noise fits have orders from $1.87$ to $1.94$, and frozen
selection lowers FID over relaxed correction by 42.7 percent for inpainting and 21.7 percent for super resolution.
On SD3 Medium at 1024 pixels, it selects nonfull corrections that remain feasible and nondominated in quality and
constraint error. On stochastic EDM2 ImageNet 512, equal strength schedules show no significant terminal metric
differences after Holm correction, yet early guidance has 88 fold and 1191 fold lower path diagnostics than uniform
and late guidance.

Our contributions are as follows.
\begin{itemize}
\item We define own endpoint optimality for stochastic diffusion and deterministic flow corrections, derive their
viscous and inviscid conditions, and prove convergence from the scaled entropy defect to the zero noise action
defect.
\item We establish an exact conditional Hellinger factorization test under domination, an equivalent law log ratio
corollary, local and bounded global comparisons, and simultaneous finite sample confidence bounds for Gaussian
transitions, together with a computable action duality test for deterministic flows.
\item We calibrate through dimension 1024 and the zero noise limit, then test frozen selection on SiT and SD3 and
path discrimination on stochastic EDM2 ImageNet 512.
\end{itemize}

\section{Related Work}
\label{sec:related}
Schr\"odinger bridges formulate stochastic transport as relative entropy minimization and connect entropic
optimal transport with stochastic control \citep{schrodinger1932,daipra1991control,leonard2014survey,
chen2016sbcontrol}. Their endpoint density factorization follows from information projection, and their drift
representation follows from the Doob transform
\citep{csiszar1975iprojection,follmer1988random,doob1984potential}. Neural solvers estimate bridge drifts,
scores, or couplings
\citep{wang2021deepbridge,debortoli2021dsb,chen2022fbsde,chen2023provablesb,liu2023i2sb,shi2023dsbm,
tong2024sf2m}. Soft endpoint penalties and reflected bridges extend the endpoint or state constraints
\citep{garg2024softsb,deng2024reflectedsb}. h Edit applies a Doob construction to image editing through an
approximate reverse bridge \citep{nguyen2025hedit}. We instead test whether a recorded correction is optimal for
the endpoint law that it induces.

Path space log variance trains forward and time reversed diffusions for a prescribed target by minimizing
$\operatorname{Var}_{\widetilde P}[\log(dP^u/dQ^v)]$ \citep{richter2024improvedsampling}. Our stochastic
diagnostic instead projects the candidate to reference log ratio onto all additive endpoint functions. Its zero set
is own endpoint entropy optimality, not equality of the two learned path laws, and raw variance may remain nonzero.

Score based diffusion admits stochastic and probability flow dynamics
\citep{song2021scoresde,karras2022edm,lu2022dpmsolver}. Flow matching, rectified flow, and stochastic interpolants
broaden this continuous time design space
\citep{lipman2023flow,albergo2023flows,liu2023rectified,tong2024cfm,albergo2025interpolants,ma2024sit,
holderrieth2025generator}. Dynamic optimal transport gives the action principle for deterministic trajectories
\citep{benamou2000dynamic}, while small noise limits connect Schr\"odinger problems to optimal transport
\citep{mikami2004zeronoise,leonard2012zeronoise}. The Unified Bridge Algorithm learns ODE and SDE bridges between
specified endpoints \citep{kim2026unifiedbridge}. HOTA jointly trains a velocity and Hamilton Jacobi Bellman
potential for prescribed endpoints and state cost \citep{buzun2026hota}. We keep the correction fixed and evaluate it
against the optimum for its induced endpoints. Optimal control methods that maximize a prescribed reward along a flow solve a distinct objective
\citep{wang2025ocflow}.

Semantic guidance uses classifier, classifier free, or general loss gradients
\citep{dhariwal2021guidance,ho2022cfg,bansal2023universal,song2023lossguided}. Inverse problem methods use
spectral restoration, null space correction, posterior gradients, or covariance approximations
\citep{kawar2022ddrm,wang2023ddnm,chung2023dps,song2023pigdm,optcov2024}. Projection directly enforces a
feasible set \citep{christopher2024projected}. Guidance can lose diversity or bias the distribution
\citep{wu2024guidancegmm,principles2025diffusion}. Reflected and mirror diffusion define constrained references
\citep{lou2023reflected,liu2023mirror,fishman2023constrained,deng2024reflectedsb,xie2024reflectedfm}. We compare
corrections under a common unconstrained reference and use the complete path rather than terminal quality.
Entropy based bridge scheduling allocates an inference grid instead of testing correction optimality
\citep{trentini2026entropy}.

\section{Preliminaries}
\label{sec:framework}
Let $f_t^\tau$ denote the reference drift at noise intensity $\tau\geq0$. We assume
$f^\tau\to f^0$ in the topology used for the zero noise limit. For $\tau>0$, the reference law $R^\tau$ and a
corrected law $P^{u,\tau}$ satisfy
\begin{equation}
\label{eq:stochastic-dynamics}
\begin{aligned}
dX_t&=f_t^\tau(X_t)dt+\sqrt\tau dW_t,\\
dX_t&=\bigl(f_t^\tau(X_t)+u_t(X_t)\bigr)dt+\sqrt\tau dW^u_t.
\end{aligned}
\end{equation}
Both start from $\mu_0$. We assume $P^{u,\tau}\ll R^\tau$ and finite relative entropy. The scaled stochastic
cost is
\begin{equation}
\label{eq:scaled-cost}
\Fcal_\tau(P)=\tau\KLd{P}{R^\tau}.
\end{equation}
At $\tau=0$, a path law is represented by a density and control pair $(\rho,u)$ satisfying
\begin{equation}
\label{eq:continuity}
\begin{aligned}
\partial_t\rho_t+\nabla\!\cdot\!\bigl((f_t^0+u_t)\rho_t\bigr)&=0,\\
\Acal(\rho,u)&=\frac12\int_0^1\!\int\rho_t\|u_t\|^2dxdt.
\end{aligned}
\end{equation}
The action is measured relative to the zero noise base velocity $f_t^0$. This convention covers a probability flow ordinary
differential equation and a flow matching velocity without assigning relative entropy to singular deterministic
path laws.

For either noise regime, a candidate determines its own terminal marginal $\mu_1^u$. Its comparator is the
minimum cost process among all admissible processes with endpoints $(\mu_0,\mu_1^u)$. We define the own endpoint
defect by
\begin{equation}
\label{eq:unified-defect}
\Dcal_\tau=
\begin{cases}
\Fcal_\tau(P^{u,\tau})-\inf_{P_0=\mu_0,P_1=\mu_1^u}\Fcal_\tau(P),&\tau>0,\\
\Acal(\rho,u)-\inf_{(\bar\rho,\bar u)}\Acal(\bar\rho,\bar u),&\tau=0,
\end{cases}
\end{equation}
where the second infimum uses Equation~\ref{eq:continuity} and the same endpoints. Thus $\Dcal_\tau=0$ asks
whether a correction is optimal for what it actually produces, not whether it maximizes a prescribed reward.

\section{Methods}
\label{sec:theory}
\subsection{Optimality across the noise continuum}
\begin{figure*}[!t]
\centering
\includegraphics[width=\textwidth]{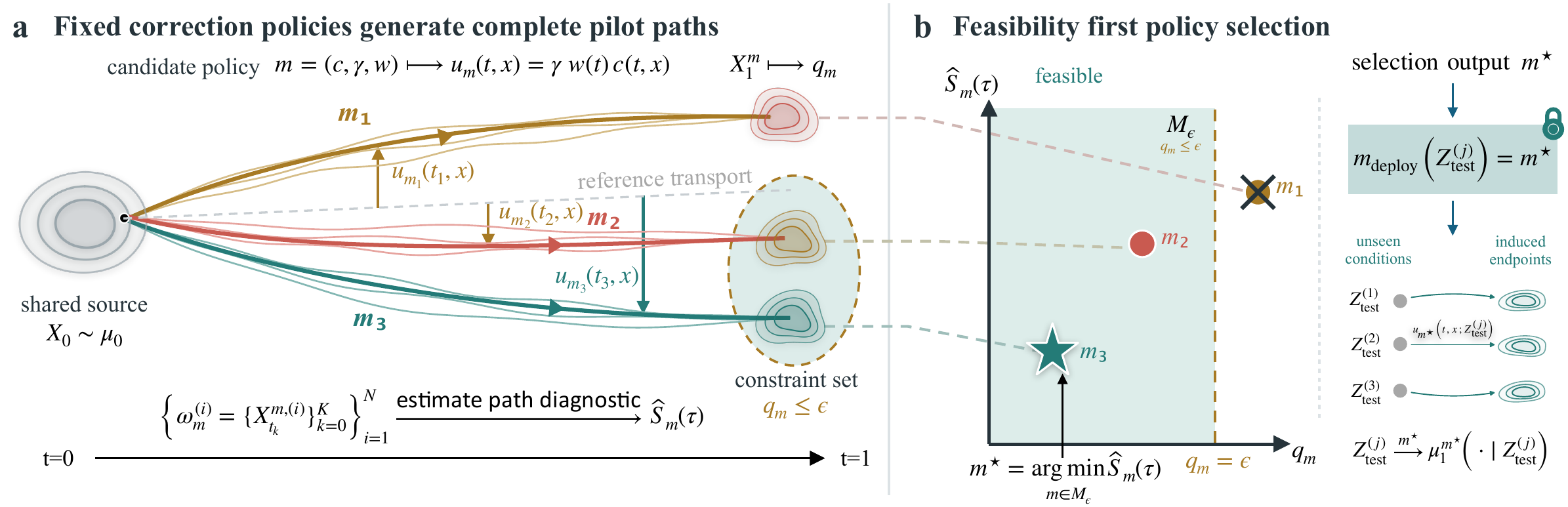}
\caption{Selecting a correction from paired pilot trajectories. (a) For each candidate $m$, recorded transitions or velocities give the path score $\widehat{\Scal}_m$, and endpoints give the constraint error $q_m$. (b) Among candidates with $q_m\leq\epsilon$, we freeze the one with the lowest score and apply it to unseen contexts without retuning or using test metrics.}
\label{fig:trajectory-selection}
\end{figure*}

For $\tau>0$, let $P_\tau^\star$ be the Schr\"odinger bridge with the same endpoints as $P^{u,\tau}$. For
$\tau=0$, let $(\rho^\star,u_0^\star)$ minimize Equation~\ref{eq:continuity} with the endpoints induced by
$(\rho,u)$. These criteria underlie the selection procedure in Figure~\ref{fig:trajectory-selection}.
The supplement gives the regularity and dual attainment assumptions.

\begin{theorem}[Unified own endpoint criterion]
\label{thm:unified}
For $\tau>0$ and $P^{u,\tau}\ll R^\tau$, the law $P^{u,\tau}$ is its own endpoint optimum if and only if there
are measurable nonnegative factors $f_\tau$ and $g_\tau$ such that
\begin{equation}
\label{eq:endpoint-factor}
\frac{dP^{u,\tau}}{dR^\tau}
=f_\tau(X_0)g_\tau(X_1).
\end{equation}
If the candidate and reference share their initial law and
$\Psi_\tau(t,x)=\mathbb E_{R^\tau}[g_\tau(X_1)\mid X_t=x]$ is positive and regular, let
$\phi_\tau=\tau\log\Psi_\tau$. Then
\begin{equation}
\label{eq:viscous-hjb}
u_\tau^\star=\nabla\phi_\tau,\qquad
\partial_t\phi_\tau+f_t^\tau\!\cdot\!\nabla\phi_\tau
+\frac12\|\nabla\phi_\tau\|^2+\frac\tau2\Delta\phi_\tau=0.
\end{equation}
For $\tau=0$, $(\rho,u)$ is its own endpoint optimum if and only if there is an attained dual potential
$\phi_0$ such that
\begin{equation}
\label{eq:inviscid-hjb}
\begin{aligned}
\partial_t\phi_0+f_t^0\!\cdot\!\nabla\phi_0
+\frac12\|\nabla\phi_0\|^2&\leq0,\\
u&=\nabla\phi_0\quad \rho_t(x)\,dx\,dt\text{ a.e.},
\end{aligned}
\end{equation}
with equality in the Hamilton Jacobi Bellman inequality on the transported support.
\end{theorem}

The positive noise statement combines classical information projection and the Doob drift representation
\citep{csiszar1975iprojection,follmer1988random,daipra1991control,chen2016sbcontrol}; our conditional own endpoint
form turns it into a test for a recorded correction. The zero noise statement is the equality condition in dynamic
transport duality. In both cases, the potentials are induced by candidate endpoints, unlike an external reward.

The theorem yields exact defects in both regimes. At positive noise, the Pythagorean identity and Girsanov formula
give
\begin{equation}
\label{eq:stochastic-defect}
\Dcal_\tau=\tau\KLd{P^{u,\tau}}{P_\tau^\star}
=\frac12\mathbb E_{P^{u,\tau}}\int_0^1
\|u_t-u_{\tau,t}^\star\|^2dt.
\end{equation}
For a dual optimum $\phi_0^\star$, define
$H_0\phi=\partial_t\phi+f_t^0\cdot\nabla\phi+\|\nabla\phi\|^2/2$. Dynamic duality gives the general identity
\begin{equation}
\label{eq:deterministic-defect}
\begin{aligned}
\Dcal_0
&=\frac12\int_0^1\!\int\rho_t
\|u_t-\nabla\phi_0^\star\|^2dxdt\\
&\quad+\int_0^1\!\int\rho_t[-H_0\phi_0^\star]dxdt.
\end{aligned}
\end{equation}
If the classical HJB equality holds on the candidate support, the second term vanishes and
$\Dcal_0=\frac12\int\rho_t\|u_t-u_t^\star\|^2dxdt$. In the general statement, the second term records HJB
complementary slackness and extends the identity to viscosity dual potentials.

\begin{proposition}[Zero noise convergence]
\label{prop:zero-noise}
Suppose the endpoint constrained functionals $\Fcal_\tau$ are equicoercive and converge to the dynamic action in
the variational sense. Assume the candidate endpoints converge, the constrained minima converge, and
$P^{u,\tau}$ is a recovery sequence for $(\rho,u)$. Then
\begin{equation}
\label{eq:zero-noise-limit}
\lim_{\tau\downarrow0}\Dcal_\tau=\Dcal_0.
\end{equation}
Equivalently, for the unscaled entropy notation
$\Delta_{\mathrm{opt},\tau}=\KLd{P^{u,\tau}}{P_\tau^\star}$,
$\tau\Delta_{\mathrm{opt},\tau}\to\Dcal_0$.
\end{proposition}

The proposition follows by subtracting the convergent constrained minimum from the recovery sequence value.
Equicoercivity controls the path laws, variational convergence identifies the deterministic action, and the
recovery sequence links a candidate correction across noise levels. These are the standard mechanisms in small
noise limits of Schr\"odinger problems \citep{mikami2004zeronoise,leonard2012zeronoise}.

\subsection{A computable stochastic diagnostic}
Equation~\ref{eq:stochastic-defect} contains the unknown own endpoint bridge drift. We instead test the endpoint
factorization in Equation~\ref{eq:endpoint-factor}. Let $Z$ collect static conditioning information such as a
class label, observation, and degradation operator. Write
$\overline R^\tau(dz,d\omega)=\nu(dz)R_z^\tau(d\omega)$ and define $\overline P^{u,\tau}$ analogously with the
same context law. Under $\overline P^{u,\tau}\ll\overline R^\tau$, set
$H=\sqrt{d\overline P^{u,\tau}/d\overline R^\tau}$ and define
\begin{equation}
\label{eq:hellinger-residual}
\begin{aligned}
\Ccal_Z&=\{\alpha(X_0,Z)\beta(X_1,Z):
\alpha,\beta\geq0,\ \alpha\beta\in L^2(\overline R^\tau)\},\\
\Rhel^Z&=\inf_{c\in\Ccal_Z}\mathbb E_{\overline R^\tau}(H-c)^2.
\end{aligned}
\end{equation}

\begin{theorem}[Conditional Hellinger factorization test]
\label{thm:factor-test}
Assume regular conditional laws, finite relative entropy, and that $\Ccal_Z$ is closed in
$L^2(\overline R^\tau)$. If the conditional own endpoint bridge is unique and admits measurable nonnegative
endpoint factors for almost every $z$, then $\Rhel^Z=0$ if and only if
$P_z^{u,\tau}=P_{\tau,z}^\star$ for $\nu$ almost every $z$.
\end{theorem}

Indeed, zero residual places the square root density in $\Ccal_Z$, so its square has the nonnegative factorization
in Equation~\ref{eq:endpoint-factor}; the converse takes square roots of the Schr\"odinger factors. Evaluation under
$\overline R^\tau$ keeps candidate zero density regions visible.

\begin{corollary}[Log residual under equivalent path laws]
\label{cor:log-factor-test}
Assume additionally $\overline P^{u,\tau}\sim\overline R^\tau$,
$L=\log(d\overline P^{u,\tau}/d\overline R^\tau)\in L^2(\overline P^{u,\tau})$, a closed additive endpoint space,
and square integrable logarithms of the optimal factors. With
$V_Z=\mathbb E[\operatorname{Var}(L\mid Z)]$, define
\begin{equation}
\label{eq:factorization-residual}
\Rfac^{Z}=\inf_{a,b}
\frac{\mathbb E_{\overline P^{u,\tau}}
[L-a(X_0,Z)-b(X_1,Z)]^2}{V_Z}
\end{equation}
vanishes if and only if $\Rhel^Z=0$, equivalently if and only if
$P_z^{u,\tau}=P_{\tau,z}^\star$ almost everywhere. The denominator is omitted when $V_Z=0$.
\end{corollary}

For local calibration, use $\Dhel_\tau=2\tau\Rhel^Z$ and
$\Dfac_\tau=\frac{\tau}{2}\inf_{a,b}\mathbb E_{\overline P^{u,\tau}}[L-a(X_0,Z)-b(X_1,Z)]^2$.
Per coordinate scores divide by $d_x$.

Equation~\ref{eq:factorization-residual} reduces to raw log variance only when $a$ and $b$ are constants. An
optimal bridge generally has nonconstant endpoint log factors, so raw variance can be positive when $\Rfac^Z=0$.
The two zeros test path law equality and own endpoint information projection, respectively
\citep{richter2024improvedsampling}.

\begin{theorem}[Global comparison and order preservation]
\label{thm:global-comparison}
Let $\mathcal S_Z=\{F=a(X_0,Z)+b(X_1,Z)\}$ contain context dependent constants and define
$X_F=F-L-\mathbb E_{\overline P^{u,\tau}}[F-L\mid Z]$.
Under conditional Schr\"odinger strong duality and attainment,
$\Dcal_\tau=\tau\inf_{F\in\mathcal S_Z}\mathbb E_{\nu}\log
\mathbb E_{P_z^{u,\tau}}e^{X_F}$. Let $F_2$ and $F_{\mathrm g}$ attain the quadratic and global objectives. If
$\|X_{F_2}\|_\infty,\|X_{F_{\mathrm g}}\|_\infty\leq B$, then
\begin{equation}
\begin{gathered}
\underline\gamma(B)\Dfac_\tau\leq\Dcal_\tau\leq\overline\gamma(B)\Dfac_\tau,\\
\underline\gamma(B)=\frac{2\log(B+e^{-B})}{B^2},
\qquad
\overline\gamma(B)=\frac{2(e^B-1-B)}{B^2},
\end{gathered}
\label{eq:global-comparison}
\end{equation}
where both coefficients equal one at $B=0$. Moreover,
$\overline\gamma(B_m)\Dfac_{\tau,m}<\underline\gamma(B_n)\Dfac_{\tau,n}$ implies
$\Dcal_{\tau,m}<\Dcal_{\tau,n}$. Under a common bound $B$, it is sufficient that
$\Dfac_{\tau,m}/\Dfac_{\tau,n}<\underline\gamma(B)/\overline\gamma(B)$.
\end{theorem}

A checkable sufficient condition is a uniform oscillation bound on
$\log(dP_z^{u,\tau}/dQ_{F,z})$ over an admissible endpoint potential class containing both optimizers. The
supplement gives the proof. A valid application supplies the population bound $B$ independently of the evaluation
paths.

For unbounded Gaussian transitions, the supplement instead proves a cross fitted finite sample theorem for the
global endpoint variational objective. Its simultaneous condition level intervals include control energy tails,
inner simulation, function class, optimization, and approximation errors. A pairwise ordering is statistically
resolved when the intervals separate. The independent evaluation size equals the number of conditions, while repeated paths reduce inner
error.

\begin{proposition}[Local defect equivalence]
\label{prop:local-equivalence}
Let $\overline P_\varepsilon\sim\overline R^\tau$ pass regularly through an own endpoint optimum
$\overline P_0$. Under quadratic mean differentiability, local KL and log expansions, and stable endpoint
projections, for fixed $\tau>0$,
\begin{equation}
\Dcal_\tau(\overline P_\varepsilon)
=\Dhel_\tau(\overline P_\varepsilon)+o(\varepsilon^2)
=\Dfac_\tau(\overline P_\varepsilon)+o(\varepsilon^2).
\end{equation}
\end{proposition}

Conditional endpoint matching makes the bridge score the additive endpoint projection of the candidate score.
The three quantities therefore share the displayed quadratic term. The Hellinger test is exact under domination;
the log test is exact under equivalence.

For a discrete Markov sampler with reference transitions $r_k$ and corrected transitions $p_k^u$, the required
path quantity is available without fitting a bridge:
\begin{equation}
\label{eq:discrete-logratio}
L(\omega,Z)=\sum_{k=0}^{K-1}\log
\frac{p_k^u(X_{k+1}\mid X_k,Z)}{r_k(X_{k+1}\mid X_k,Z)}.
\end{equation}
Reference paths and $H=\exp(L/2)$ estimate Equation~\ref{eq:hellinger-residual}; under equivalence, candidate paths
estimate Corollary~\ref{cor:log-factor-test} and the global variational objective by change of
measure. Theorem~\ref{thm:global-comparison} applies when a population oscillation bound is available.
Our Gaussian transitions are equivalent and provide $L$ in closed form, so their global comparison follows
the supplementary finite sample theorem. Singular transitions fail the domination check. The supplement proves
consistency and gives the finite sample construction.

\subsection{A computable deterministic diagnostic}
For deterministic trajectories, path likelihood ratios are unavailable but action duality remains computable.
The conditional potential $\phi_\theta(t,x,Z)$ may vary with the static context. For a potential that satisfies
$H_0\phi_\theta\leq0$ for almost every context, define
\begin{equation}
\label{eq:action-residual}
\widehat{\Dcal}_0(\theta)=\widehat{\Acal}(\rho,u)
-\left[\widehat{\mathbb E}_{\rho_1}\phi_\theta(1,X_1,Z)
-\widehat{\mathbb E}_{\rho_0}\phi_\theta(0,X_0,Z)\right].
\end{equation}
Weak duality makes this an upper bound on the empirical action defect, and it becomes exact when the learned
potential attains the dual optimum. In practice, we maximize the endpoint term while penalizing
$[H_0\phi_\theta]_+^2$ on trajectory and collocation points. We subtract a linear time slack equal to the largest
held out violation, which makes the reported potential feasible on the recorded collocation set. We report the
resulting primal dual gap together with HJB root mean square and maximum violations. We retain
$\widehat{\Dcal}_0/\widehat{\Acal}$ as a dimensionless zero test and use
$\widehat{\Scal}_0=\widehat{\Dcal}_0/d_x$ for selection. This matches the scaled stochastic defect rather than
renormalizing it by candidate action. The computation requires only a scalar potential network, not a second
generative flow.

Unlike HOTA, Equation~\ref{eq:action-residual} leaves the generator and correction fixed and fits only the dual
witness for their induced endpoint gap \citep{buzun2026hota}. The held out Hamilton Jacobi Bellman residual
validates this witness rather than training the deployed correction.

\begin{algorithm}[tb]
\caption{Path Diagnostic Correction Selection}
\label{alg:selector}
\textbf{Input}: candidates $\{m\}$, noise $\tau$, contexts $Z$, recorded trajectories, tolerance $\epsilon$\\
\textbf{Output}: frozen correction $m^\star$
\begin{algorithmic}[1]
\FOR{each candidate $m$}
\STATE Compute $q_m$ and retain the candidate only if $q_m\leq\epsilon$.
\IF{$\tau>0$}
\STATE $L_m\leftarrow\sum_k\log[p_{m,k}(X_{k+1}\mid X_k,Z)/r_k(X_{k+1}\mid X_k,Z)]$.
\STATE Apply the Hellinger zero test under domination.
\STATE Under equivalence, cross fit endpoint potentials and evaluate the global ranking intervals.
\STATE Rank only separated global intervals; retain the local residual as a zero test.
\ELSE
\STATE Fit $\phi_m(t,x,Z)$ and enforce held out Hamilton Jacobi Bellman feasibility.
\STATE Evaluate Equation~\ref{eq:action-residual} and set
$\widehat{\Scal}_m\leftarrow\widehat{\Dcal}_{0,m}/d_x$.
\ENDIF
\ENDFOR
\STATE \textbf{return} $m^\star=\arg\min_{m:q_m\leq\epsilon}\widehat{\Scal}_m$ with its bootstrap interval.
\end{algorithmic}
\end{algorithm}

At positive noise, repeated exact projection can converge to a reflected process whose boundary local time is
singular with respect to $dt$. Such a limit fails the likelihood ratio test before regression. At zero noise, a
projected ordinary differential equation may instead have finite action when its correction has an $L^2$
density, and it must be evaluated by Equation~\ref{eq:action-residual}. The local time and terminal potential
representations are therefore special cases of the unified diagnostic and are detailed in the supplementary
material.

\begin{figure*}[!t]
\centering
\includegraphics[width=\textwidth]{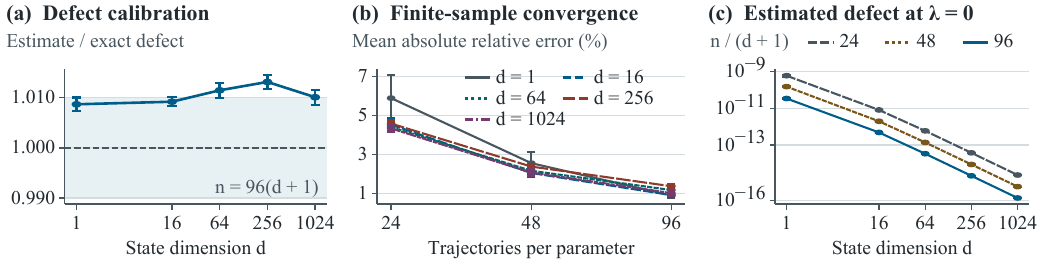}
\caption{High dimensional factorization calibration. Panel a reports estimate to truth ratios with 96 training
trajectories per endpoint parameter. Panels b and c show finite sample convergence and the own endpoint zero test.
Error bars are standard errors over twenty replicates.}
\label{fig:factor-calibration}
\end{figure*}

\section{Experiments}
\label{sec:controlled}
We test recovery of known defects across dimensions and compare the diagnostics as noise vanishes. On pretrained
generators, we test whether held-out path scores distinguish corrections with similar terminal metrics and
whether selecting the lowest-scoring feasible correction generalizes to unseen conditions.

\subsection{Diagnostic Accuracy and Finite Sample Scaling}
We use a Brownian reference from $X_0=0$ and candidate drift
$u_\lambda(t)=m+\lambda(2t-1)v$, where $m$ and $v$ have unit norm. Every $\lambda$ induces the same terminal
law, while the own endpoint bridge has constant drift $m$. The exact unscaled defect at $\tau=1$ is
$\Delta_{\mathrm{opt}}=\lambda^2/6$. Figure~\ref{fig:sameendpointmotivation} shows the one dimensional paths.

For $d\in\{1,16,64,256,1024\}$ and $\lambda\in\{0,1\}$, we compute the exact discrete path likelihood
ratio and fit the log residual in Corollary~\ref{cor:log-factor-test} with an affine endpoint model on an independent
training split. The population minimum of one half of the held out mean squared error equals the exact Gaussian
defect \citep{bunne2023gaussian}. Training
uses $n=r(d+1)$ trajectories for
$r\in\{24,48,96\}$. Every configuration is evaluated on 65536 fresh paths over twenty independent replicates.

\begin{table}[!t]
\centering
\begingroup
\small
\setlength{\tabcolsep}{1.8pt}
\begin{tabular}{@{}lrrrrr@{}}
\toprule
Policy & Err. $\downarrow$ & Score $\downarrow$ & LPIPS $\downarrow$ & Div. $\uparrow$ & Sec. $\downarrow$ \\
\midrule
\multicolumn{6}{@{}l}{\textit{Inpainting}}\\
Diagnostic selection & 0.042 & \textbf{0.068} & \textbf{0.224} & 0.354 & 1.31 \\
Fixed full & \textbf{0.007} & 0.089 & 0.243 & 0.241 & 1.28 \\
Constraint only & 0.006 & 0.132 & 0.260 & 0.229 & 1.29 \\
Action only & 0.061 & 0.074 & 0.251 & 0.342 & 1.30 \\
Next feasible & 0.055 & 0.111 & 0.287 & \textbf{0.361} & 1.30 \\
\midrule
\multicolumn{6}{@{}l}{\textit{Super resolution $4\times$}}\\
Diagnostic selection & 0.038 & \textbf{0.054} & \textbf{0.461} & 0.552 & 1.34 \\
Fixed full & \textbf{0.001} & 0.073 & 0.502 & 0.496 & 1.32 \\
Constraint only & 0.001 & 0.117 & 0.518 & 0.480 & 1.32 \\
Action only & 0.044 & 0.061 & 0.489 & 0.546 & 1.33 \\
Next feasible & 0.050 & 0.090 & 0.540 & \textbf{0.577} & 1.32 \\
\bottomrule
\end{tabular}
\endgroup
\caption{SiT policies averaged over five noise levels. Error is relative to the uncorrected process. The runner up
has the next lowest score among feasible candidates.}
\label{tab:sit-main}
\end{table}

\begin{table}[!t]
\centering
\begingroup
\small
\setlength{\tabcolsep}{1.2pt}
\begin{tabular}{@{}lrrrrrr@{}}
\toprule
Policy & Err. $\downarrow$ & FID $\downarrow$ & KID $\downarrow$ & LPIPS $\downarrow$ & Conf. $\uparrow$ & Div. $\uparrow$ \\
\midrule
\multicolumn{7}{@{}l}{\textit{Inpainting}}\\
Diagnostic selection & 0.042 & \textbf{34.7} & \textbf{0.00015} & \textbf{0.214} & \textbf{0.442} & 0.351 \\
Fixed full & \textbf{0.006} & 39.4 & 0.00031 & 0.228 & 0.418 & 0.241 \\
Action only & 0.061 & 42.8 & 0.00071 & 0.245 & 0.431 & 0.343 \\
Relaxed correction & 0.073 & 60.6 & 0.00480 & 0.429 & 0.373 & \textbf{0.356} \\
DPS & 0.189 & 60.0 & 0.00330 & 0.519 & 0.374 & 0.480 \\
\midrule
\multicolumn{7}{@{}l}{\textit{Super resolution $4\times$}}\\
Diagnostic selection & 0.038 & \textbf{47.0} & \textbf{0.00130} & \textbf{0.438} & \textbf{0.440} & 0.551 \\
Fixed full & \textbf{0.001} & 52.1 & 0.00190 & 0.475 & 0.427 & 0.496 \\
Action only & 0.044 & 50.9 & 0.00170 & 0.468 & 0.435 & 0.545 \\
Relaxed correction & 0.041 & 60.0 & 0.00420 & 0.588 & 0.436 & \textbf{0.577} \\
DPS & 0.172 & 58.9 & 0.00470 & 0.574 & 0.432 & 0.567 \\
\bottomrule
\end{tabular}
\endgroup
\caption{Independent ImageNet quality at noise zero and one. FID and KID use 10000 outputs.}
\label{tab:sit-fid-main}
\end{table}

\begin{figure}[!t]
\centering
\includegraphics[width=\columnwidth]{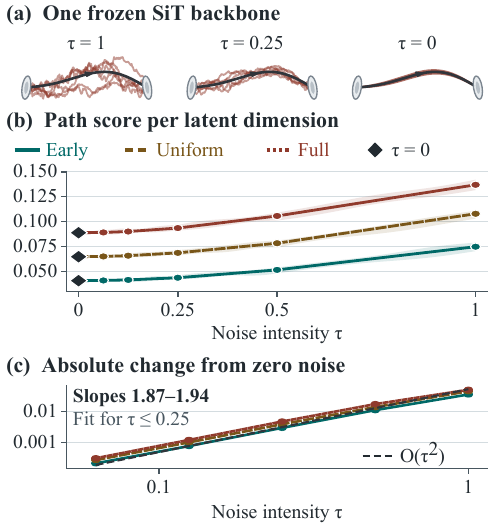}
\caption{SiT diagnostics across noise levels. (a) Projected trajectories at three noise levels. (b) Path scores per latent dimension for three correction schedules. Diamonds mark zero-noise action scores; shading gives the reported 95\% bootstrap intervals. (c) Absolute difference from each schedule's zero-noise score. The dashed line shows quadratic scaling for reference.}
\label{fig:noise-continuum}
\end{figure}

\begin{figure*}[!t]
\centering
\includegraphics[width=\textwidth]{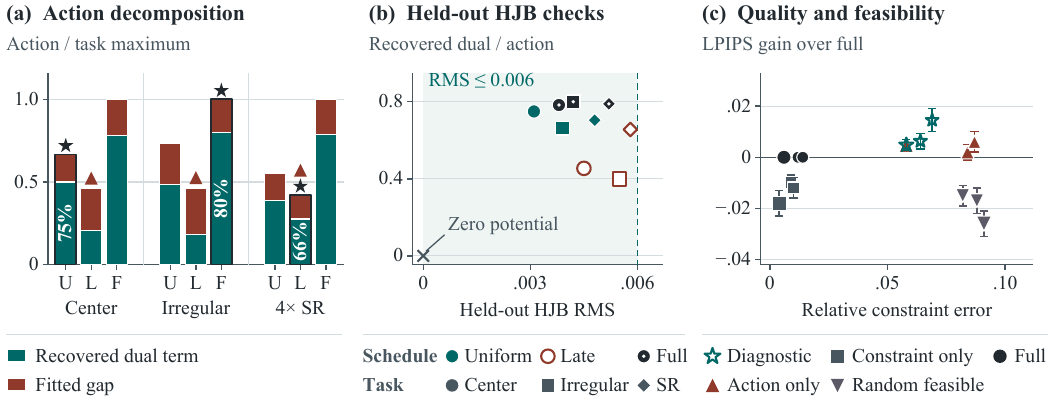}
\caption{SD3 correction selection for inpainting (center and irregular masks) and $4\times$ super-resolution (SR). (a) Bars show the recovered dual term and fitted gap as fractions of the largest action in each task. U, L, and F denote uniform, late, and full schedules. Stars mark diagnostic choices and triangles mark action-only choices. (b) Recovered dual fraction versus held-out HJB residual. Fill indicates schedule and shape indicates task. (c) Test LPIPS gain over full projection versus relative constraint error. Positive gains indicate lower LPIPS. Point area scales with diversity. All points satisfy $q_m\leq0.3$.}
\label{fig:sd3-selection}
\end{figure*}

Figure~\ref{fig:factor-calibration} shows calibration through dimension 1024 and quantifies its finite sample
convergence. Increasing the number of training trajectories per endpoint parameter from 24 to 48 and 96 lowers
mean absolute relative error from $4.75$ to $2.25$ and $1.08$ percent. At the largest budget, the greatest
mean error across dimensions is $1.37$ percent. At $\lambda=0$, every estimate is below $1.14\times10^{-9}$.
The result verifies both directions needed by the diagnostic in a setting where the endpoint law alone is
uninformative. The supplementary material reports endpoint model capacity controls.

\subsection{Consistency Across the Zero Noise Limit}
We evaluate both diagnostics on one frozen SiT XL 2 ImageNet 256 backbone across
$\tau\in\{0,1/16,1/8,1/4,1/2,1\}$, sharing initial latents, conditions, corrections, and integration settings.
Positive noise uses the endpoint factorization score and $\tau=0$ uses action duality. In
Figure~\ref{fig:noise-continuum}, every positive noise score approaches its independently fitted zero noise score;
fits over $\tau\leq1/4$ have slopes from $1.87$ to $1.94$.

SiT uses 100 steps, 48 diagnostic conditions, eight paths per configuration, and 10000 FID and KID outputs over
all classes \citep{ma2024sit,deng2009imagenet,heusel2017fid,binkowski2018kid,zhang2018lpips}; candidates are full,
early, uniform, late, and DPS correction. SD3 Medium evaluates analogous frozen choices on 64 unseen COCO
conditions with two seeds at 1024 pixels
\citep{esser2024sd3,chung2023dps,lin2014coco}. EDM2 ImageNet 512 uses exact Gaussian transitions for 32 classes and
eight paths per class \citep{karras2022edm,karras2024edm2}; full protocols are in the supplement.

\subsection{High Dimensional Path Discrimination}
None of the 70 SiT corrections passes its regime specific zero test. Rankings remain stable across two endpoint
network widths, with correlations $0.972$ and $0.989$; likelihood ratio and control action differ by at most
$0.584$ percent, and global endpoint dual evaluation preserves all eight positive noise selections. On EDM2 at
strength $0.4$, early, uniform, and late scores are $26.0$, $2293.7$, and $30982.1$, while scaled actions are
$12.6$, $140.4$, and $461.3$. Terminal differences remain insignificant after Holm correction.

\subsection{Frozen Correction Selection}
For each task and noise level, we freeze the lowest-scoring feasible candidate before evaluating image quality.
Selection improves path score, LPIPS, and diversity over fixed full correction (Table~\ref{tab:sit-main}). Against the next feasible
candidate, LPIPS falls from $0.287$ to $0.224$ and from $0.540$ to $0.461$, with at most $0.02$ seconds added per
path.

Averaged over $\tau=0$ and $\tau=1$, diagnostic selection lowers FID 10k relative to relaxed correction
by 42.7\% for inpainting and 21.7\% for super-resolution (Table~\ref{tab:sit-fid-main}). Relative to DPS, the reductions are 42.2\% and
20.2\%, respectively. KID follows the same trend. In paired comparisons, full correction lowers mean LPIPS
relative to relaxed correction by 0.2010 for inpainting (95\% CI, 0.1980 to 0.2040) and 0.1122 for
super-resolution (95\% CI, 0.1075 to 0.1170). Full correction gives lower LPIPS in 100.0\% and 96.7\% of
classes, respectively. The uncorrected process has zero defect but fails the task constraint.

On SD3, the endpoint dual recovers 75\%, 80\%, and 66\% of the selected action across the three tasks
(Figure~\ref{fig:sd3-selection}) and changes both inpainting choices. Every selection meets the $0.3$ constraint and improves LPIPS over full by $0.0083$, $0.0233$, and
$0.0178$; held out HJB checks, paired tests, and diversity are in the supplement.

\section{Discussion}
Terminal quality and own endpoint optimality answer different questions. EDM2 corrections with indistinguishable
terminal metrics differ by 1191 fold in path score; SiT and SD3 connect lower feasible scores to improved quality
and diversity. Task metrics enforce feasibility, while path scores compare transport efficiency. The condition
level objective extends this comparison to Gaussian stochastic transitions, and action duality covers deterministic
flows.

\section{Conclusion}
\label{sec:concl}
We introduced trajectory diagnostics for own endpoint optimality in corrected diffusion and flow paths. Hellinger
factorization and action duality connect stochastic and zero noise regimes. Calibration through dimension 1024 and
experiments on SiT, SD3, and EDM2 separate terminally similar corrections and select feasible policies with better
tradeoffs.

\section*{Acknowledgments}
Jiachen Yang, Shuai Xiao, and Guipeng Lan acknowledge support from the National Natural Science Foundation of China
under Grant Nos.~62271345, 62671417, and~62601567, respectively. Guipeng Lan also acknowledges support from the
China Postdoctoral Science Foundation under Grant No.~GZC20291900.

\bibliography{mybib}
\clearpage
\pdfinclusioncopyfonts=1


\section*{Supplementary material}

# Optimality Diagnostics for Corrected Diffusion and Flow Models
# Supplementary Material


**Jialin Li, Zhuo Zhang, Guipeng Lan, Yue Cao, Shuai Xiao, Jiachen Yang**


## S1 Unified Variational Setting

For $\tau > 0$, let $R^\tau$ solve $dX_t = f_t^\tau(X_t)dt + \sqrt{\tau}dW_t$ from $\mu_0$, where $f^\tau \to f^0$ in the topology used below. A finite entropy correction has law $P^{u,\tau} \ll R^\tau$ and Föllmer drift $u$, so

$$\tau \mathrm{KL}(P^{u,\tau} \,\|\, R^\tau) = \frac{1}{2}\mathbb{E}_{P^{u,\tau}} \int_0^1 \|u_t\|^2 dt. \tag{1}$$

For $\tau = 0$, an admissible pair satisfies

$$\begin{aligned} \partial_t \rho + \nabla \cdot ((f^0 + u)\rho) &= 0, \\ \mathcal{A}(\rho, u) &= \frac{1}{2}\int_0^1 \int \rho_t \|u_t\|^2 dxdt. \end{aligned} \tag{2}$$

In both cases, the terminal marginal is the one produced by the candidate. All minimizations below keep that terminal marginal and the initial marginal $\mu_0$ fixed.

For conditional tasks, let $Z$ be a static context with law $\nu$. It can contain a class label, observation, and measurement operator. We use the joint context and path laws

$$\begin{aligned} \overline{R}^\tau(dz, d\omega) &= \nu(dz)R_z^\tau(d\omega), \\ \overline{P}^{u,\tau}(dz, d\omega) &= \nu(dz)P_z^{u,\tau}(d\omega). \end{aligned} \tag{3}$$

Conditional own endpoint optimization fixes the joint marginals of $(Z, X_0)$ and $(Z, X_1)$. Equivalently, it fixes both endpoint marginals for $\nu$ almost every context. The unconditional setting takes $Z$ to be constant. All stochastic and deterministic variational statements below then apply for almost every $z$ and are integrated against $\nu$. In particular, a deterministic dual potential may depend on $Z$.

**Assumption 1** (Positive noise problem)**.** *For every $\tau > 0$, the drift $f^\tau$ is regular enough for the reference process and martingale representation. The candidate has finite entropy. Its own endpoint Schrödinger problem has a unique minimizer with measurable nonnegative endpoint factors. Whenever the drift form is invoked, the terminal factor has a positive $C^{2,1}$ conditional expectation on $t < 1$, and the transformed equation is unique in law.*

**Assumption 2** (Zero noise problem)**.** *The candidate has finite action and finite second moments. The dynamic transport problem for its endpoints has a minimizer and no duality gap. A dual optimum $\phi_0^\star$ exists as a viscosity subsolution of $H_0\phi \leq 0$. Classical derivatives are used where the pointwise identities are stated; otherwise the identities are interpreted in the weak or viscosity sense.*

**Assumption 3** (Zero noise convergence)**.** *For converging endpoint constraints, $f^\tau \to f^0$ and the scaled entropy functionals are equicoercive and converge variationally to Equation 2. The candidate laws $P^{u,\tau}$ form a recovery sequence for $(\rho, u)$, and the constrained minimum values converge to the minimum deterministic action.*

## S2 Proofs of the Unified Results

### S2.1 Positive noise endpoint factorization and viscous HJB

Let $P = P^{u,\tau}$ and $R = R^\tau$. Suppose first that

$$\frac{dP}{dR} = f(X_0)g(X_1), \qquad f, g \geq 0. \tag{4}$$

Let $Q$ be any competitor with the same endpoints and finite $\mathrm{KL}(Q \,\|\, R)$. Endpoint matching implies that $Q$ assigns no mass to $\{f(X_0) = 0\}$ or $\{g(X_1) = 0\}$. Since $Q \ll R$, this also gives $Q \ll P$. On the positive support of the factors, $\log(dP/dR) = \log f(X_0) + \log g(X_1)$. Endpoint matching and the standard truncation argument therefore yield

$$\begin{aligned} \mathrm{KL}(Q \,\|\, R) &= \mathrm{KL}(Q \,\|\, P) + \mathbb{E}_Q \log \frac{dP}{dR} \\ &= \mathrm{KL}(Q \,\|\, P) + \mathrm{KL}(P \,\|\, R) \geq \mathrm{KL}(P \,\|\, R). \end{aligned} \tag{5}$$

This proves sufficiency without requiring strictly positive factors. Conversely, the unique information projection has Equation 4 with measurable nonnegative factors by the Schrödinger system (Csiszár 1975; Föllmer 1988; Léonard 2014).

Assume now that $P$ and $R$ have the same initial law and let $\Psi_t(x) = \mathbb{E}_R[g(X_1) \mid X_t = x]$. Equality of the initial marginals implies $f(X_0)\Psi_0(X_0) = 1$ almost surely. Wherever $\Psi$ is positive, the density is the initial preserving Doob transform $g(X_1)/\Psi_0(X_0)$. The backward Kolmogorov equation gives

$$\partial_t \Psi + f_t^\tau \cdot \nabla \Psi + \frac{\tau}{2}\Delta \Psi = 0. \tag{6}$$

For $\phi_\tau = \tau \log \Psi$, direct differentiation yields

$$\partial_t \phi_\tau + f_t^\tau \cdot \nabla \phi_\tau + \frac{1}{2}\|\nabla \phi_\tau\|^2 + \frac{\tau}{2}\Delta \phi_\tau = 0. \tag{7}$$

The Doob drift is $\tau \nabla \log \Psi = \nabla \phi_\tau$, proving the positive noise part of Theorem 1.

Let $P_\tau^\star$ denote the own endpoint bridge of the candidate $P^{u,\tau}$. Taking $P = P_\tau^\star$ and $Q = P^{u,\tau}$ in Equation 5, then applying relative Girsanov, gives

$$\begin{aligned}
\mathfrak{D}_\tau &= \tau \left(\mathrm{KL}(P^{u,\tau} \,\|\, R^\tau) - \mathrm{KL}(P_\tau^\star \,\|\, R^\tau)\right) \\
&= \tau \mathrm{KL}(P^{u,\tau} \,\|\, P_\tau^\star) = \frac{1}{2}\mathbb{E}_{P^{u,\tau}} \int_0^1 \|u_t - u_{\tau,t}^\star\|^2 dt.
\end{aligned} \tag{8}$$

## S2.2 Deterministic action duality and inviscid HJB

For fixed endpoints $\mu_0$ and $\mu_1^u$, the dynamic dual problem is

$$\begin{gathered}
\sup_{\phi: H_0\phi \le 0} \left\{ \int \phi_1 d\mu_1^u - \int \phi_0 d\mu_0 \right\}, \\
H_0\phi = \partial_t \phi + f_t^0 \cdot \nabla \phi + \frac{1}{2}\|\nabla \phi\|^2.
\end{gathered} \tag{9}$$

Let $\phi_0^\star$ attain this supremum. Multiplying the continuity equation by $\phi_0^\star$ and integrating by parts gives

$$\begin{aligned}
&\int \phi_{0,1}^\star d\mu_1^u - \int \phi_{0,0}^\star d\mu_0 \\
&\quad = \int_0^1 \int \rho_t \left(\partial_t \phi_0^\star + (f_t^0 + u_t) \cdot \nabla \phi_0^\star\right) dxdt.
\end{aligned} \tag{10}$$

Subtracting this equality from the candidate action and completing the square yields

$$\begin{aligned}
\mathfrak{D}_0 = {} & \frac{1}{2}\int_0^1 \int \rho_t \|u_t - \nabla \phi_0^\star\|^2 dxdt \\
& + \int_0^1 \int \rho_t [-H_0 \phi_0^\star] dxdt.
\end{aligned} \tag{11}$$

Both terms are nonnegative. Equality holds exactly when $u = \nabla \phi_0^\star$ and the HJB inequality is tight on the transported support. Under a classical HJB solution that is tight there, the second term is zero and the defect is the squared control gap requested in the main text. This proves the zero noise part of Theorem 1 and the deterministic defect identity.

## S2.3 Proof of zero noise convergence

Write $M_\tau$ for the minimum of the endpoint constrained scaled entropy and $M_0$ for the minimum action. Assumption 3 gives

$$\lim_{\tau \downarrow 0} \tau \mathrm{KL}(P^{u,\tau} \,\|\, R^\tau) = \mathcal{A}(\rho, u), \qquad \lim_{\tau \downarrow 0} M_\tau = M_0. \tag{12}$$

Subtracting the second convergence from the first gives

$$\lim_{\tau \downarrow 0} \mathfrak{D}_\tau = \mathcal{A}(\rho, u) - M_0 = \mathfrak{D}_0. \tag{13}$$

Equicoercivity and variational convergence supply convergence of minima, while the recovery sequence assumption supplies the first equality. These are the standard mechanisms in small noise convergence from Schrödinger problems to optimal transport (Mikami 2004; Léonard 2012).

## S2.4 Proof of the conditional Hellinger test and log corollary

For brevity, suppress $u$ and $\tau$ and let

$$\begin{aligned}
H &= \sqrt{\frac{d\overline{P}}{d\overline{R}}}, \\
\mathcal{C}_Z &= \{\alpha(X_0, Z)\beta(X_1, Z) : \alpha, \beta \ge 0,\ \alpha\beta \in L^2(\overline{R})\}.
\end{aligned} \tag{14}$$

If $\mathcal{R}_{\mathrm{H}}^Z = 0$, closedness gives $H \in \mathcal{C}_Z$. Hence, for measurable nonnegative $\alpha$ and $\beta$,

$$\frac{d\overline{P}}{d\overline{R}} = \alpha^2(X_0, Z)\beta^2(X_1, Z) \quad \overline{R} \text{ a.e.} \tag{15}$$

Disintegration and the positive noise part of Theorem 1 show that $P_z$ is its own endpoint bridge for $\nu$ almost every $z$. Conversely, if these conditional laws are their own endpoint bridges, their measurable Schrödinger factors satisfy $dP_z/dR_z = f_z(X_0)g_z(X_1)$ with $f_z, g_z \ge 0$. Taking $\alpha = \sqrt{f}$ and $\beta = \sqrt{g}$ places $H$ in $\mathcal{C}_Z$, so $\mathcal{R}_{\mathrm{H}}^Z = 0$.

For the log corollary, define the closed additive endpoint space

$$\mathcal{S}_Z = \{a(X_0, Z) + b(X_1, Z) : a, b \text{ square integrable}\}. \tag{16}$$

If the log residual is zero, closedness gives $L = \log(d\overline{P}/d\overline{R}) \in \mathcal{S}_Z$ in $L^2(\overline{P})$. Equivalence $\overline{P} \sim \overline{R}$ promotes this equality from $\overline{P}$ almost everywhere to $\overline{R}$ almost everywhere. Exponentiation then gives Equation 15 with strictly positive factors, and the Hellinger residual is zero. Conversely, own endpoint optimality and the assumed square integrable logarithms of its endpoint factors give $L \in \mathcal{S}_Z$, so the log residual is zero. Its conditional variance denominator changes scale but not the zero set.

**Why domination alone is insufficient for the log residual.** Let the path space contain two paths $\omega_1$ and $\omega_2$ with identical initial and terminal states. Take $R(\omega_1) = R(\omega_2) = 1/2$ and $P = \delta_{\omega_1}$. Then $P \ll R$ and $L = \log 2$ holds $P$ almost surely, so the log residual is zero. However, every path law has the same endpoints and the own endpoint information projection is $R$, not $P$. The Hellinger target is $(\sqrt{2}, 0)$, whereas every endpoint product is constant on the two paths, giving $\mathcal{R}_{\mathrm{H}} = 1/2$. This is the zero density region missed by an $L^2(P)$ test.

## S2.5 Proof of local second order defect equivalence

Let $\overline{P}_\varepsilon$ be the candidate curve and let $\overline{B}_\varepsilon = \overline{P}_\varepsilon^\star$ be its conditional own endpoint bridge. Put $\overline{P}_0 = \overline{B}_0$. Differentiability in quadratic mean gives scores $h, k \in L_0^2(\overline{P}_0)$:

$$\begin{aligned}
\sqrt{\frac{d\overline{P}_\varepsilon}{d\overline{P}_0}} &= 1 + \frac{\varepsilon}{2}h + o_{L^2}(\varepsilon), \\
\sqrt{\frac{d\overline{B}_\varepsilon}{d\overline{P}_0}} &= 1 + \frac{\varepsilon}{2}k + o_{L^2}(\varepsilon).
\end{aligned} \tag{17}$$

The candidate and its bridge have identical conditional endpoint marginals. Hence, for every square integrable $\alpha(X_0, Z)$

and $\beta(X_1, Z)$,

$$\mathbb{E}_{\overline{P}_0}[(h-k)\alpha] = 0, \qquad \mathbb{E}_{\overline{P}_0}[(h-k)\beta] = 0. \tag{18}$$

Every $\overline{B}_\varepsilon$ has conditional endpoint factorization. Stability of the factors implies that its score $k$ belongs to $\mathcal{S}_Z$ at $\overline{P}_0$. Equation 18 therefore gives

$$k = \Pi_{\mathcal{S}_Z} h. \tag{19}$$

The standard KL expansion is

$$\mathrm{KL}\big(\overline{P}_\varepsilon \,\big\|\, \overline{B}_\varepsilon\big) = \frac{\varepsilon^2}{2}\|h-k\|^2_{L^2(\overline{P}_0)} + o(\varepsilon^2). \tag{20}$$

Let $s_0 = \sqrt{d\overline{P}_0/d\overline{R}}$. Multiplying Equation 17 by $s_0$ gives the corresponding square root densities in $L^2(\overline{R})$. The assumed stability of the endpoint product projection then yields

$$\mathcal{R}^Z_{\mathrm{H}}(\overline{P}_\varepsilon) = \frac{\varepsilon^2}{4}\|h-k\|^2_{L^2(\overline{P}_0)} + o(\varepsilon^2). \tag{21}$$

For the equivalent law corollary, let $L_\varepsilon = \log(d\overline{P}_\varepsilon/d\overline{R})$. Since $L_0 \in \mathcal{S}_Z$ and $L_\varepsilon = L_0 + \varepsilon h + o_{L^2}(\varepsilon)$, stability of the additive projection gives

$$\begin{aligned}
\inf_{a,b} \mathbb{E}_{\overline{P}_\varepsilon}&[L_\varepsilon - a(X_0, Z) - b(X_1, Z)]^2 \\
&= \varepsilon^2\|h-k\|^2_{L^2(\overline{P}_0)} + o(\varepsilon^2).
\end{aligned} \tag{22}$$

Multiplying Equations 20, 21, and 22 by $\tau$, $2\tau$, and $\tau/2$, respectively, proves

$$\mathfrak{D}_\tau(\overline{P}_\varepsilon) = \mathfrak{D}^{\mathrm{H}}_\tau(\overline{P}_\varepsilon) + o(\varepsilon^2) = \mathfrak{D}^{\mathrm{fac}}_\tau(\overline{P}_\varepsilon) + o(\varepsilon^2). \tag{23}$$

Thus the Hellinger residual is a global zero test under domination, the log residual is a global zero test under equivalence, and both reproduce the local curvature of the scaled KL defect.

## S2.6 Proof of the global comparison theorem

Suppress $u$ and $\tau$ and let

$$\mathcal{S}_Z = \{F = a(X_0, Z) + b(X_1, Z)\}.$$

For $F \in \mathcal{S}_Z$, write $r_F = F - L$ and $X_F = r_F - \mathbb{E}_P[r_F \mid Z]$. For almost every context $z$, define the normalized endpoint tilt

$$\frac{dQ_{F,z}}{dR_z} = \frac{e^F}{\mathbb{E}_{R_z} e^F}. \tag{24}$$

The change of measure $dR_z = e^{-L} dP_z$ gives

$$\begin{aligned}
\mathrm{KL}(P_z \,\|\, Q_{F,z}) &= \mathbb{E}_{P_z}(L - F) + \log \mathbb{E}_{R_z} e^F \\
&= -\mathbb{E}_{P_z} r_F + \log \mathbb{E}_{P_z} e^{r_F} \\
&= \log \mathbb{E}_{P_z} e^{X_F}.
\end{aligned} \tag{25}$$

Conditional Schrödinger strong duality gives $P_z^\star = Q_{F^\star,z}$ for an attained endpoint potential $F^\star$. Since $P_z$ and $P_z^\star$ have the same endpoint marginals and $\log(dP_z^\star/dQ_{F,z})$ is additive in the endpoints,

$$\mathrm{KL}(P_z \,\|\, Q_{F,z}) = \mathrm{KL}(P_z \,\|\, P_z^\star) + \mathrm{KL}(P_z^\star \,\|\, Q_{F,z}). \tag{26}$$

Thus the own endpoint bridge minimizes the reverse divergence from $P_z$ over the endpoint exponential family. Integrating Equation 25 over $\nu$ therefore gives

$$\tau \inf_{F \in \mathcal{S}_Z} \mathbb{E}_\nu \log \mathbb{E}_{P_z} e^{X_F} = \tau \mathbb{E}_\nu \mathrm{KL}(P_z \,\|\, P_z^\star) = \mathfrak{D}_\tau. \tag{27}$$

It remains to compare the logarithmic moment with its quadratic approximation. For $|x| \leq B$,

$$1 + x + c_-(B)x^2 \leq e^x \leq 1 + x + c_+(B)x^2, \tag{28}$$

where

$$c_-(B) = \frac{e^{-B} - 1 + B}{B^2}, \qquad c_+(B) = \frac{e^B - 1 - B}{B^2}.$$

These constants are the minimum and maximum of $(e^x - 1 - x)/x^2$ on $[-B, B]$. Let $v_F(z) = \mathbb{E}_{P_z} X_F^2$. Since $\mathbb{E}_{P_z} X_F = 0$ and $v_F(z) \leq B^2$,

$$\frac{\log(B + e^{-B})}{B^2} v_F(z) \leq \log \mathbb{E}_{P_z} e^{X_F} \leq \frac{e^B - 1 - B}{B^2} v_F(z). \tag{29}$$

The lower bound uses $\log(1 + c_- v) \geq v \log(1 + c_- B^2)/B^2$ for $0 \leq v \leq B^2$. Evaluate the lower inequality at the global minimizer and the upper inequality at the quadratic minimizer. Because $\mathcal{S}_Z$ contains context dependent constants,

$$\mathfrak{D}^{\mathrm{fac}}_\tau = \frac{\tau}{2} \inf_{F \in \mathcal{S}_Z} \mathbb{E} X_F^2.$$

Multiplication by $\tau$ proves the two bounds in the main paper.

For the likelihood ratio interpretation, put $s_F = \log(dP_z/dQ_{F,z})$. Equation 25 implies $X_F = \mathbb{E}_{P_z}[s_F] - s_F$. Hence

$$\operatorname{ess\,osc} s_F \leq B \quad \Longrightarrow \quad \|X_F\|_\infty \leq B.$$

In particular, bounds $0 < \underline{w} \leq dP_z/dQ_{F,z} \leq \overline{w} < \infty$ imply the theorem with $B = \log(\overline{w}/\underline{w})$.

**Bounded population ranking interval.** Suppose simultaneous confidence events give $|\widehat{\mathfrak{D}^{\mathrm{fac}}}_{\tau,m} - \mathfrak{D}^{\mathrm{fac}}_{\tau,m}| \leq \epsilon_m$ for every candidate and valid deterministic bounds $B_m$ are available. Define

$$\begin{aligned}
\mathrm{LB}_m &= \underline{\gamma}(B_m)(\widehat{\mathfrak{D}^{\mathrm{fac}}}_{\tau,m} - \epsilon_m)_+, \\
\mathrm{UB}_m &= \overline{\gamma}(B_m)(\widehat{\mathfrak{D}^{\mathrm{fac}}}_{\tau,m} + \epsilon_m).
\end{aligned} \tag{30}$$

Then $\mathrm{UB}_m < \mathrm{LB}_n$ implies $\mathfrak{D}_{\tau,m} < \mathfrak{D}_{\tau,n}$ on the same confidence event. The bounded population comparison obtains $B_m$ from support information or a declared tail condition. For Gaussian transitions, the candidate change of measure in Equation 25 directly estimates the global objective under the energy conditions developed next.

## S2.7 Cross fitted finite sample ranking

This section gives simultaneous finite sample confidence bounds under Gaussian control energy tails. For candidate $m$, let $E = (X_0, X_1, Z)$ and define

$$\begin{aligned}
g_{m,F}(z) &= \mathbb{E}_{P_{m,z}}[L_m - F(E)] + \log \mathbb{E}_{R_z} e^{F(E)}, \\
G_m(F) &= \tau \mathbb{E}_\nu g_{m,F}(Z), \qquad \mathfrak{D}^{\mathcal{G}}_{\tau,m} = \inf_{F \in \mathcal{G}_m} G_m(F).
\end{aligned} \tag{31}$$

The full measurable additive endpoint class gives $\mathfrak{D}_{\tau,m}^{\mathcal{G}} = \mathfrak{D}_{\tau,m}$ by Equation 27. A restricted class gives an upper approximation.

Fit $\widehat{F}_m$ without using the held out evaluation data. For evaluation condition $Z_i$, draw $q_P$ candidate paths and $q_R$ independent reference paths and write their endpoints as $E_{m,i\ell}^P$ and $E_{i\ell}^R$. Define the condition level score and its average by

$$
\begin{aligned}
\widehat{g}_{m,i}(F) &= \frac{1}{q_P} \sum_{\ell=1}^{q_P} \left[ L_{m,i\ell} - F(E_{m,i\ell}^P) \right] \\
&\quad + \log \left\{ \frac{1}{q_R} \sum_{\ell=1}^{q_R} \exp F(E_{i\ell}^R) \right\}, \\
\widehat{G}_m(F) &= \frac{\tau}{n} \sum_{i=1}^{n} \widehat{g}_{m,i}(F).
\end{aligned}
\tag{32}
$$

Thus the independent sample size is the number $n$ of conditions, while repeated paths reduce the inner simulation error.

**Theorem S1** (Cross fitted finite sample ranking)**.** *Let $m \in \{1, \ldots, M\}$ be fixed before evaluation and let $\mathcal{G}_m \subset \{F : \|F\|_\infty \leq C_m\}$. Suppose the fitted $\widehat{F}_m$ is independent of the $n$ held out evaluation conditions. Conditional on all training data, assume*

$$
\left| \mathbb{E}\widehat{g}_{m,i}(\widehat{F}_m) - \mathbb{E}_\nu g_{m,\widehat{F}_m}(Z) \right| \leq \beta_m \tag{33}
$$

*and that the centered condition scores are sub gamma with parameters $(v_m, c_m)$ in both tails:*

$$
\log \mathbb{E} \exp \left\{ \lambda \left[ \widehat{g}_{m,i}(\widehat{F}_m) - \mathbb{E}\widehat{g}_{m,i}(\widehat{F}_m) \right] \right\} \leq \frac{\lambda^2 v_m}{2(1 - c_m|\lambda|)} \tag{34}
$$

*for $|\lambda| < c_m^{-1}$, with the usual interpretation when $c_m = 0$.*

*Assume that, simultaneously over candidates with probability at least $1 - \delta/2$, the training objectives obey*

$$
\sup_{F \in \mathcal{G}_m} |\widehat{G}_m^{\mathrm{tr}}(F) - G_m(F)| \leq \zeta_m
$$

*and $\widehat{G}_m^{\mathrm{tr}}(\widehat{F}_m) \leq \inf_{F \in \mathcal{G}_m} \widehat{G}_m^{\mathrm{tr}}(F) + o_m$. Put*

$$
\begin{aligned}
x &= \log(4M/\delta), \\
r_m &= \tau \left( \beta_m + \sqrt{2v_m x/n} + c_m x/n \right), \\
\alpha_m &= 2\zeta_m + o_m.
\end{aligned}
\tag{35}
$$

*Then, with probability at least $1 - \delta$, simultaneously for all candidates,*

$$
\mathfrak{D}_{\tau,m}^{\mathcal{G}} \in \left[ \left( \widehat{G}_m(\widehat{F}_m) - r_m - \alpha_m \right)_+, \widehat{G}_m(\widehat{F}_m) + r_m \right]. \tag{36}
$$

*If the full endpoint optimum $F_m^\star$ exists and*

$$
\kappa_m = \inf_{F \in \mathcal{G}_m} \|F - F_m^\star\|_\infty < \infty,
$$

*then*

$$
0 \leq \mathfrak{D}_{\tau,m}^{\mathcal{G}} - \mathfrak{D}_{\tau,m} \leq \eta_m, \qquad \eta_m = 2\tau\kappa_m, \tag{37}
$$

*and a simultaneous interval for the true defect is*

$$
\begin{aligned}
\mathrm{LB}_m &= \left( \widehat{G}_m(\widehat{F}_m) - r_m - \alpha_m - \eta_m \right)_+, \\
\mathrm{UB}_m &= \widehat{G}_m(\widehat{F}_m) + r_m, \qquad \mathfrak{D}_{\tau,m} \in [\mathrm{LB}_m, \mathrm{UB}_m].
\end{aligned}
\tag{38}
$$

*Consequently, $\mathrm{UB}_m < \mathrm{LB}_n$ implies $\mathfrak{D}_{\tau,m} < \mathfrak{D}_{\tau,n}$.*

*Proof.* Condition on the training data. The two sided sub gamma inequality and a union bound with $x = \log(4M/\delta)$ show that, with conditional probability at least $1 - \delta/2$,

$$
\left| \widehat{G}_m(\widehat{F}_m) - G_m(\widehat{F}_m) \right| \leq r_m
$$

simultaneously for all candidates. The bias term in Equation 33 is included in $r_m$.

On the simultaneous training event, empirical near minimization and two applications of the uniform deviation bound give

$$
0 \leq G_m(\widehat{F}_m) - \mathfrak{D}_{\tau,m}^{\mathcal{G}} \leq 2\zeta_m + o_m = \alpha_m.
$$

Combining these inequalities proves Equation 36. The training and held out evaluation events have joint probability at least $1 - \delta$.

For any $F$ with $\|F - F_m^\star\|_\infty \leq \kappa$,

$$
\begin{aligned}
G_m(F) - G_m(F_m^\star) &\leq \tau \left| \mathbb{E}_{P_m}(F - F_m^\star) \right| \\
&\quad + \tau \left| \log \mathbb{E}_R e^F - \log \mathbb{E}_R e^{F_m^\star} \right| \\
&\leq 2\tau\kappa.
\end{aligned}
$$

The last inequality uses the unit Lipschitz property of log mean exponential in the uniform norm. Taking the infimum over $\mathcal{G}_m$ proves Equation 37; combining it with Equation 36 proves Equation 38. $\square$

**Function class complexity.** The term $\zeta_m$ can be made explicit. Let $N_m(\varepsilon)$ be the size of an $\varepsilon$ cover of $\mathcal{G}_m$ in the uniform norm. If every training condition score has bias at most $\beta_m^{\mathrm{tr}}$ and uniform sub gamma parameters $(v_m^{\mathrm{tr}}, c_m^{\mathrm{tr}})$, a union bound over the cover and the fact that $G_m$ is $2\tau$ Lipschitz give the valid choice

$$
\begin{aligned}
\zeta_m(\varepsilon) &= 4\tau\varepsilon + \tau \left[ \beta_m^{\mathrm{tr}} + \sqrt{\frac{2v_m^{\mathrm{tr}} x_m}{n_{\mathrm{tr}}}} + \frac{c_m^{\mathrm{tr}} x_m}{n_{\mathrm{tr}}} \right], \\
x_m &= \log\{4M N_m(\varepsilon)/\delta\}.
\end{aligned}
\tag{39}
$$

The optimization term $o_m$ is separate from statistical complexity. It vanishes for an exactly solved convex endpoint head and otherwise must be bounded by the stated training procedure.

**Inner reference bias.** The candidate average in Equation 32 is unbiased. The reference log mean has Jensen bias. If $\|F\|_\infty \leq C$, then $W = e^F \in [e^{-C}, e^C]$. Taylor expansion of $\log$ on this interval gives

$$
0 \leq \log \mathbb{E}W - \mathbb{E} \log \left( \frac{1}{q_R} \sum_{\ell=1}^{q_R} W_\ell \right) \leq \frac{e^{2C}(e^C - e^{-C})^2}{8q_R}. \tag{40}
$$

This supplies a deterministic value for $\beta_m$ and shows why repeated reference paths affect inner bias rather than the number of independent conditions.

**Gaussian energy control.** For the equal covariance transitions used by SiT and EDM2,

$$\begin{aligned} r_k &= \mathcal{N}(x_k + f_k^\tau \Delta t, \tau \Delta t I), \\ p_{m,k} &= \mathcal{N}(x_k + (f_k^\tau + u_{m,k})\Delta t, \tau \Delta t I). \end{aligned}$$

Under $p_{m,k}$, write the innovation as $\varepsilon_k \sim \mathcal{N}(0, I)$. The path log ratio decomposes as

$$\begin{aligned} L_m &= \frac{1}{2} A_m + M_m, \\ A_m &= \sum_k \frac{\|u_{m,k}\|^2 \Delta t}{\tau}, \\ M_m &= \sum_k \sqrt{\frac{\Delta t}{\tau}}\, u_{m,k}^{\mathsf{T}} \varepsilon_k. \end{aligned} \tag{41}$$

The adapted martingale satisfies

$$\mathbb{E} \exp\left( \lambda M_m - \frac{\lambda^2}{2} A_m \right) \leq 1. \tag{42}$$

If the evaluation protocol enforces the declared bound $A_m \leq \overline{A}_m$, the average martingale over $q_P$ independent paths is sub Gaussian with variance proxy $\overline{A}_m/q_P$. The remaining part of the condition score lies in an interval of length $R_m = \overline{A}_m/2 + 4C_m$. Cauchy Schwarz and Hoeffding therefore give the conservative parameters

$$v_m = \frac{2\overline{A}_m}{q_P} + \frac{R_m^2}{2}, \qquad c_m = 0. \tag{43}$$

If instead an independent calibration proves $\Pr(\max_{i,\ell} A_{m,i\ell} > \overline{A}_m) \leq \rho_m$, the same confidence bounds hold with total coverage at least $1 - \delta - \sum_m \rho_m$. The protocol fixes this tail event through a declared cap or an independent calibration.

### S2.8 Consistency of the cross fitted estimators

For the Hellinger test, let $\mathcal{C}_n$ be fitted nonnegative endpoint product classes and define

$$Q_{\mathrm{H}}(c) = \mathbb{E}_{\overline{R}}[H - c(X_0, X_1, Z)]^2, \qquad c \in \mathcal{C}_n. \tag{44}$$

If these classes approximate $\mathcal{C}_Z$, their empirical risks converge uniformly, and optimization error vanishes, an independent held out risk converges in probability to $\mathcal{R}_{\mathrm{H}}^Z$. This follows from the usual sieve risk argument and the conditional held out law of large numbers. The target $H = \exp(L/2)$ is evaluated on reference paths, including points where the candidate density is zero.

For the equivalent law log test, let $\mathcal{G}_n$ approximate $\mathcal{S}_Z$ and define

$$Q_{\mathrm{fac}}(g) = \mathbb{E}_{\overline{P}}[L - g(X_0, X_1, Z)]^2, \qquad g \in \mathcal{G}_n. \tag{45}$$

Under uniform risk convergence, vanishing optimization error, a diverging independent test split, finite fourth moments, $V_Z > 0$, and a consistent conditional variance estimator,

$$\widehat{\mathcal{R}_{\mathrm{fac}}}_n^Z = \frac{\widehat{\mathbb{E}}_{\mathrm{test}}[L - \widehat{g}_n]^2}{\widehat{V}_{Z,\mathrm{test}}} \xrightarrow{p} \mathcal{R}_{\mathrm{fac}}^Z. \tag{46}$$

Indeed, training risk converges to the population infimum, the held out numerator converges to the fitted population risk, and the denominator converges to $V_Z$. Slutsky's theorem gives the claim. Resampling independent conditions estimates uncertainty at the outer conditional sampling level.

For a conditional discrete Markov chain, domination and the chain rule give

$$L = \log \frac{p_0(X_0 \mid Z)}{r_0(X_0 \mid Z)} + \sum_{k=0}^{K-1} \log \frac{p_k^u(X_{k+1} \mid X_k, Z)}{r_k(X_{k+1} \mid X_k, Z)}. \tag{47}$$

The initial term vanishes when the candidate and reference share their conditional initial law. Reference paths therefore support the Hellinger test, while candidate paths support the equivalent law log test. Cross validation is essential because an overparameterized endpoint network can interpolate training targets under either loss.

## S3 Projection as a Positive Noise Special Case

Assume the domain $\mathcal{F}$ and coefficients are regular enough that the projected Euler scheme converges to the Skorokhod reflected diffusion. Suppose the reflected process has zero Lebesgue occupation time on $\partial\mathcal{F}$, has positive probability of boundary contact, and every reached boundary point is regular for both sides of the nondegenerate reference diffusion. Its semimartingale decomposition is

$$dX_t = f_t^\tau(X_t)dt + \sqrt{\tau}dW_t + \nu(X_t)dL_t, \tag{48}$$

where $L_t$ increases only on the boundary. Zero boundary occupation makes $dL_t$ singular with respect to $dt$ on paths with $L_1 > 0$, so it cannot be represented by an $L^2$ Föllmer drift.

Let $\sigma$ be the first boundary hitting time and let $A$ be the event that the path remains in $\overline{\mathcal{F}}$ after $\sigma$. Reflection assigns positive probability to $A$. By the strong Markov property and two sided regularity, the unconstrained diffusion enters both sides immediately, so $R^\tau(A) = 0$. The reflected law is therefore not absolutely continuous with respect to $R^\tau$. Its stochastic likelihood ratio diagnostic is reported as singular. This conclusion concerns every $\tau > 0$. At $\tau = 0$, a projected flow can have a time density and finite action, in which case the deterministic action diagnostic applies instead.

### S3.1 Discrete projection mechanisms

To make the finite step mechanism visible, we simulate a one dimensional Brownian bridge from a symmetric Gaussian mixture to sampled Gaussian terminal targets. Let $\widetilde{X}_{k+1}$ denote the same exact bridge proposal rule applied to the current state of each candidate under a shared Gaussian innovation, and let $\mathcal{F}_t = [-b(t), b(t)]$ be a narrowing interval. We compare

$$\begin{aligned} X_{k+1}^{\mathrm{rel}} &= \widetilde{X}_{k+1} + \alpha \left[ \Pi_{\mathcal{F}_{t_{k+1}}}(\widetilde{X}_{k+1}) - \widetilde{X}_{k+1} \right], \\ X_{k+1}^{\mathrm{sparse}} &= \begin{cases} \Pi_{\mathcal{F}_{t_{k+1}}}(\widetilde{X}_{k+1}), & k+1 \in \mathcal{S}_K, \\ \widetilde{X}_{k+1}, & k+1 \notin \mathcal{S}_K, \end{cases} \\ X_{k+1}^{\mathrm{hard}} &= \Pi_{\mathcal{F}_{t_{k+1}}}(\widetilde{X}_{k+1}). \end{aligned} \tag{49}$$

Here $\alpha = 0.25$, while $\mathcal{S}_K$ contains eight fixed correction times. All candidates receive the same source states, terminal targets, and Gaussian innovations. This coupling isolates the effect of the correction rule and its placement.

With $40000$ trajectories and $320$ transitions, the time averaged boundary mass is below $0.01$ percent for relaxed projection, $0.37$ percent for sparse projection, and $2.53$ percent for repeated hard projection. The corresponding integrated mean constraint violations are $0.00309$, $0.00765$, and below $10^{-8}$. Thus exact feasibility and boundary accumulation increase together in this controlled example, while relaxation and sparse placement produce different compromises. Figure S1 illustrates the discrete mechanism. Numerical own endpoint defect estimation uses the trajectory diagnostics, while the continuous reflected limit is analyzed through the local time decomposition.

## S3.2 Residual guidance and exact terminal conditioning

We next separate residual gradient guidance from an optimality preserving terminal transform in a solvable positive noise model. The reference process satisfies $dX_t = \sigma dW_t$ from the same symmetric mixture, and the terminal event is $\mathcal{F} = [-a, a]$. Its reference endpoint predictor is $\widehat{X}_1(x, t) = x$. Following the residual gradient mechanism of DPS (Chung et al. 2023), the controlled analogue uses

$$
\begin{aligned}
\eta_t &= \frac{\gamma}{1 - t + \epsilon}, \\
u_t^{\mathrm{DPS}}(x) &= -\eta_t \nabla_x \frac{1}{2} \operatorname{dist}(x, \mathcal{F})^2, \\
&= -\eta_t \left[ x - \Pi_{\mathcal{F}}(x) \right].
\end{aligned}
\tag{50}
$$

We set $\sigma = 0.82$, $a = 0.60$, $\gamma = 10$, and $\epsilon = 0.05$. This is the one dimensional residual gradient analogue of DPS rather than an implementation of an image denoiser.

For the exact comparison, let $g = \mathbf{1}_{\mathcal{F}}$ and

$$
\begin{aligned}
h_t(x) &= \Phi\left( \frac{a - x}{\sigma\sqrt{1 - t}} \right) - \Phi\left( \frac{-a - x}{\sigma\sqrt{1 - t}} \right), \\
u_t^h(x) &= \sigma^2 \partial_x \log h_t(x).
\end{aligned}
\tag{51}
$$

The resulting law satisfies $dP^h/dR = \mathbf{1}_{\mathcal{F}}(X_1)/h_0(X_0)$ and therefore has an additive endpoint log density. We sample it without time discretization error by drawing $Y \sim \mathcal{N}(X_0, \sigma^2)$ conditional on $Y \in \mathcal{F}$, followed by an exact Brownian bridge from $X_0$ to $Y$. Both candidates use the same initial states and standard Gaussian innovations.

This experiment isolates the distinction relevant to the correction criterion. A small terminal residual can be produced by a generic gradient field, while exact own endpoint optimality requires the endpoint factorized path law. The Doob transform satisfies that condition by construction. The DPS style field is evaluated as a separate candidate and is not identified with the Doob correction.

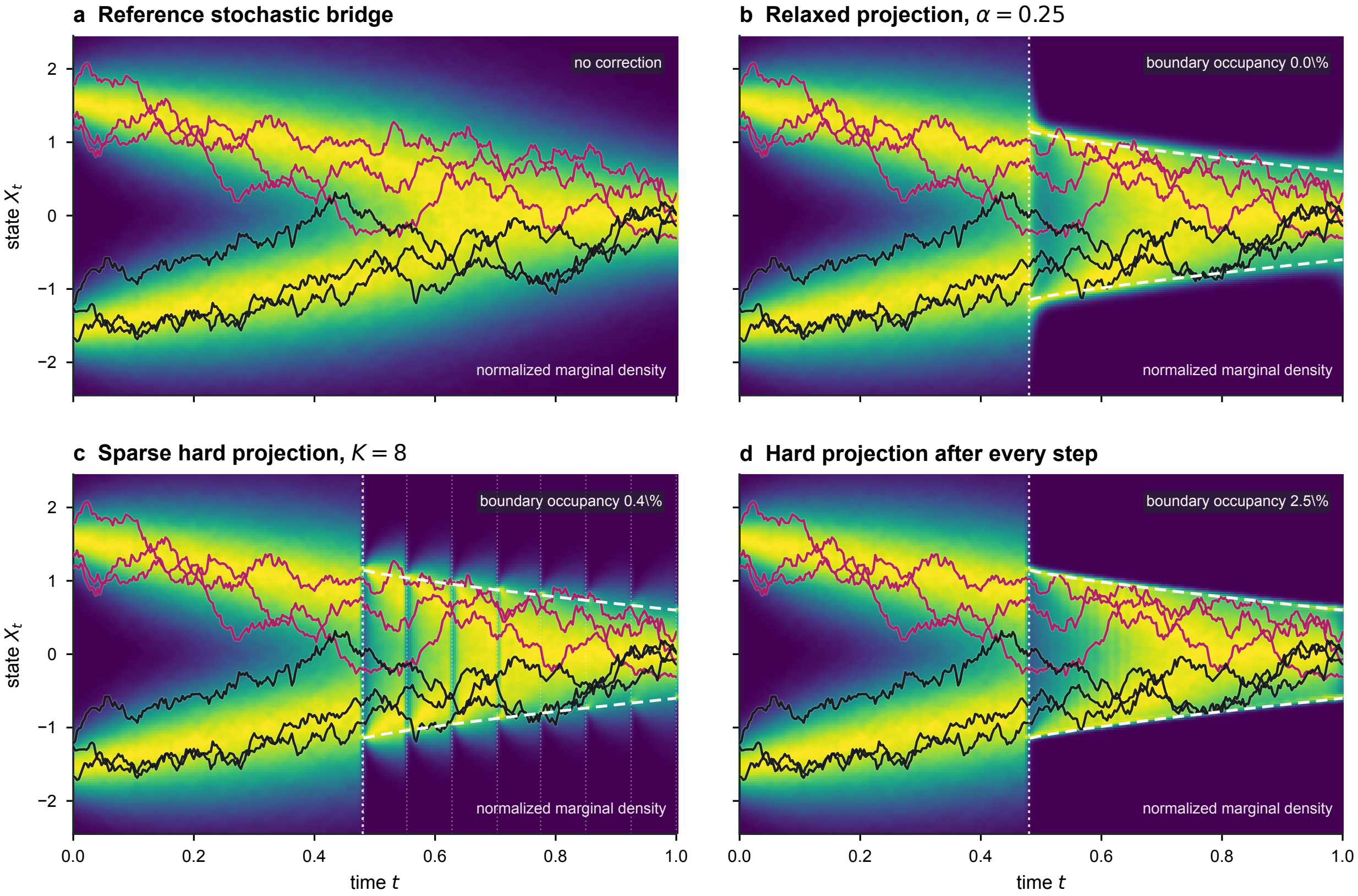



Figure S1: Discrete projection mechanisms under shared randomness. Panel a shows the uncorrected bridge. Panel b applies relaxed metric projection after every active transition. Panel c applies exact metric projection at eight fixed times, marked by vertical dotted lines. Panel d applies exact metric projection after every active transition. Dashed curves mark the time dependent feasible interval. Color shows Monte Carlo marginal density normalized separately at every time, and highlighted curves are paired trajectories. Boundary occupancy is the time integral of the probability mass mapped to the moving boundary. Relaxation changes the path law without a resolvable boundary atom, sparse projection creates transient atoms, and repeated hard projection produces persistent boundary accumulation.

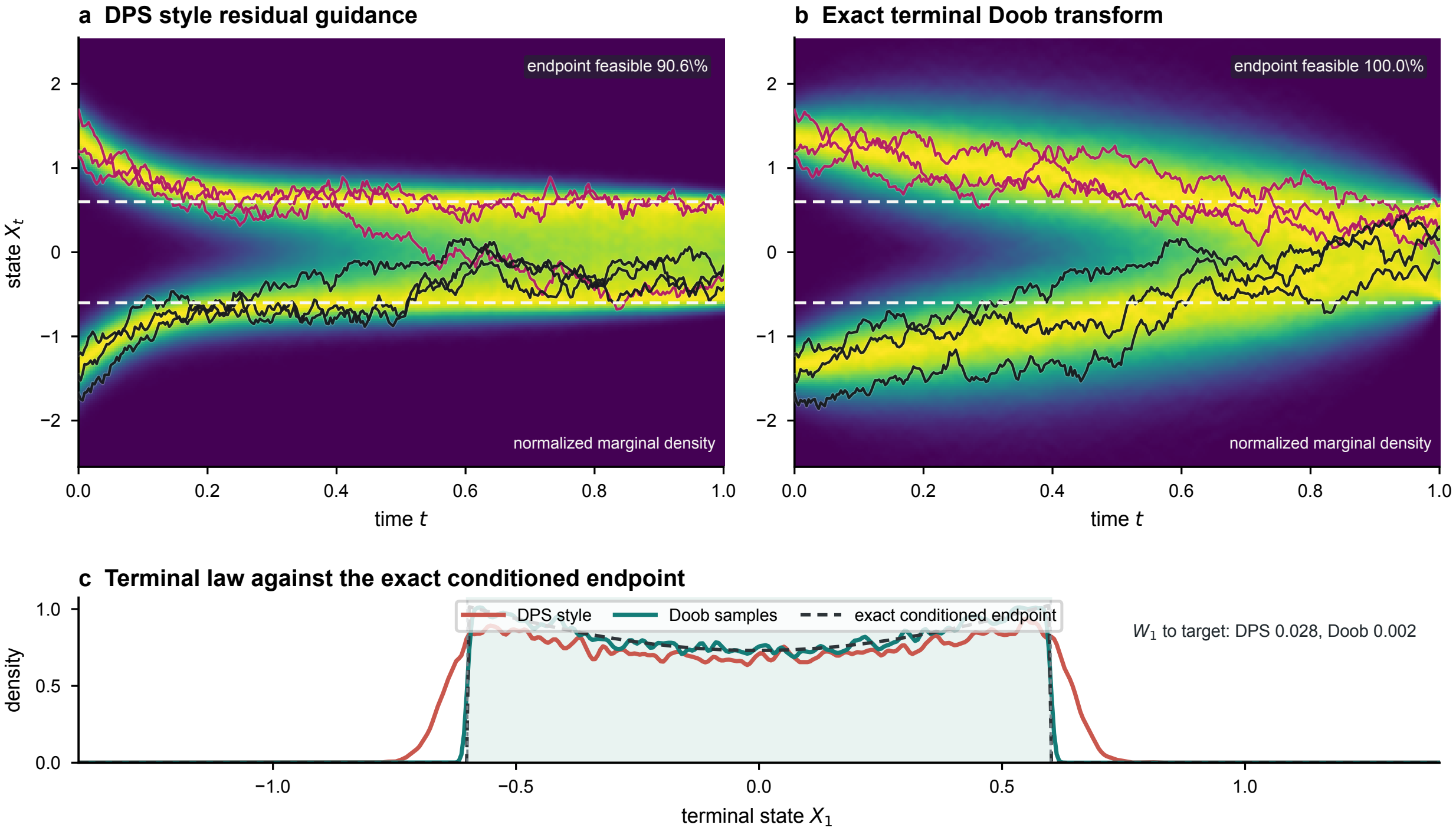


Figure S2: Residual gradient guidance and exact terminal conditioning. Panels a and b show marginal densities and paired trajectories for the DPS style correction and the exact Doob transform. Dashed lines mark the terminal feasible interval. Panel c compares their terminal densities with the analytic conditioned endpoint density. The residual gradient reaches 90.6 percent feasibility but retains continuous mass outside the interval. The Doob transform is feasible by construction and matches the conditioned endpoint law. Its finite sample Wasserstein distance to an independent exact sample is 0.002, compared with 0.028 for residual guidance.

# S4 Potential Theory Details

This section supplies a classical positive noise representation that complements the zero noise theory and the computable diagnostics.

**Full representation and the terminal subclass.** Let $E$ be a regular open spacetime domain and kill the spacetime process $(X_t, t)$ upon leaving $E$. Separately from Assumption 1, assume that this killed process is Greenian, admits a strictly positive transition density and a Green kernel, and has the standard Martin compactification. Fix a reference point $z_0 \in E$ and normalize the Martin kernel by $K(z_0, \xi) = 1$. Under these additional hypotheses, every positive parabolic harmonic function with $\Psi(z_0) < \infty$ has the unique representation

$$\Psi(z) = \int_{\partial_M^{\min} E} K(z, \xi)\, \nu(d\xi)$$

for a finite representing measure on the minimal Martin boundary, with $\nu(\partial_M^{\min} E) = \Psi(z_0)$ (Martin 1941; Doob 1984; Kunita and Watanabe 1965). Identification with the geometric parabolic boundary holds under the corresponding domain regularity conditions.

| Correction | finite KL | factorized | defect |
| --- | --- | --- | --- |
| Terminal Doob transform | ✓ | ✓ | 0 |
| Other law in $\mathcal{C}$ | ✓ | × | positive |
| Reflected limit | × | × | undefined |

Table S1: Representative cases under the assumptions of the correction criterion and reflected limit lemma.

The endpoint factor used in the positive noise criterion is narrower. A terminal factor $g$ defines the finite horizon Poisson representation

$$\begin{aligned} \Psi_g(x, t) &= \int_{\mathbb{R}^d} p_R(t, x; 1, y) g(y) dy \\ &= \mathbb{E}_R[g(X_1) \mid X_t = x]. \end{aligned}$$

When the terminal boundary is a component of the minimal Martin boundary, this Poisson representation can be viewed as a Martin representation supported on that component. The finite entropy bridge subclass consists of terminal boundary measures that admit an ordinary terminal factor with the required entropy integrability. The endpoint factorization criterion identifies precisely the normalized terminal factors that give finite entropy own endpoint bridges. The positive probability constrained bridge is the case $g = \mathbf{1}_{\mathcal{F}}$ when its entropy is finite. If $R_1$ is nonatomic, a pinned endpoint $\delta_y$ is singular to $R_1$. By data processing, $\mathrm{KL}(P \,\|\, R) \geq \mathrm{KL}(P_1 \,\|\, R_1) = \infty$ for every path law with $P_1 = \delta_y$, placing exact pinning in the singular extension of $\mathcal{C}$. Concentrated terminal factors provide finite entropy approximations.

**Canonical comparator and defect.** The finite entropy terminal factors parameterize the positive noise optimality preserving laws. Comparison of an arbitrary vector drift uses the canonical nonlinear projection. For an admissible law $P^c$, let $\hat{\mu}_1 = P_1^c$ and solve the Schrödinger system for the unique bridge $P_{\hat{\mu}_1}^{SB}$ from $\mu_0$ to $\hat{\mu}_1$. If its forward endpoint factor is $g$, its drift correction is $c_{\hat{\mu}_1}^{SB} = \tau \nabla \log \Psi_g$. Equation 8 gives the exact scaled defect

$$\mathfrak{D}_\tau(P^c) = \frac{1}{2} \mathbb{E}_{P^c} \int_0^1 \| c_t - c_{\hat{\mu}_1, t}^{SB} \|^2 dt.$$

This is zero exactly on the terminal factorized class. A reflected projection limit under the conditions of Section S3 is reported as singular.

**Relation to the computable test.** The Martin representation characterizes the positive harmonic potentials inside the zero defect class. The high dimensional implementation tests the defining density property directly from transition likelihood ratios. A projected positive noise process that fails absolute continuity is reported as singular before this regression is attempted.

# S5 Experimental Details

The controlled experiments were run on an Apple M4 processor with ten CPU cores and 16 GB memory under macOS

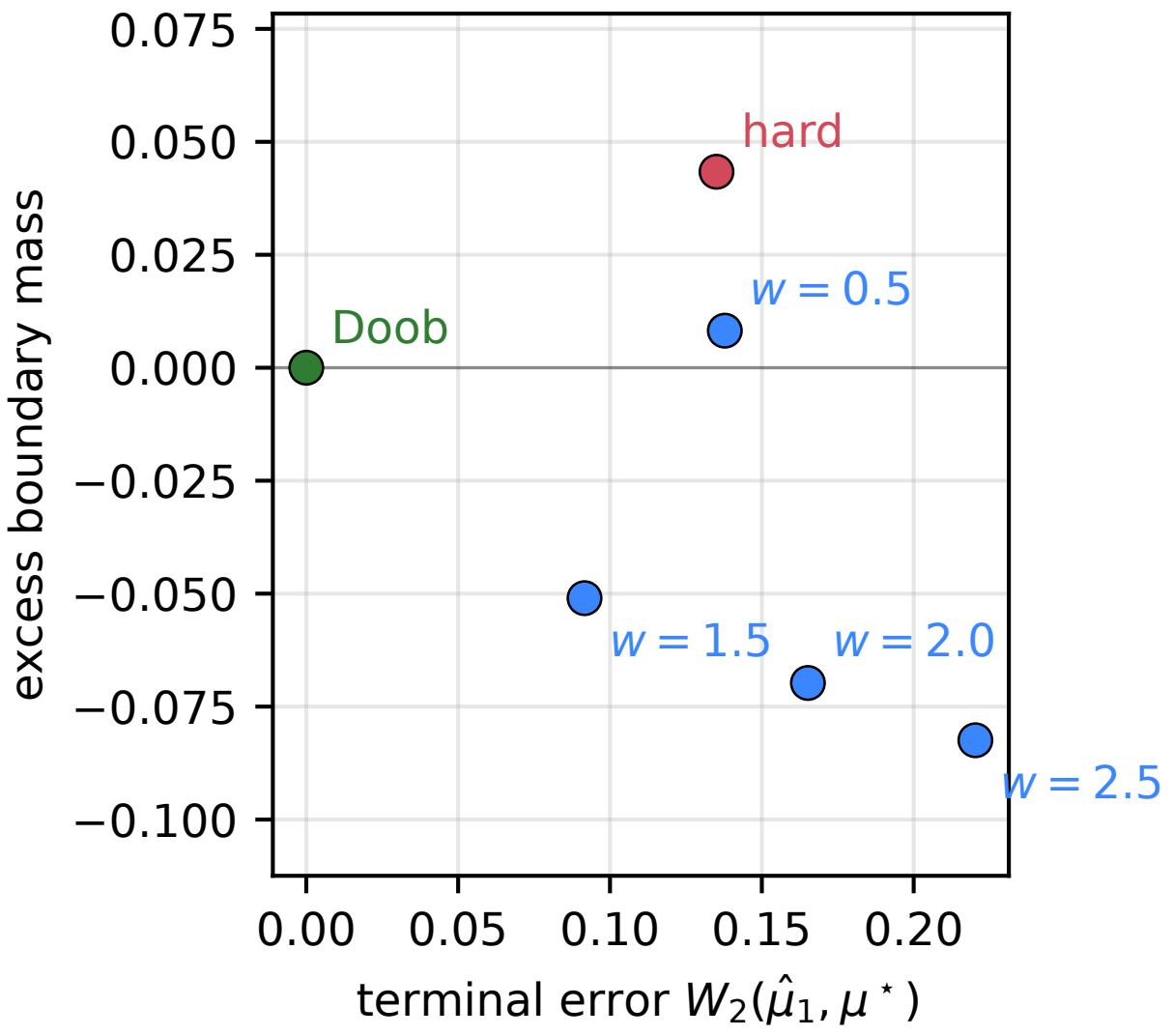


Figure S3: Terminal shadows for representative corrections in the solvable problem. The horizontal axis measures terminal distribution error and the vertical axis measures excess mass near the boundary. These axes visualize consequences of the correction but do not equal the path defect.

26.1. The tested environment used Python 3.9.6, NumPy 2.0.2, SciPy 1.13.1, and Matplotlib 3.9.4. Each stochastic controlled experiment uses the fixed NumPy seed zero. The inverse problem experiments were run on one NVIDIA L20 with 46 GB memory under Ubuntu 24.04 using Python 3.13.5, PyTorch 2.7.0, CUDA 12.8, Diffusers 0.36.0, Transformers 4.57.6, LPIPS 0.1.4, and pytorch fid 0.3.0. The PIE Bench generation and evaluation used two NVIDIA V100 GPUs with 32 GB memory each under Ubuntu 24.04. LEDITS++ used Python 3.9, PyTorch 2.0.1, and Diffusers 0.20.2. Metric evaluation used Python 3.8, PyTorch 1.13.1, and CUDA 11.7. Exact package files and commands are included in the anonymous code.

The ImageNet class guidance and nontext constraint experiments used the same two NVIDIA V100 GPUs with Python 3.12, PyTorch 2.5.1, CUDA 12.1, and torchvision 0.20.1. Both use the official ImageNet 256 ADM unconditional model and the class guidance experiment additionally uses its noisy classifier (Dhariwal and Nichol 2021). The model checkpoint MD5 is `fd9dd2335b8736d521de0aed54bd90ca`, and the classifier checkpoint MD5 is `14d3178c936a633ff1d2015652f7c040`. These weights are not redistributed.

The inverse problem model is fixed to revision `cd5c944777ea`. PIE target CLIP uses the Hugging Face ViT L 14 model at revision `32bd64288804`. Local CLIP uses the OpenAI ViT L 14 checkpoint, and the structure metric uses DINO ViT B 8 at repository commit `7c446df5b9f4`. The anonymous code records the full revisions and checkpoint hashes and supports fully local model paths.

## S5.1 High dimensional factorization calibration

For the Brownian reference from zero, let $u_\lambda(t) = m + \lambda(2t - 1)v$ with unit vectors $m$ and $v$. The temporal perturbation integrates to zero, so all values of $\lambda$ produce the same terminal law. Under the candidate law, the path log likelihood ratio can be decomposed as

$$L = \frac{1}{\sqrt{\tau}} \int_0^1 u_\lambda(t)^\top dW_t + \frac{1}{2\tau} \int_0^1 \|u_\lambda(t)\|^2 dt. \tag{52}$$

Endpoint regression removes the component determined by $W_1$. The remaining temporal component has variance $\lambda^2/(3\tau)$, hence one half of the population residual mean squared error is exactly $\lambda^2/(6\tau)$. Multiplication by $\tau$ gives

$$\mathfrak{D}_\tau^{\mathrm{fac}} = \frac{\tau}{2} \operatorname{MSE}_{\mathrm{fac}} = \frac{\lambda^2}{6} = \mathfrak{D}_\tau. \tag{53}$$

The main paper evaluates dimensions $1, 16, 64, 256, 1024$ with training counts $n = r(d + 1)$ for $r \in \{24, 48, 96\}$. Each configuration uses twenty independent replicates and $65536$ fresh held out paths. At $r = 96$, the mean absolute relative error is $1.08$ percent and the greatest dimension wise mean is $1.37$ percent. The largest numerical residual in the $\lambda = 0$ zero test is $1.14 \times 10^{-9}$. We additionally fix $d = 64$, $\lambda = 1$, and vary the training count from $128$ to $8192$. Eight independent replicates are evaluated on $10000$ fresh paths each. Figure S4 compares the correct affine endpoint class with an underfit constant class. The affine relative error falls from $101.0$ percent at $128$ paths to $1.14$ percent at $8192$ paths. The constant model remains near $302$ percent error, showing why held out residuals must be accompanied by capacity controls.

## S5.2 Gaussian noise continuum

Let the endpoints be $\mathcal{N}(\mu_0, \sigma_0^2)$ and $\mathcal{N}(\mu_1, \sigma_1^2)$, where $\mu_0 = -1$, $\mu_1 = 1$, $\sigma_0 = 0.65$, and $\sigma_1 = 1.15$. The candidate mean and standard deviation are

$$\begin{aligned} m_c(t) &= (1 - t)\mu_0 + t\mu_1 + 0.02 \sin(2\pi t), \\ s_c(t) &= (1 - t)\sigma_0 + t\sigma_1 + 0.04 \sin(\pi t). \end{aligned} \tag{54}$$

Writing $v_c = s_c^2$, the affine candidate drift is $u_c(t, x) = \dot{m}_c(t) + a_c(t)[x - m_c(t)]$, with $a_c(t) = [\dot{v}_c(t) - \tau]/[2v_c(t)]$. It realizes these moments under noise coefficient $\sqrt{\tau}$ and preserves the stated endpoints for every $\tau$. The own endpoint Gaussian bridge has linear mean and variance

$$v_\tau^\star(t) = (1 - t)^2 v_0 + t^2 v_1 + t(1 - t)\sqrt{\tau^2 + 4v_0 v_1}. \tag{55}$$

For a Gaussian moment path, its scaled control action is

$$J_\tau(m, v) = \frac{1}{2} \int_0^1 \left[ \dot{m}(t)^2 + \frac{[\dot{v}(t) - \tau]^2}{4v(t)} \right] dt. \tag{56}$$

Thus the exact reference is $\mathfrak{D}_\tau = J_\tau(m_c, v_c) - J_\tau(m^\star, v_\tau^\star)$. At zero noise this is the dynamic transport action gap.

We use noise levels $\{1/64, 1/32, 1/16, 1/8, 1/4, 1/2, 1\}$ and $256$ exact Gaussian transitions. Each positive noise cell uses $16384$ training paths, $16384$ independent held out paths, and twenty replicates. Quadratic endpoint features are fitted

only on the training paths. At zero noise, a quadratic Gaussian transport dual is fitted on 262144 endpoint pairs and its boundary payoff is evaluated with the candidate action on 262144 independent trajectories. The greatest positive noise mean relative error is $3.03$ percent, while the mean deterministic estimate differs from $\mathfrak{D}_0$ by $0.032$ percent. A log fit of $\mathfrak{D}_0 - \mathfrak{D}_\tau$ over $\tau \leq 1/4$ gives slope $1.986$.

### S5.3 SiT noise continuum protocol

The modern backbone experiment uses the official SiT XL 2 ImageNet 256 checkpoint at repository commit `cd0ba2a` (Ma et al. 2024; Deng et al. 2009). The ImageNet images are obtained through the official research access procedure and are not redistributed. All runs use classifier free guidance scale four, 100 integration steps, and the same network weights. Let $v_t$ be the predicted interpolant velocity and let $s_t = (tv_t - x_t)/(1 - t)$ be the linear interpolant score. The reference drift and diffusion are

$$f_t^\tau = v_t + \frac{\tau}{2} s_t, \qquad dX_t = f_t^\tau dt + \sqrt{\tau}\, dW_t. \tag{57}$$

Thus $\tau = 0$ is the probability flow ordinary differential equation and every positive value uses the same interpolant Transformer as a stochastic sampler. Heun integration is used at zero noise and Euler Maruyama is used at positive noise.

The SiT experiments used two NVIDIA Tesla V100 SXM2 GPUs with 32 GB memory each under Ubuntu 24.04.3 and CUDA 12.1. Inpainting and super resolution were assigned to separate GPUs. The environment used Python 3.12.3, PyTorch 2.5.1, torchvision 0.20.1, NumPy 1.26.4, SciPy 1.12.0, timm 0.9.16, and Diffusers 0.38.0.

The two conditional tasks operate in the Stability VAE latent space. Inpainting removes the central half width square. Super resolution uses average pooling with factor four. If $A$ is the measurement and $y = Ax_{\mathrm{gt}}$, the predicted clean latent is $\widehat{x} = x_t + (1 - t)v_t$. Full and relaxed corrections use

$$u_t^{\mathrm{proj}} = w(t)\alpha \frac{A^\dagger(y - A\widehat{x})}{1 - t}, \tag{58}$$

with $\alpha = 1$ and $0.25$, respectively. DPS uses

$$u_t^{\mathrm{DPS}} = -w(t)\gamma \nabla_{x_t} \frac{1}{2} \|A\widehat{x} - y\|^2. \tag{59}$$

The strength $\gamma$ is one for inpainting and four for super resolution. A feasibility sweep fixed these values before the main quality metrics. The three schedules are $w_{\mathrm{early}}(t) = 2(1-t)$, $w_{\mathrm{uniform}}(t) = 1$, and $w_{\mathrm{late}}(t) = 2t$. Each task and noise value contains no correction, full correction, three relaxed schedules, and three DPS schedules.

Each diagnostic configuration uses 48 conditions spread uniformly over the 1000 ImageNet classes and eight paths per condition. Condition $j$ uses class $\lfloor 1000j/48 \rfloor$, while the independent quality cohort uses class $j$ for $j \in \{0, \ldots, 999\}$. Initial noise and every Brownian increment are generated from a per path seed, so all corrections receive identical randomness independent of batching. For $\tau > 0$, one Euler transition has reference and corrected densities

$$\begin{aligned} r_k &= \mathcal{N}(x_k + f_k^\tau \Delta t, \tau \Delta t I), \\ p_k^u &= \mathcal{N}(x_k + (f_k^\tau + u_k)\Delta t, \tau \Delta t I). \end{aligned} \tag{60}$$

The equal covariance Gaussian transitions are mutually absolutely continuous, so the experiment uses the log residual from the equivalent law corollary. Their log density ratio is accumulated in float32 along every path. The conditional endpoint networks receive the initial or terminal latent, the observation, measurement mask, and ImageNet class. Four paths per condition train the model, two select the checkpoint and predictor capacity, and two form the untouched test set. Both the prediction residual and its unbiased within context variance normalizer are evaluated on the test paths. Convolutional widths 24 and 48 provide the reported capacity check. A context mean predictor is included as a validation selected finite sample baseline. Confidence intervals jointly resample the residual and normalizer over the 48 test conditions.

At zero noise we store eight evenly spaced state, base velocity, and correction tuples per path. The conditional potential uses a spatial convolutional encoder, class embedding, and sinusoidal time features. Training first fits the correction gradient and HJB equality and then maximizes the empirically feasible dual value. A constant slack equal to the largest positive held out HJB residual enforces feasibility on the recorded collocation set. We report the action duality gap, its normalization by candidate action, the positive HJB residual, and two potential widths. At positive noise, the reported path score is the scaled log factorization defect divided by the 4096 latent dimensions. The direct endpoint dual objective in Equation 27 provides an independent global ranking comparison on the same held out split. The reported local scores and selected identities agree with the held out class restricted global objective. For these Gaussian transitions, Theorem S1 supplies the applicable condition level finite sample construction. At zero noise, selection uses the action duality gap divided by the same dimension. The normalized residuals remain zero tests.

The repeated path cohort supplies LPIPS, PSNR, target class confidence, conditional LPIPS diversity, and runtime. Feasibility requires the constraint error to be at most ten percent of the uncorrected error for the same task and noise level. This relative rule is fixed before image metrics are read. FID and KID use 10000 previously unseen outputs per comparison at noise zero and one, balanced over ImageNet classes. The independent cohort also samples the uncorrected reference at both noise levels, allowing the relative feasibility rule to be checked without reusing the diagnostic conditions. This separation prevents repeated conditional paths from inflating the effective sample count of the target distribution. Statistical comparisons use paired class bootstrap with 10000 resamples for per condition LPIPS, PSNR, and class confidence. We call a change an improvement or decrease only when its 95 percent interval excludes zero. FID and KID summarize distribution level quality descriptively and are accompanied by KID estimator uncertainty rather than treated as paired per image tests.

### S5.4 Independent SiT quality results

The independent quality cohort confirms that the frozen selection generalizes beyond the diagnostic conditions. At noise zero and one, selected FID 10k is 34.7 for inpainting and 47.0 for super resolution. Relaxed correction gives 60.6

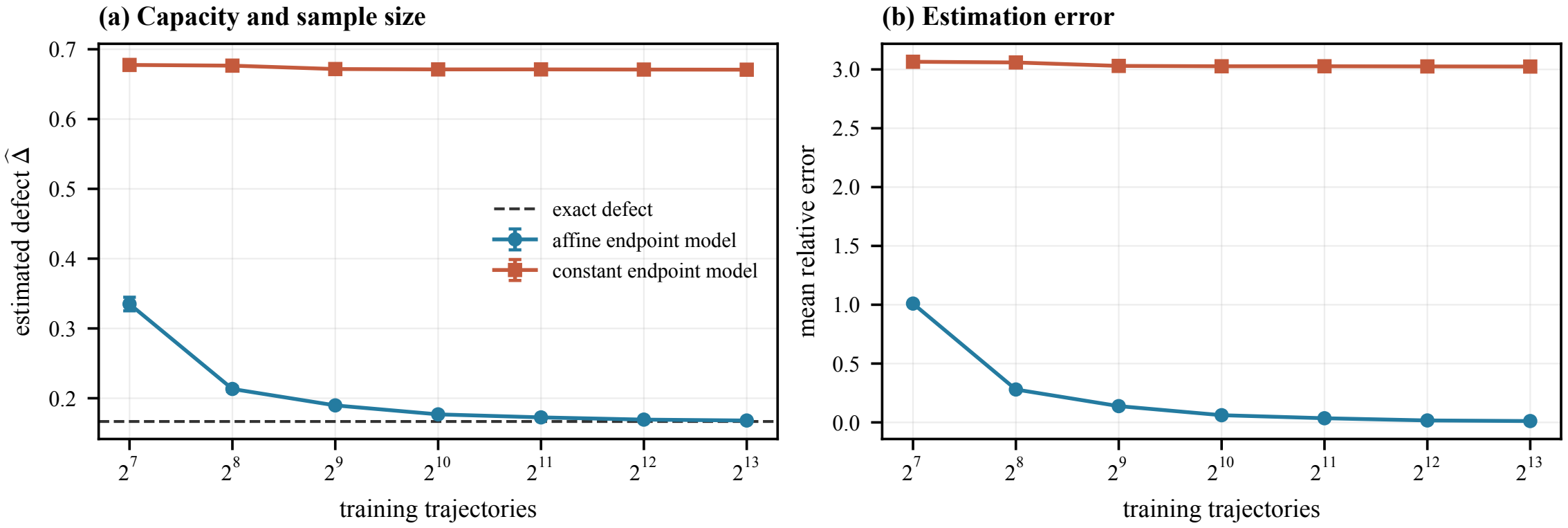


Figure S4: Sample complexity and endpoint model capacity at $d = 64$ and $\lambda = 1$. Error bars in panel (a) are standard errors over eight replicates. The affine model approaches the exact defect as the number of trajectories grows, while an underfit constant endpoint model retains a large residual.

and 60.0, while DPS gives 60.0 and 58.9. The corresponding selected KID values are $1.5 \times 10^{-4}$ and $1.3 \times 10^{-3}$, below every alternative correction. Full correction also remains within the relative constraint threshold with errors 0.006 and 0.001. Its runtime matches relaxed correction, whereas DPS takes about 2.5 times longer.

Paired bootstrap over the 1000 classes gives selected minus relaxed LPIPS intervals $[-0.204, -0.198]$ for inpainting and $[-0.117, -0.108]$ for super resolution. The selected method wins on 100.0 percent and 96.7 percent of classes after averaging the two noise levels. Against DPS, the intervals are $[-0.298, -0.284]$ and $[-0.104, -0.093]$, with win rates 99.6 percent and 94.2 percent. Selected minus relaxed PSNR intervals are $[1.98, 2.18]$ and $[0.84, 1.01]$ decibels. Two sided paired Wilcoxon tests agree with every reported LPIPS and PSNR improvement, with $p < 4 \times 10^{-78}$. Target class confidence increases for inpainting. For super resolution, its paired difference from relaxed correction and DPS includes zero, so the reconstruction gain is not attributed to stronger class steering.

To select qualitative cases without visual screening, we average the paired LPIPS improvement over noise zero and one for every class. The median case is nearest the fiftieth percentile of improvement. The clear case is nearest the ninetieth percentile of improvement. The difficult case is nearest the ninetieth percentile of selected LPIPS. We never select extrema, and ties use the lowest cohort index after excluding earlier cases. This rule yields the six conditions in Figure S5. It changes only presentation because the correction policy was already frozen from the disjoint diagnostic cohort.

Figure S7 fixes the target and each task observation while varying only the path seed. This separates repeatability across stochastic paths from generalization across the independent conditions in Figure S6.

## S5.5 SD3 Medium high resolution validation

We evaluate Stable Diffusion 3 Medium at 1024 pixels (Esser et al. 2024) with its rectified flow sampler. Center and irregular inpainting use the SD3 inpainting ControlNet, while fourfold super resolution uses the SD3 tile ControlNet. Every run uses 28 integration steps, classifier free guidance scale seven, and identical task conditions and path seeds across candidates. The candidate set contains no correction, a uniform relaxed correction, a late relaxed correction, full correction, and DPS (Chung et al. 2023). The uniform strengths are 0.25 for inpainting and 0.5 for super resolution. The late relaxation and DPS strengths are 0.5.

The diagnostic data contain disjoint training, validation, and test partitions with four conditions and two path seeds per partition. Potential capacity and checkpoints are selected on validation data only. The recovered endpoint dual explains 75, 80, and 66 percent of selected candidate action for center inpainting, irregular inpainting, and fourfold super resolution, respectively, while satisfying the held out HJB tolerance. The recovered endpoint dual changes the action only selection in both inpainting tasks. The reported path score therefore subtracts the recovered endpoint dual from candidate control action. Feasibility is fixed at 30 percent of the uncorrected test residual for each task. The resulting policy selects uniform relaxation at strength 0.25 for both inpainting tasks and strength 0.5 for super resolution. The policy and its tolerance are frozen before any independent quality output or metric is read.

The quality cohort consists of 64 unseen COCO conditions with two fixed seeds per condition (Lin et al. 2014). We report LPIPS on the edited or reconstructed task region, full image PSNR, DINO similarity, observation error, conditional LPIPS diversity between seeds, and mean runtime per output. Confidence intervals resample the 64 conditions as clusters. Significance tests use two sided paired Wilcoxon tests at the condition level followed by Holm correction over all reported candidate and metric comparisons.

Every frozen selection remains feasible on the independent cohort and belongs to the empirical observation error and LPIPS Pareto set. Relative to late relaxation, selected minus baseline LPIPS is $-0.0011$ for center inpainting and $-0.0033$ for irregular inpainting, with Holm adjusted $p = 0.0078$ and $p = 1.7 \times 10^{-8}$. For super resolution, the selected correction

Table S2: Independent ImageNet quality averaged over noise zero and one. FID 10k and KID use 10000 output and target samples per comparison, while the remaining metrics use one condition per class. Bold marks diagnostic selection.

| Task | Policy | Rel. error ↓ | FID 10k ↓ | KID ↓ | LPIPS ↓ | Conf. ↑ | Diversity ↑ |
|---|---|---|---|---|---|---|---|
| Inpaint | Diagnostic selection | 0.042 | **34.7** | **0.00015** | **0.214** | **0.442** | 0.351 |
| | Fixed full (2024) | **0.006** | 39.4 | 0.00031 | 0.228 | 0.418 | 0.241 |
| | Action only | 0.061 | 42.8 | 0.00071 | 0.245 | 0.431 | 0.343 |
| | Relaxed correction (2024) | 0.073 | 60.6 | 0.00480 | 0.429 | 0.373 | **0.356** |
| | DPS (2023) | 0.189 | 60.0 | 0.00330 | 0.519 | 0.374 | 0.480 |
| SR $4\times$ | Diagnostic selection | 0.038 | **47.0** | **0.00130** | **0.438** | **0.440** | 0.551 |
| | Fixed full (2024) | **0.001** | 52.1 | 0.00190 | 0.475 | 0.427 | 0.496 |
| | Action only | 0.044 | 50.9 | 0.00170 | 0.468 | 0.435 | 0.545 |
| | Relaxed correction (2024) | 0.041 | 60.0 | 0.00420 | 0.588 | 0.436 | **0.577** |
| | DPS (2023) | 0.172 | 58.9 | 0.00470 | 0.574 | 0.432 | 0.567 |

Table S3: Independent SD3 Medium evaluation at 1024 pixels. The dagger marks the correction frozen by the path diagnostic before image quality evaluation. Diversity is conditional LPIPS across fixed seeds.

| Task | Correction | Constraint ↓ | LPIPS ↓ | PSNR ↑ | DINO ↑ | Diversity ↑ | Time ↓ |
|---|---|---|---|---|---|---|---|
| Center inpainting | No correction | 3.34e-03 | 0.179 | 16.22 | 0.731 | 0.181 | 12.2 |
| | **Uniform relaxed 0.25** † | 5.71e-04 | 0.178 | 16.85 | 0.744 | 0.161 | 21.2 |
| | Late relaxed 0.5 | 4.23e-04 | 0.179 | 16.84 | 0.750 | 0.156 | 21.0 |
| | Full correction | 3.00e-04 | 0.186 | 17.42 | 0.754 | 0.149 | 21.2 |
| | DPS (Chung et al. 2023) | 9.25e-04 | 0.176 | 16.60 | 0.739 | 0.173 | 34.0 |
| Irregular inpainting | No correction | 3.37e-03 | 0.209 | 18.20 | 0.813 | 0.194 | 12.4 |
| | **Uniform relaxed 0.25** † | 6.03e-04 | 0.206 | 19.04 | 0.833 | 0.172 | 21.0 |
| | Late relaxed 0.5 | 4.43e-04 | 0.210 | 19.00 | 0.835 | 0.167 | 21.2 |
| | Full correction | 3.19e-04 | 0.230 | 19.40 | 0.832 | 0.149 | 21.0 |
| | DPS (Chung et al. 2023) | 1.09e-03 | 0.199 | 18.75 | 0.821 | 0.186 | 34.2 |
| Fourfold super resolution | No correction | 1.95e-02 | 0.596 | 16.41 | 0.663 | 0.472 | 7.7 |
| | **Uniform relaxed 0.5** † | 4.75e-04 | 0.589 | 23.95 | 0.957 | 0.309 | 16.7 |
| | Late relaxed 0.5 | 1.65e-03 | 0.548 | 22.82 | 0.876 | 0.351 | 16.5 |
| | Full correction | 1.86e-04 | 0.606 | 24.60 | 0.989 | 0.257 | 16.7 |
| | DPS (Chung et al. 2023) | 2.27e-03 | 0.487 | 23.23 | 0.874 | 0.349 | 29.3 |

reduces observation error by $0.00117$ and improves PSNR by $1.13$ decibels and DINO similarity by $0.081$, while LPIPS increases by $0.041$. Relative to full correction, selection lowers LPIPS by $0.0083$, $0.0233$, and $0.0178$ across the three tasks. These differences are significant after Holm correction. The result supports feasible path selection as a Pareto decision rather than optimization of any one image metric.

The main qualitative condition is fixed automatically as the condition nearest the median joint LPIPS improvement over late relaxation across irregular inpainting and super resolution. The lower fixed seed is displayed. This rule changes presentation only and leaves the frozen policy, aggregate metrics, and statistical tests unchanged.

### S5.6 EDM2 stochastic transition validation

We use the official EDM2 ImageNet 512 conditional and unconditional networks (Karras et al. 2024). To retain closed form transition densities, we run an explicit reverse stochastic differential equation in variance time rather than the official deterministic Heun sampler. With decreasing variance increment $\delta s_k$, the reference and corrected transitions are

$$
\begin{aligned}
r_k &= \mathcal{N}\left(x_k + \frac{1+\tau}{2}\delta s_k\, s_k(x_k),\ \tau\delta s_k I\right), \\
p_k^u &= \mathcal{N}\left(x_k + \frac{1+\tau}{2}\delta s_k\, s_k(x_k) + \delta s_k u_k,\ \tau\delta s_k I\right),
\end{aligned}
\tag{61}
$$

where $s_k$ is the conditional EDM2 score and $u_k$ is an additional classifier free correction obtained from the conditional and unconditional denoisers. We use $\tau = 0.25$, 128 transitions, 32 ImageNet classes, and eight paths per class. The reference, uniform strength $0.2$, and uniform, early, and late strength $0.4$ candidates share every initial state and Gaussian increment.

The exact Gaussian log density ratio and control action are accumulated along every path. Four paths per class fit the conditional endpoint factorization model, two select between the endpoint network and class mean predictor, and two remain held out. Widths 24 and 48 form the capacity check. Across all corrected candidates, the largest relative difference between the empirical mean likelihood ratio and

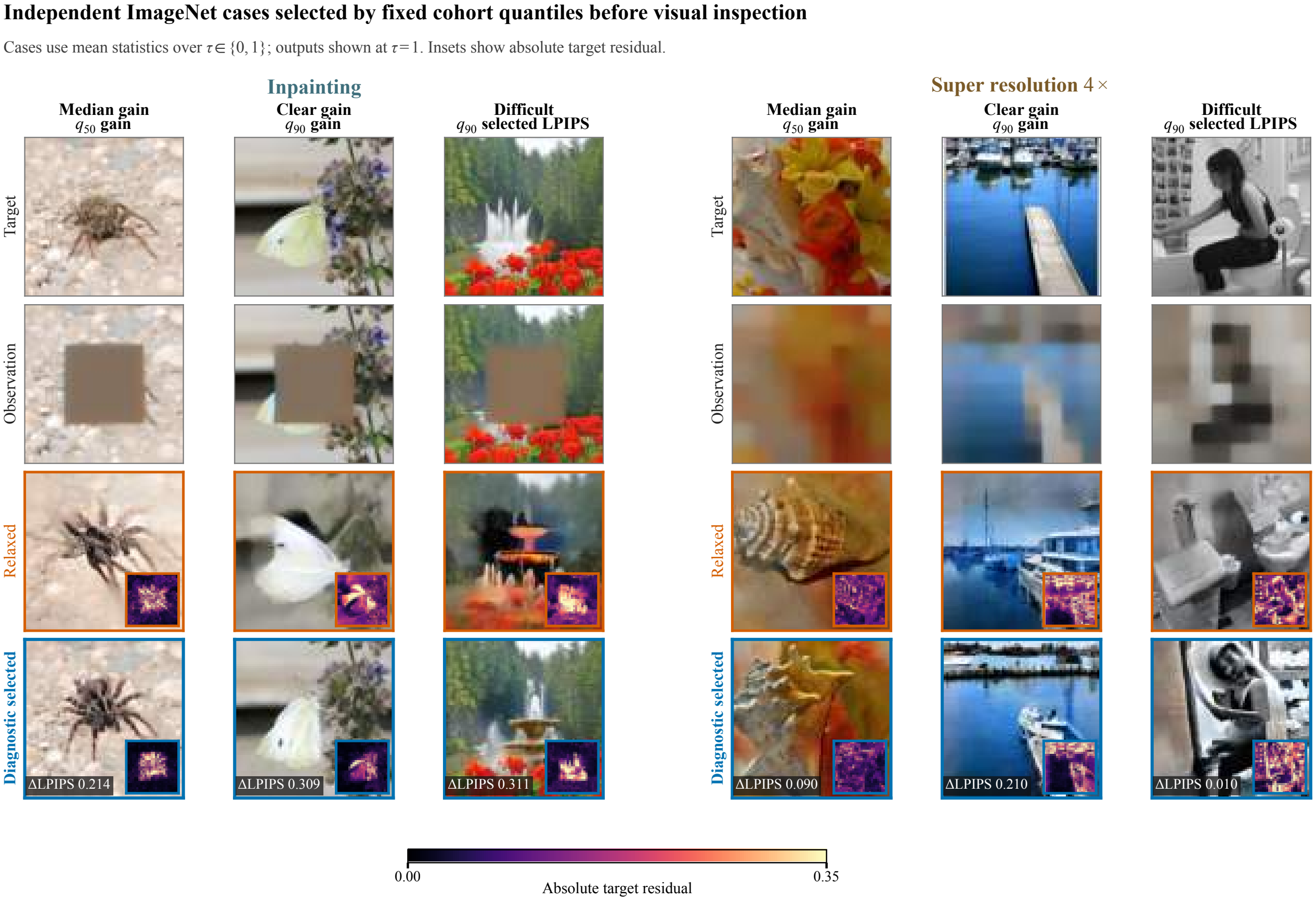


Figure S5: Quantile selected examples from the independent ImageNet cohort. Cases are fixed before visual inspection using mean statistics over noise zero and one, while outputs are shown at noise one. Insets use a common absolute target residual scale. Positive $\Delta$LPIPS is relaxed correction minus diagnostic selection. The difficult column shows high selected LPIPS rather than a visually chosen failure or success.

relative entropy action is $1.34$ percent.

At equal correction strength, the width $48$ diagnostic is $26.0$ for early guidance, compared with $2293.7$ for uniform guidance and $30982.1$ for late guidance. The corresponding class bootstrap intervals are $[16.95, 36.56]$, $[989.21, 4501.71]$, and $[9262.36, 68594.88]$. Thus early guidance has an $88$ fold and $1191$ fold smaller diagnostic. Width $24$ gives the same ordering with values $25.5$, $2958.2$, and $38938.4$.

Terminal evidence does not reveal this separation. Target class probabilities are $0.309$, $0.313$, and $0.316$, Top 1 accuracies are $0.762$, $0.793$, and $0.750$, and feature diversities are $0.491$, $0.485$, and $0.494$ for uniform, early, and late strength $0.4$. For early guidance against either equal strength baseline, two sided paired Wilcoxon tests over class means followed by Holm correction find no significant difference in target probability, Top 1, prediction entropy, or diversity. Figure S8 therefore isolates the intended diagnostic use: paired terminal samples and standard terminal metrics remain comparable while held out path diagnostics differ by orders of magnitude.

### S5.7 Exact same endpoint control

For the Brownian reference started at zero, consider $dX_t = c_t^\lambda dt + dW_t$ with $c_t^\lambda = 1 + \lambda(2t - 1)$. Since $\int_0^1 c_t^\lambda dt = 1$, every schedule has terminal law $\mathcal{N}(1, 1)$. The bridge induced by these endpoints has constant drift one. Its exact defect is therefore

$$\Delta_{\text{opt}} = \frac{1}{2} \int_0^1 |\lambda(2t - 1)|^2 \, dt = \frac{\lambda^2}{6}.$$

The path mean is $t + \lambda(t^2 - t)$, whose maximum absolute deviation from the bridge mean $t$ is $|\lambda|/4$. Figure S9 visualizes this endpoint identical control.

### S5.8 Solvable one dimensional case and the margin sweep

We take a Brownian reference with volatility $\sigma$, start $x_0$, and half line feasible set $\mathcal{F} = [a, \infty)$, so the margin is $\beta = (x_0 - a)/\sigma$. The gold standard is the truncated normal $\mu^\star \propto \phi_\sigma(y - x_0)\mathbf{1}_{y \geq a}$. The continuous limit of the projection scheme $x_{k+1} = \max(x_k + \text{step}, a)$ is the reflected

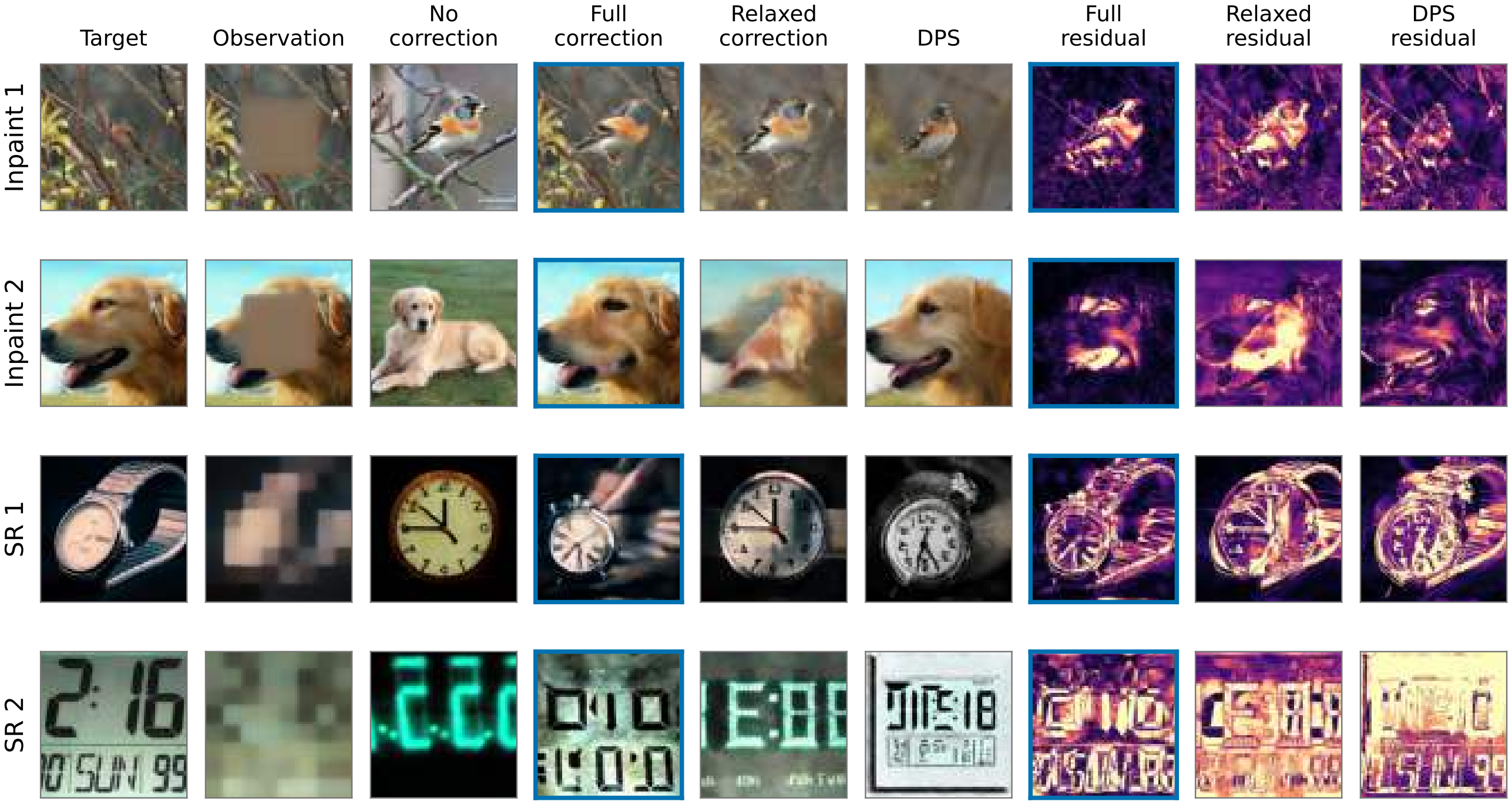


Figure S6: SiT outputs and fixed scale absolute target residual maps at noise level one. Each row uses an independent ImageNet condition. Residual color maps share the range from zero to 0.35. Blue borders mark the method selected without reading image metrics.

Table S4: Controlled stochastic EDM2 ImageNet 512 validation at $\tau = 0.25$. Diagnostics use held out paths and width 48 endpoint networks. Diversity is mean within class ResNet feature distance across eight paths. Bold marks the lowest nonzero diagnostic.

| Correction | Path diagnostic ↓ | Scaled action ↓ | Target prob. ↑ | Top 1 ↑ | Entropy ↓ | Diversity ↑ |
| --- | --- | --- | --- | --- | --- | --- |
| Reference | 0.0 | 0.0 | 0.174 | 0.516 | 5.089 | 0.578 |
| Uniform 0.2 | 187.6 | 34.4 | 0.257 | 0.664 | 4.852 | 0.533 |
| Uniform 0.4 | 2293.7 | 140.4 | 0.309 | 0.762 | 4.695 | 0.491 |
| **Early 0.4** | 26.0 | 12.6 | 0.313 | 0.793 | 4.668 | 0.485 |
| Late 0.4 | 30982.1 | 461.3 | 0.316 | 0.750 | 4.672 | 0.494 |

normal $\hat{\mu}_1(y) = \phi_\sigma(y - x_0) + \phi_\sigma(y - (2a - x_0))$ for $y \geq a$, obtained by the method of images. We sweep $\beta$ from 0 to 4 and compute $W_2(\hat{\mu}_1, \mu^\star)$ and $\mathrm{KL}(\hat{\mu}_1 \,\|\, \mu^\star)$ by numerical quadrature on the two closed form densities. Table S5 reports the result. The distance is zero at $\beta = 0$ and as $\beta \to \infty$ and is maximal near $\beta = 0.75$, where $W_2 \approx 0.132$ and the relative entropy is about $0.018$. This gives the nonmonotone margin effect in closed form.

### S5.9 Extended toy: soft against hard, and the budget

We simulate the one dimensional half line process above with $4 \times 10^4$ particles. For the soft correction we integrate the Doob drift $\frac{\sigma}{\sqrt{1-t}} \frac{\phi(z_t)}{\Phi(z_t)}$ with $z_t = (x_t - a)/(\sigma\sqrt{1-t})$, stopping just before $t = 1$ to avoid the terminal singularity. For the hard correction we apply $\max(\cdot, a)$ at a chosen subset of steps. As the number of steps grows, the soft terminal law converges to the gold standard while the hard terminal law converges to the reflected law, leaving the structural plateau of Figure S10. Sweeping the projection budget reveals an interior optimum: under correction allows drift toward the unknown region, while over correction ratchets the mean past the gold standard.

### S5.10 Dimension scaling under two constraint geometries

We compare a convex constraint, the inside of a ball of radius $R$, against a nonconvex one, the outside of the same ball, in dimensions $d \in \{2, 5, 10, 20\}$. We set $R$ to the median of the chi distribution in each dimension, so the feasibility probability is about one half. The gold standard is the standard normal restricted to the constraint by rejection sampling. The Doob correction uses the closed form drift $c = (m_{\mathcal{F}} - x)/(1 - t)$, where $m_{\mathcal{F}} = \mathbb{E}[Y \mid Y \in \mathcal{F}]$ for $Y \sim \mathcal{N}(x, \tau(1 - t)I)$ is

| $\beta$ | 0.00 | 0.25 | 0.50 | 0.75 | 1.00 | 1.50 | 2.00 | 3.00 | 4.00 |
|---|---|---|---|---|---|---|---|---|---|
| $W_2(\hat{\mu}_1, \mu^\star)$ | 0.000 | 0.080 | 0.120 | **0.132** | 0.126 | 0.087 | 0.047 | 0.008 | 0.001 |
| $\mathrm{KL}(\hat{\mu}_1 \,\Vert\, \mu^\star)$ | 0.000 | 0.007 | 0.015 | **0.018** | 0.017 | 0.009 | 0.003 | 0.000 | 0.000 |

Table S5: Structural bias of hard projection against the margin $\beta$, in the solvable one dimensional case. The bias vanishes at both ends and is maximal at an intermediate margin.

estimated by a small Monte Carlo average. We measure the energy distance to the gold standard over $3$ to $4 \times 10^3$ samples; Table S6 reports the values. The Doob drift stays near the gold terminal law in every tested dimension and for both constraints. The terminal bias of hard projection remains small for the inside ball but grows steeply for the outside ball and exceeds the no correction baseline at $d = 20$.

### S5.11 Budget and schedule

On the one dimensional half line problem we fix a projection budget, the number of corrected steps, and compare placements: uniform spacing, early, late, and a heuristic that places corrections where the Doob drift is largest. Table S7 reports the distance to the gold standard. At small budget a uniform placement is best and the optimum is near three corrected steps, while over correction degrades the result. No simple schedule we tried beats the uniform one. The full Doob correction, evaluated separately, has distance $0.034$ and dominates every listed hard projection schedule.

| constraint | method | $d$=2 | $d$=5 | $d$=10 | $d$=20 |
|---|---|---|---|---|---|
| convex | hard projection | 0.007 | 0.008 | 0.016 | 0.013 |
| convex | Doob drift | 0.002 | 0.004 | 0.008 | 0.009 |
| nonconvex | hard projection | 0.014 | 0.044 | 0.079 | **0.125** |
| nonconvex | Doob drift | 0.005 | 0.009 | 0.007 | 0.010 |
| nonconvex | no correction | 0.108 | 0.055 | 0.051 | 0.041 |

Table S6: Terminal energy distance to the gold standard against dimension $d$. Hard projection remains close for the tested inside ball but its bias grows steeply for the outside ball and exceeds the no correction baseline at $d = 20$. The Doob drift stays close throughout. This endpoint comparison complements the path diagnostics.

| $K$ | 2 | 3 | 5 | 10 | 20 |
|---|---|---|---|---|---|
| $W_2$, uniform hard projection | 0.217 | **0.180** | 0.185 | 0.222 | 0.261 |

Table S7: Distance $W_2$ to the gold standard against the projection budget $K$, uniform placement. The optimum is interior near $K = 3$ and over projection degrades the result. The separately evaluated full Doob correction attains $0.034$, and full projection at $K = 100$ attains $0.306$.

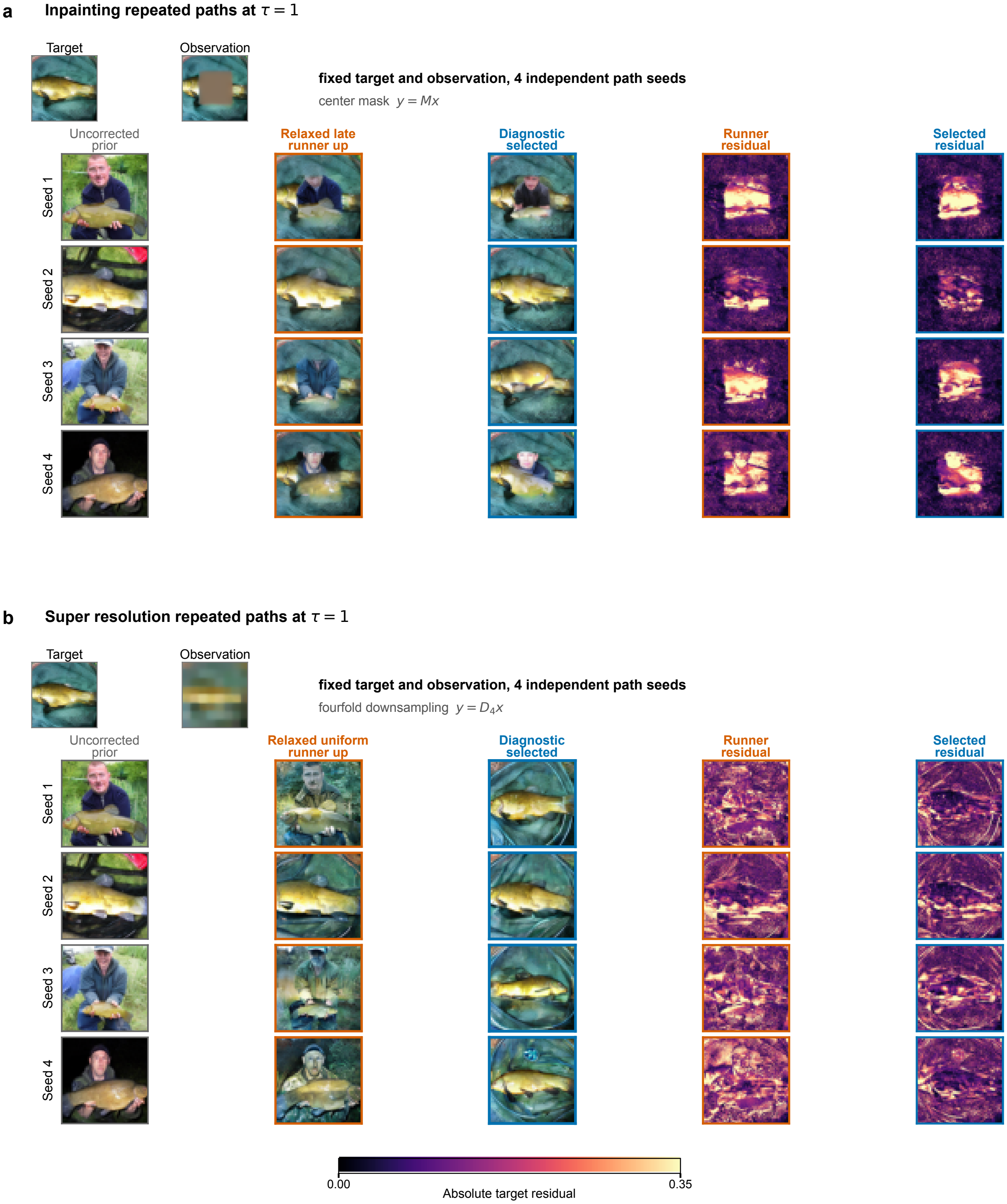


Figure S7: Repeated path evidence at noise level one for one ImageNet target under two observation operators. The target and task observation are fixed across all four rows, and each row shares one independent path seed across the uncorrected prior, relaxed runner up, and diagnostic selected correction. Runner and selected residuals use the same fixed range from zero to 0.35. The selection was frozen from path diagnostics before these images were inspected.

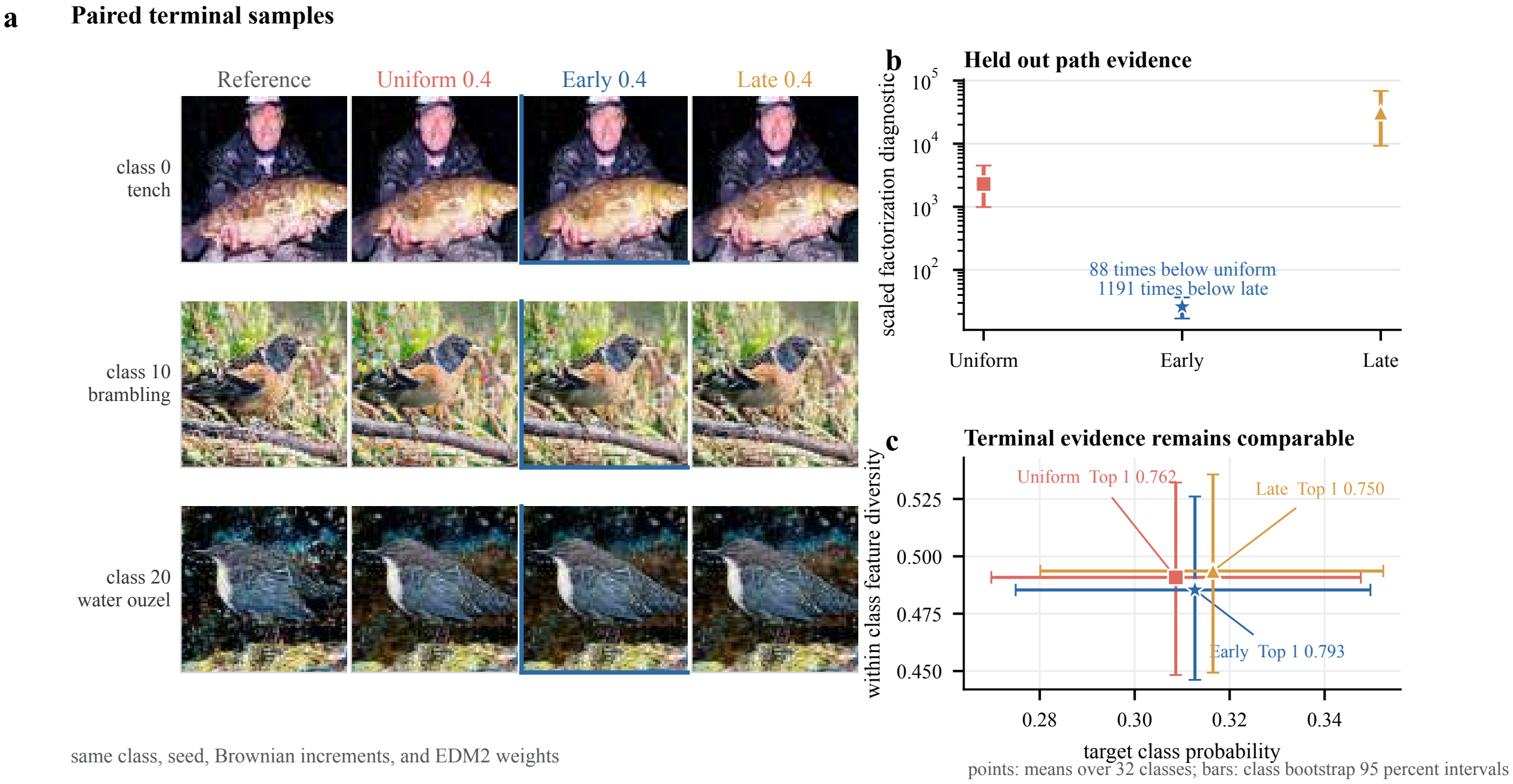


Figure S8: Stochastic EDM2 ImageNet 512 validation at $\tau = 0.25$. Panel a shows three classes fixed in advance and replicate zero under paired initial noise and Gaussian increments. Panel b reports width 48 factorization diagnostics and class bootstrap 95 percent intervals. Panel c compares target class probability and within class feature diversity; labels report Top 1 accuracy. Each point summarizes 32 classes with eight paths per class.

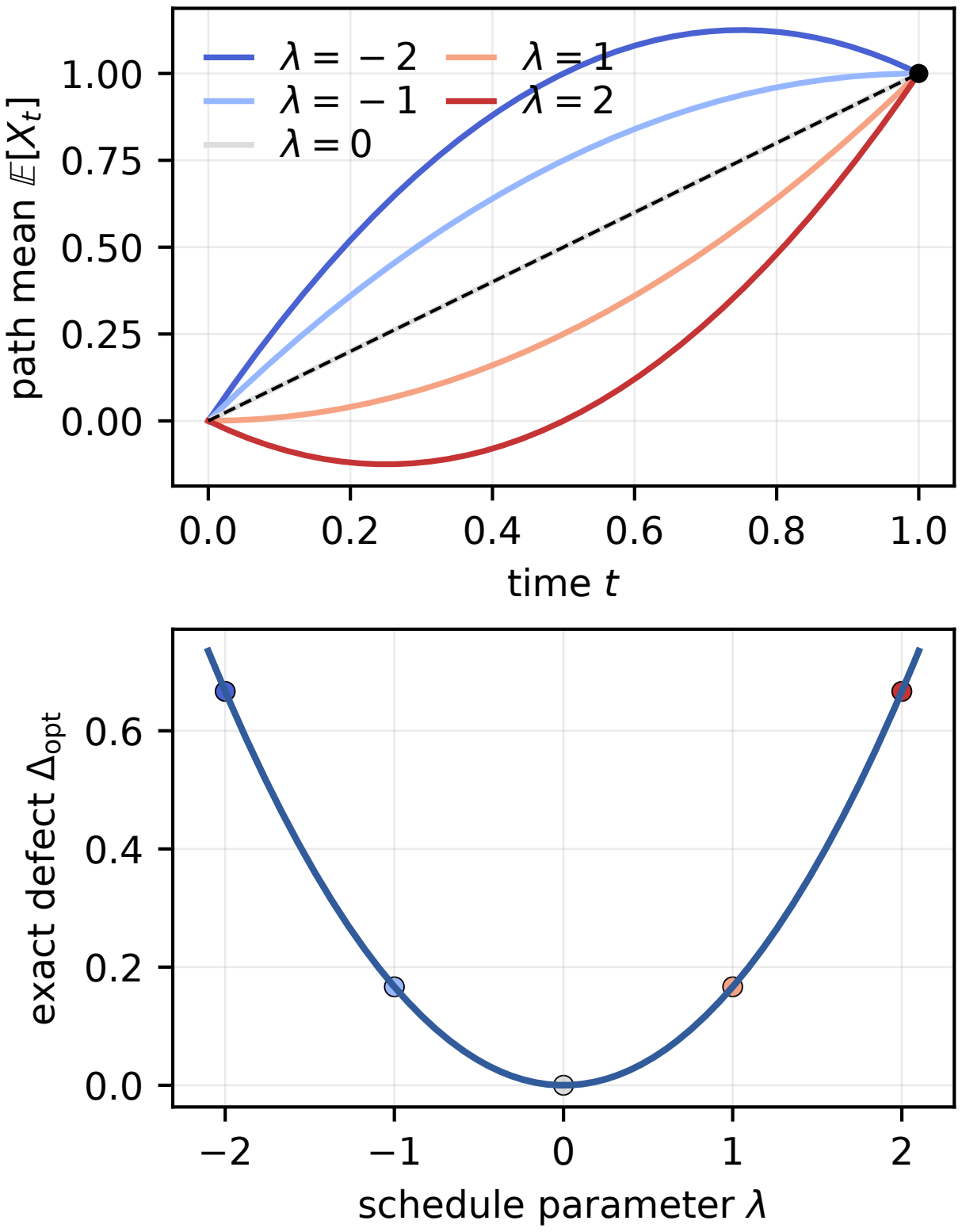


Figure S9: Identical endpoint laws do not identify path optimality. All five controls end at $\mathcal{N}(1, 1)$, while their mean paths differ and their exact defects follow $\lambda^2/6$.

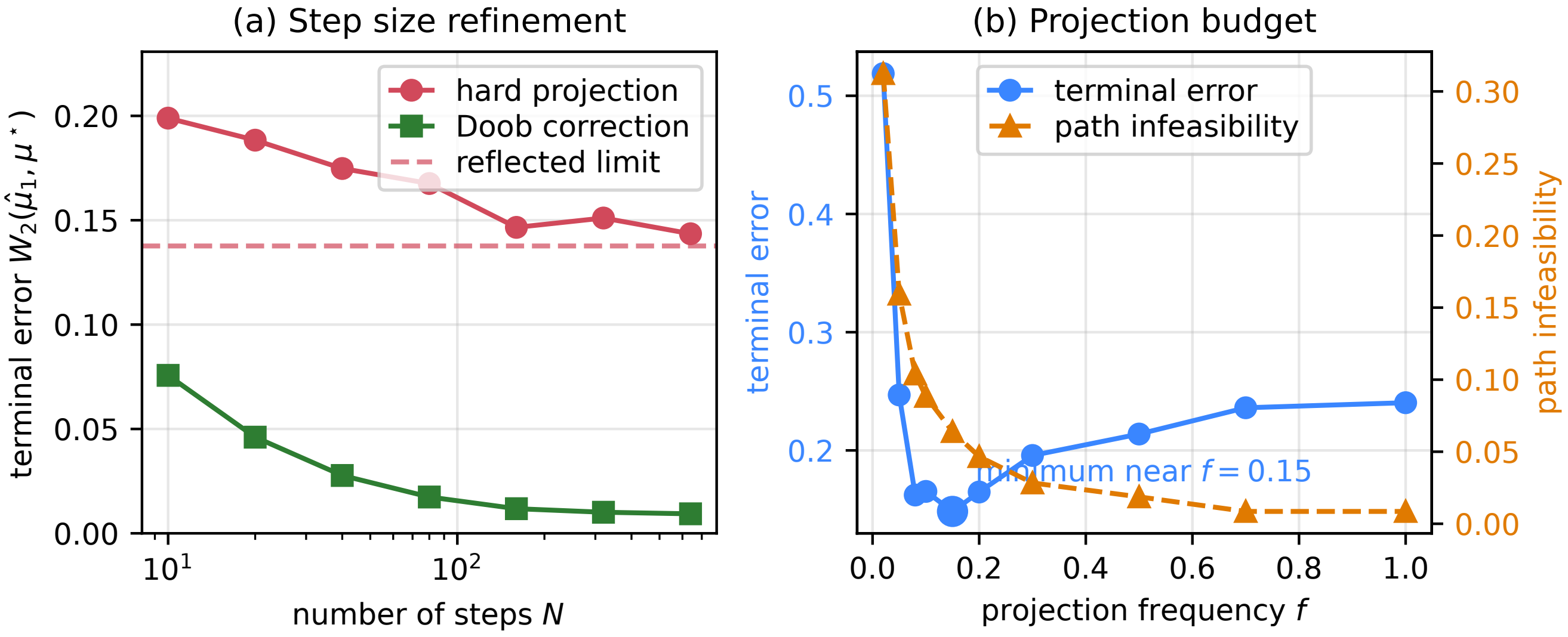


Figure S10: Stochastic controlled validation. Hard projection retains nonvanishing terminal bias as the step size shrinks, while a finite projection budget has an interior optimum.

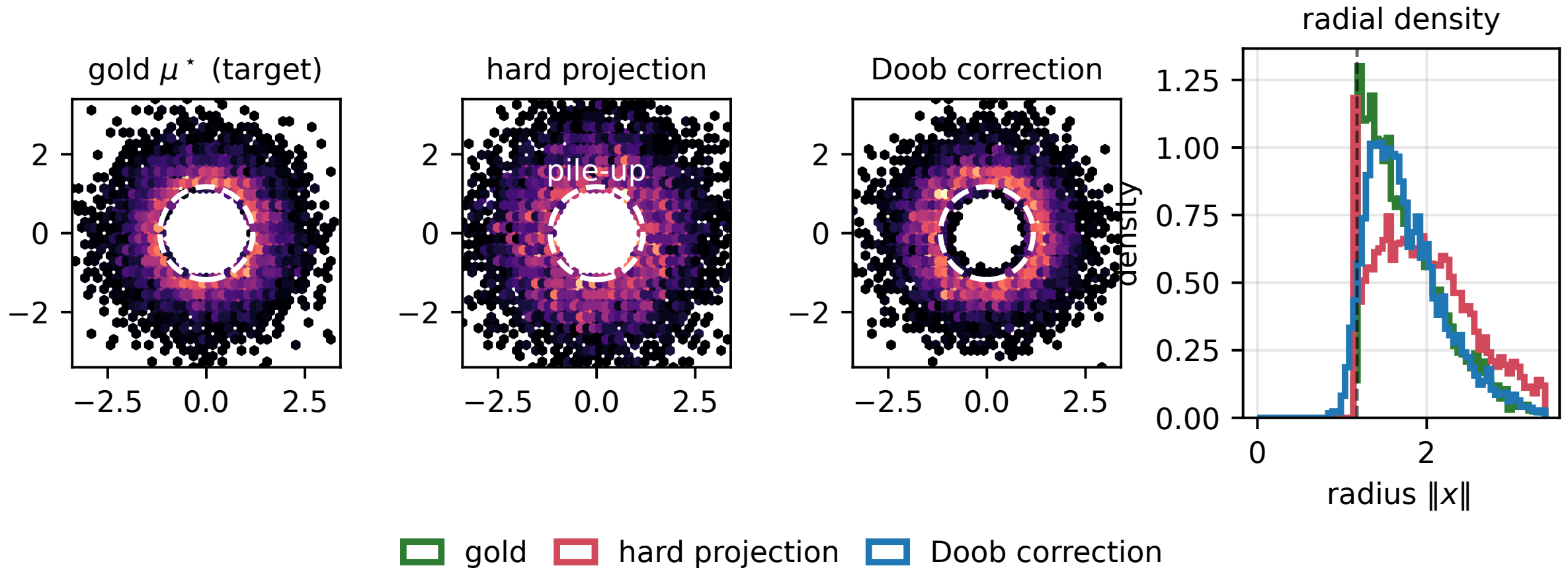


Figure S11: Two dimensional outside the disk constraint. The gold samples follow the conditioned law. Repeated hard projection piles probability near the boundary, while the approximate Doob correction reproduces the gold radial density.

## S5.12 Classifier guided ImageNet paths

The class guidance experiment uses 50 stochastic reverse steps and three ImageNet classes: golden retriever, otter, and lesser panda, with class indices 207, 360, and 387. We evaluate eight shared initial noise seeds per class, giving 24 paths for each schedule. The four schedules are no guidance, unit classifier guidance, strong guidance with scale two at every step, and late guidance with scale two only in the second half of the reverse path. Every schedule uses the same base reverse means, learned covariances, and initial noise distribution.

Let $K_t^w$ denote the Gaussian transition whose mean is $m_t + \Sigma_t w_t \nabla \log p_\phi(y \mid x_t, t)$ and whose covariance is $\Sigma_t$. The Gaussian relative entropy formula and the chain rule give

$$
\begin{aligned}
D(P^w \| P^1) &= \frac{1}{2} \mathbb{E}_{P^w} \sum_t (w_t - 1)^2 g_t^\top \Sigma_t g_t, \\
g_t &= \nabla \log p_\phi(y \mid x_t, t).
\end{aligned}
$$

We estimate this expectation by the 24 sampled paths. This is the exact path relative entropy between the two implemented discrete Markov chains up to Monte Carlo error. It is not the own endpoint bridge defect from the main theorem because the learned classifier is not assumed to be the exact harmonic potential and the schedules need not induce the same terminal marginal.

The paired late minus unit difference is $-0.006$ for target probability with a normal 95 percent interval from $-0.166$ to $0.155$. For Top 1 accuracy it is $-0.042$ with an interval from $-0.291$ to $0.208$. Thus these terminal summaries do not separate the two schedules at this sample size, while their path relative entropy is large by construction. Strong guidance improves terminal classification but also moves away from the unit guidance path law. This is a tradeoff, not evidence that unit guidance is an exact bridge under the learned classifier.

| Schedule | probability | Top 1 | path KL |
| --- | --- | --- | --- |
| No guidance | $0.0002 \pm 0.0001$ | $0.000 \pm 0.000$ | $10.70 \pm 0.85$ |
| Unit guidance | $0.219 \pm 0.063$ | $0.292 \pm 0.095$ | $0.00 \pm 0.00$ |
| Strong guidance | $0.525 \pm 0.075$ | $0.708 \pm 0.095$ | $5.66 \pm 0.91$ |
| Late guidance | $0.213 \pm 0.064$ | $0.250 \pm 0.090$ | $8.51 \pm 0.56$ |

Table S8: Classifier guided ImageNet path experiment. Values are means and standard errors over 24 paths. The last column is relative entropy to unit guidance.

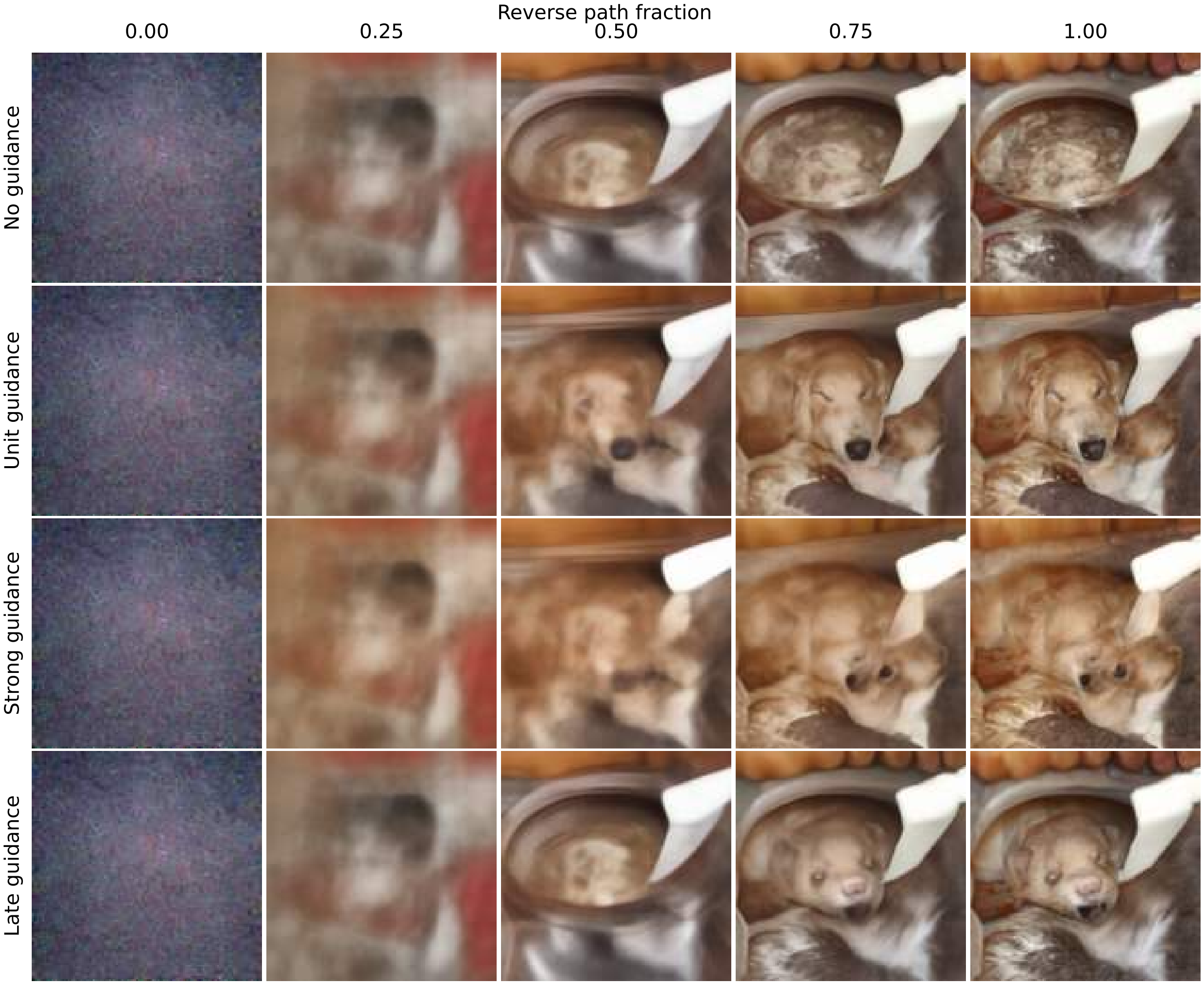


Figure S12: Reverse trajectories from the same initial noise for a golden retriever target. Guidance schedules are identical at the starting distribution but produce visibly different intermediate and terminal states. Late guidance follows the unguided path until the second half, then makes a sharp semantic change.

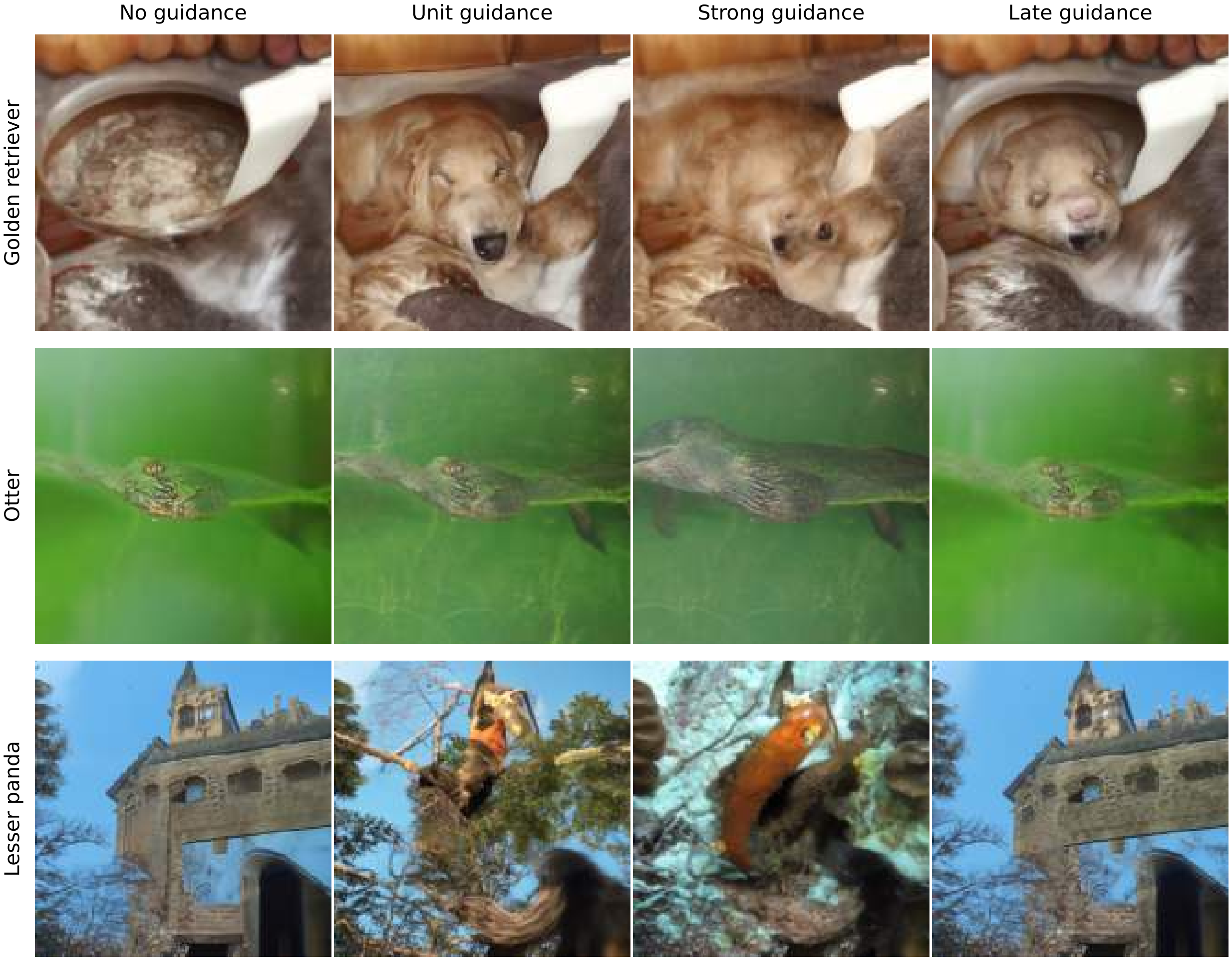


Figure S13: Classifier guided samples for three ImageNet classes with shared initial noise within each row. Unit and strong guidance usually realize the target class, whereas late guidance can retain the unguided semantic content despite a similar aggregate terminal confidence to unit guidance.

### S5.13 Diffusion inverse problems

We use a pretrained denoising diffusion model on CelebA HQ images at resolution $256$. The affine experiments use $100$ deterministic steps. The phase experiment uses a separate common sampler protocol with $1000$ stochastic DDPM steps for every correction. At each step we predict the clean image by the Tweedie formula. Ground truth images are drawn from the model itself with seed 2027, so they are in distribution, then degraded to form the measurement. Every correction within a task receives the same observation, initial noise, and sampler. The affine experiments use 80 ground truth images and the phase experiment uses 32. The operators are: inpainting with a centered square mask covering forty percent of the image; super resolution by average pooling with factor four; and phase retrieval with an orthonormal coded Fourier magnitude $y = |\mathrm{fft}(d \odot x)|$ for a fixed random sign mask $d$. The corrections are: the base sampler with no correction; hard projection, which is exact replacement for inpainting, the minimum norm affine projection for super resolution, and magnitude replacement for phase retrieval; a relaxed projection that takes a partial step toward the projection; and posterior sampling guidance, which adds the gradient of the measurement residual. The relaxation coefficient is $0.5$. For an affine operator $H$ and current clean prediction $z$, the two projection updates are

$$
\begin{aligned}
z_{\mathrm{hard}} &= z + H^{\dagger}(y - Hz), \\
z_{\mathrm{relaxed}} &= z + 0.5H^{\dagger}(y - Hz).
\end{aligned}
$$

Inpainting implements $H^{\dagger}$ by exact replacement on observed pixels. Super resolution uses the minimum norm correction obtained by repeating the low resolution residual over each four by four block. For phase retrieval, hard projection replaces the Fourier magnitude while retaining the current phase, and relaxed projection interpolates toward this update. The phase DPS rerun follows the released stochastic update. It first samples the reverse transition and then applies

$$x_{t-1} \leftarrow x_{t-1} - s\nabla_{x_t} \|H\hat{x}_0(x_t) - y\|_2.$$

On eight disjoint prior samples with seed 7027, steps $\{250, 500, 1000\}$ and strengths $\{0.40, 0.60, 0.80, 1.00, 1.20\}$ are evaluated before the 32 sample test. We select $1000$ steps and $s = 0.60$ at the held out fidelity and consistency knee. These formulas make the comparison an intervention study on one fixed prior rather than a comparison of separately trained inverse solvers.

We report reconstruction fidelity as PSNR and as LPIPS against the ground truth, where the LPIPS uses an AlexNet backbone, and we report diversity as the standard deviation across four resamples in the unknown region, averaged over eight measurements for each affine task and four for phase retrieval. FID is computed from the same 80 generated and ground truth images and is used only as a comparative diagnostic at this sample size. Every reported image metric is from one fixed seed run. The relative residual is $\|H\hat{x} - y\|_2/(\|y\|_2 + 10^{-8})$ for the affine problems and uses the same normalization after the magnitude operator for phase retrieval. Correction energy is not included in Table S10 because an update norm is parameterization dependent and is not the path defect of the main theorem.

| Sweep | setting | $n$ | PSNR ↑ | residual ↓ |
| --- | --- | --- | --- | --- |
| Steps at $s = 0.80$ | 250 | 8 | 23.70 | 0.105 |
| | 500 | 8 | 26.39 | 0.068 |
| | 1000 | 8 | **37.17** | **0.041** |
| Strength at 1000 steps | 0.40 | 8 | 33.96 | 0.062 |
| | **0.60** | 8 | **36.18** | 0.048 |
| | 0.80 | 8 | 33.93 | 0.043 |
| | 1.00 | 8 | 35.25 | 0.033 |
| | 1.20 | 8 | 26.63 | **0.029** |

Table S9: Held out phase DPS calibration. More steps improve both criteria. Increasing strength reduces the measurement residual, but excessive correction degrades reconstruction fidelity. We select $s = 0.60$ before testing.

| Problem | method | PSNR $\uparrow$ | LPIPS $\downarrow$ | FID $\downarrow$ | diversity | residual $\downarrow$ |
| --- | --- | --- | --- | --- | --- | --- |
| Inpainting, convex | base (2020) | 10.52 | 0.554 | 76.98 | 0.317 | 1.240 |
| | hard proj. (2024) | 27.90 | 0.047 | 19.65 | 0.173 | **0.000** |
| | relaxed proj. (2024) | 28.10 | **0.043** | **18.30** | 0.168 | 0.005 |
| | DPS (2023) | **30.64** | 0.058 | 29.33 | 0.100 | 0.038 |
| Super resolution, convex | base (2020) | 10.52 | 0.554 | 76.98 | 0.419 | 1.217 |
| | hard proj. (2024) | 29.34 | 0.134 | 40.98 | 0.047 | **0.000** |
| | relaxed proj. (2024) | 29.70 | **0.113** | **38.29** | 0.044 | 0.003 |
| | DPS (2023) | **30.39** | 0.151 | 55.27 | 0.033 | 0.049 |
| Phase retrieval, nonconvex | hard proj. (2024) | **33.41** | 0.269 | – | 0.261 | **0.009** |
| | relaxed proj. (2024) | 19.28 | 0.664 | – | 0.291 | 0.051 |
| | DPS (2023) | 27.64 | **0.213** | – | 0.087 | 0.047 |

Table S10: Full diffusion inverse problem table on a pretrained CelebA-HQ model at resolution 256. PSNR is point fidelity, LPIPS is perceptual fidelity, FID is distributional fidelity on the convex problems, diversity is the standard deviation across samples in the unknown region, and residual is the relative measurement error. The base sampler ignores the measurement and is a lower reference for the two affine tasks. Phase retrieval uses the separately calibrated common 1000 step stochastic protocol in Table S9.

The phase rows expose a metric dependent ordering under one common sampler. Hard projection has the best PSNR and residual, DPS has the best LPIPS and substantially lower posterior diversity, and the fixed relaxed update is poor on both reconstruction metrics. Figure S17 makes the distinction visible. In the third case hard projection reaches a small residual but introduces a large structured artifact, whereas DPS preserves the face with a larger measurement residual. Thus consistency alone does not determine perceptual fidelity.

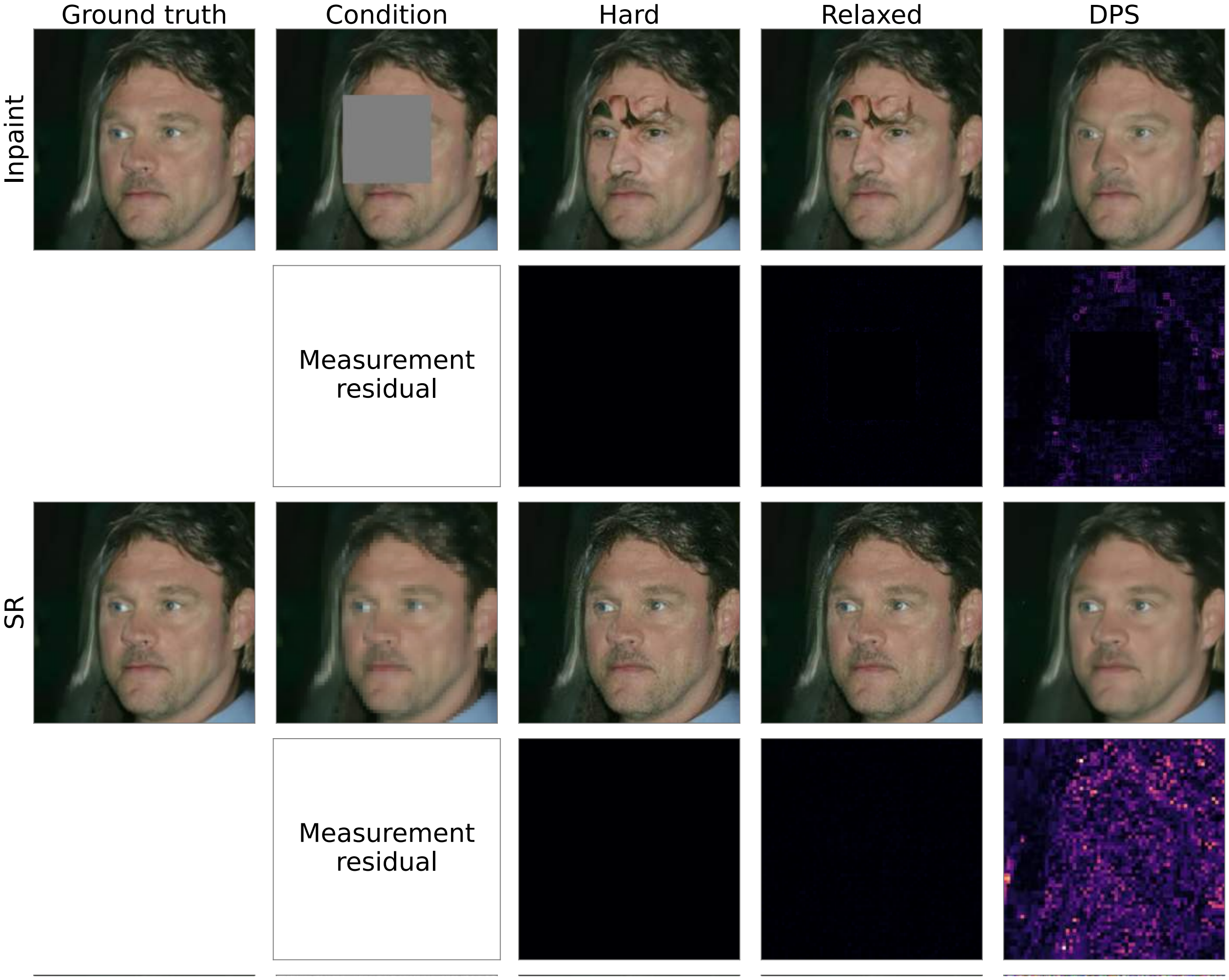


Figure S14: Qualitative reconstructions for the two affine CelebA HQ tasks. Columns are the ground truth, the measurement, hard projection, relaxed projection, and posterior sampling guidance. Residual maps use one common scale within each task. The separately calibrated phase experiment is shown in Figure S17.

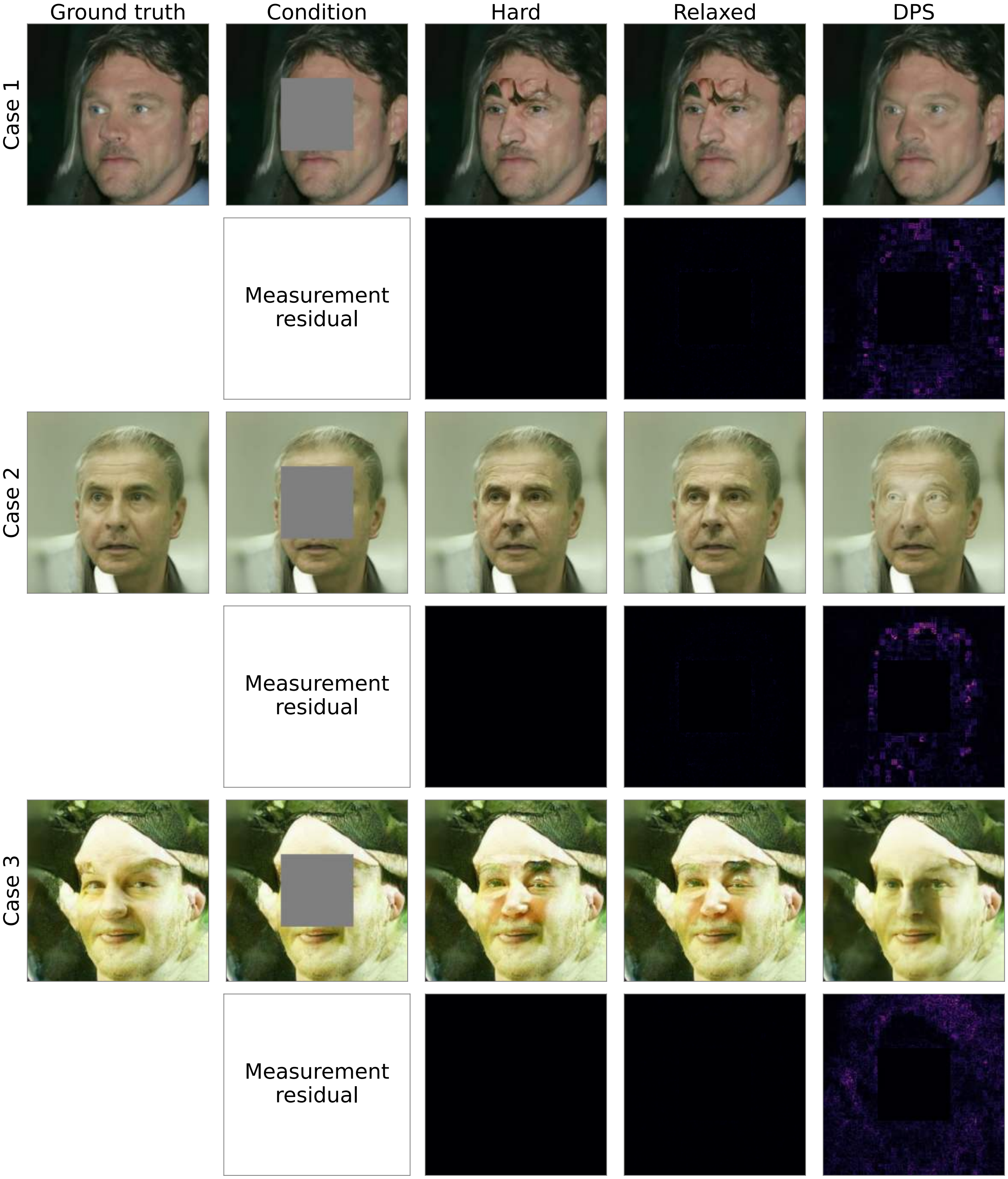


Figure S15: Expanded fixed seed diagnostic for inpainting with three ground truth images. Columns are the condition and the three corrections used in Table S10. Residual maps share a scale within each case. Exact consistency does not determine perceptual quality.

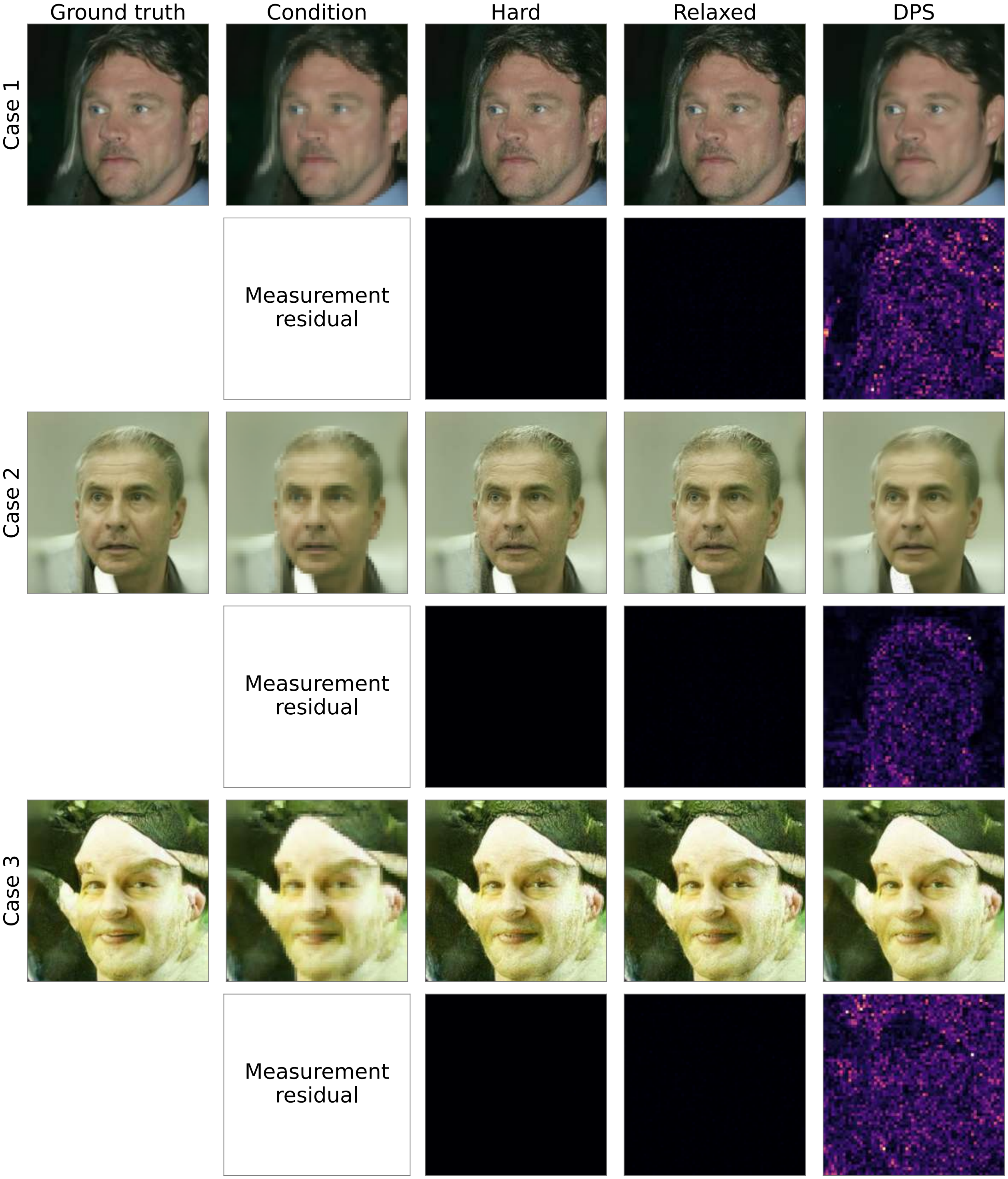


Figure S16: Expanded fixed seed diagnostic for super resolution. Hard and relaxed projection leave small residuals, while DPS attains higher point fidelity with a larger residual and lower posterior diversity.

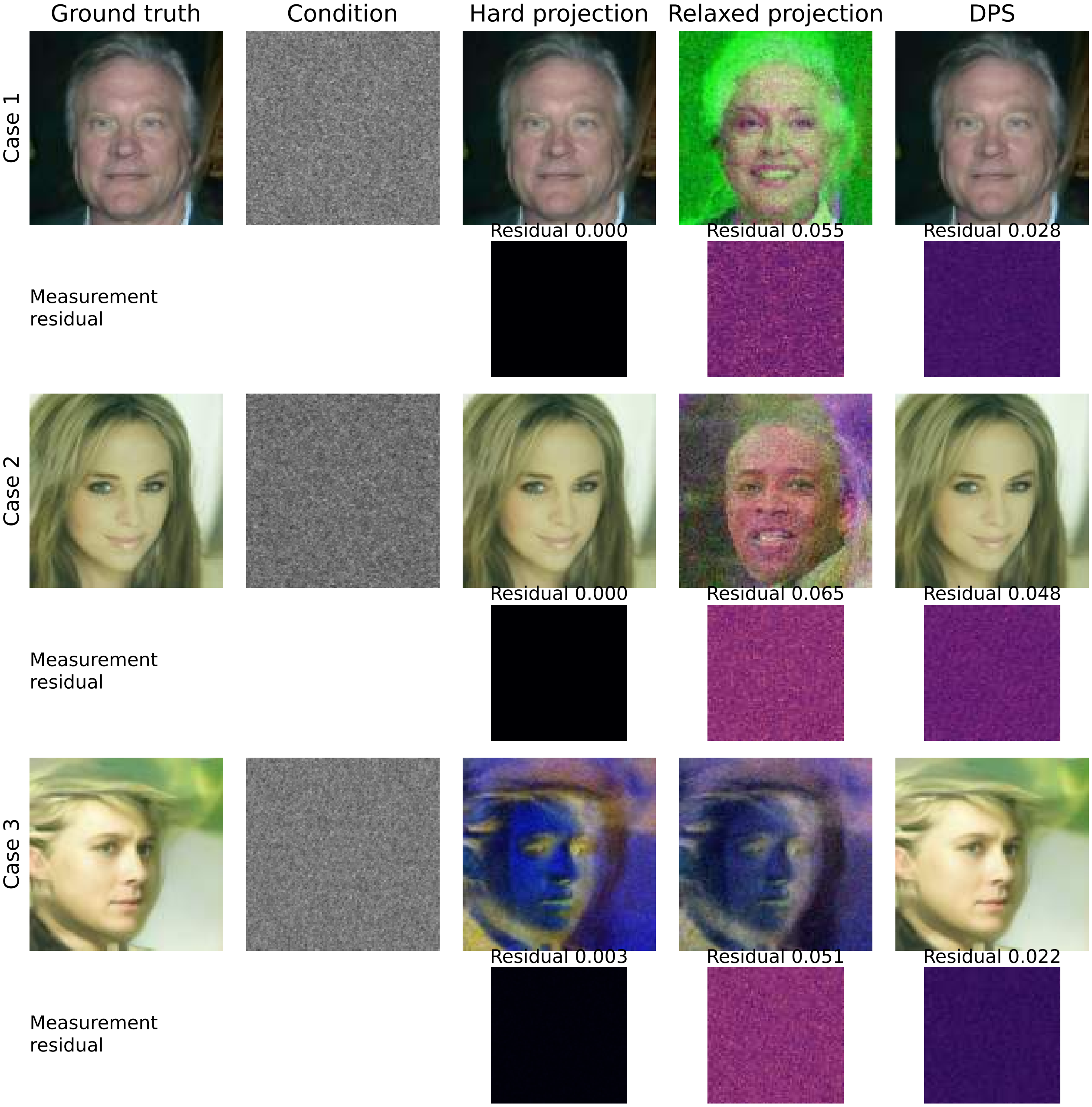


Figure S17: Expanded fixed seed diagnostic for phase retrieval under the shared 1000 step stochastic sampler. Columns show the ground truth, Fourier magnitude condition, and three corrections. Residual maps share a scale within each case and report the relative measurement residual.

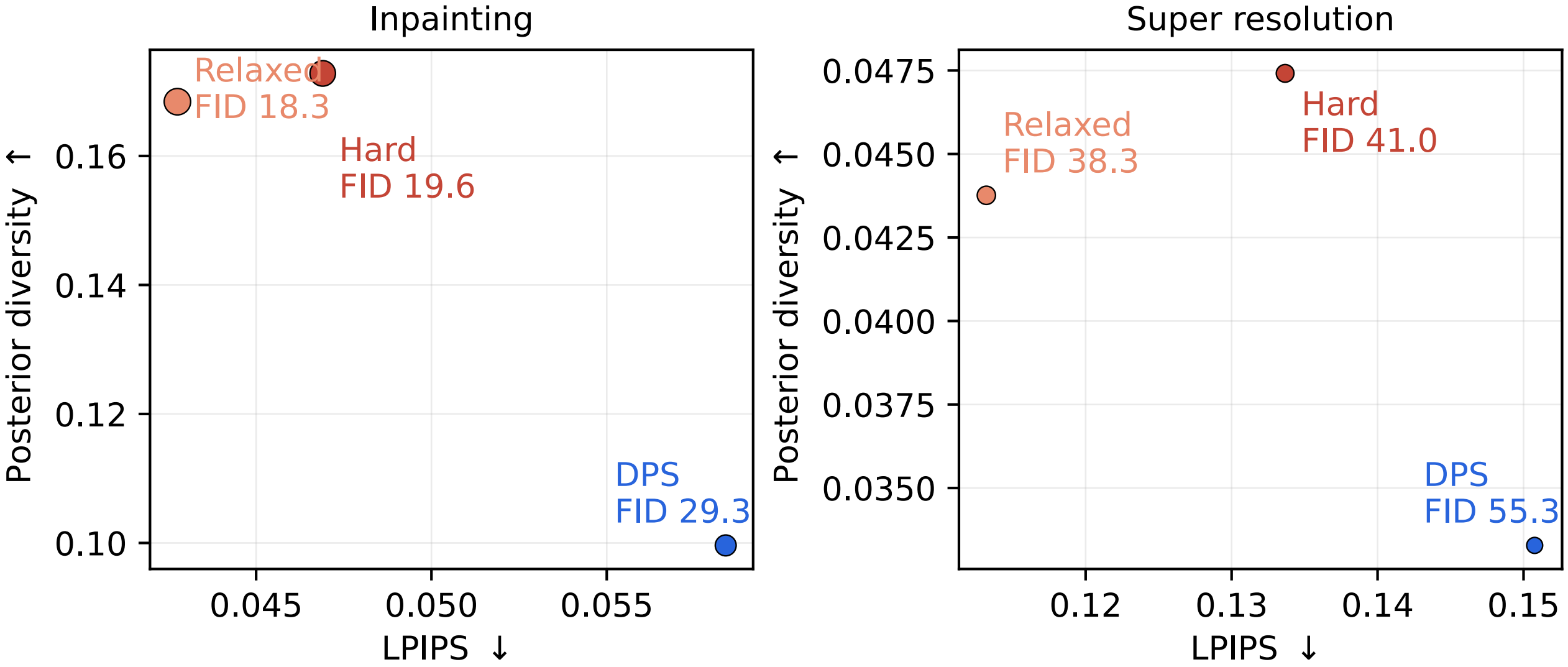


Figure S18: Fidelity against diversity on the convex inverse problems, with bubble area inversely proportional to FID. On both inpainting and super resolution the projection based corrections occupy the high diversity, low FID region, while posterior sampling guidance moves to high point fidelity at the cost of diversity and FID. No single method dominates the plane.

### S5.14 ImageNet nontext constraints

We repeat the two affine inverse problems with the official unconditional ImageNet 256 ADM prior (Dhariwal and Nichol 2021). To isolate correction behavior from dataset shift, the 32 ground truth images are drawn from the fixed prior with seed 2027 and then degraded. They are controlled in distribution prior samples, not ImageNet validation images. Center inpainting hides forty percent of each image, and super resolution uses average pooling with factor four. Every method receives the same observation and initial noise and uses 1000 stochastic DDPM reverse steps. Hard projection (Christopher, Baek, and Fioretto 2024) and relaxed projection use the same definitions as in the CelebA HQ experiment, with relaxation coefficient $0.5$. Following the released DPS sampler (Chung et al. 2023), each step first samples the unconditional reverse transition, predicts the clean state, differentiates the norm of its measurement residual with respect to the current noisy state, and applies the resulting guidance to the sampled transition. The released strengths $0.5$ for inpainting and $0.3$ for super resolution provide calibration anchors. On eight disjoint prior samples with seed 7027, we evaluate inpainting strengths $\{0.25, 0.35, 0.50, 0.65\}$ and super resolution strengths from $0.30$ to $1.50$. We select $0.35$ and $1.50$ at the held out fidelity and consistency knees, then evaluate once on the 32 test samples. The larger super resolution strength reflects our noiseless average pooling observation rather than the noisy observation used by the released DPS task configuration.

| Task | method | PSNR ↑ | LPIPS ↓ | resid. ↓ |
| --- | --- | --- | --- | --- |
| Inpainting | hard proj. (2024) | 20.60 | **0.140** | **0.0000** |
| | relaxed proj. (2024) | 20.29 | 0.150 | 0.0158 |
| | DPS (2023) | **21.74** | 0.363 | 0.1745 |
| Super resolution | hard proj. (2024) | 24.39 | **0.233** | **0.0002** |
| | relaxed proj. (2024) | 24.93 | 0.269 | 0.0079 |
| | DPS (2023) | **26.30** | 0.253 | 0.0439 |

Table S11: ImageNet 256 ADM prior inverse problems over 32 fixed samples. The experiment is a controlled extension across a second image prior.

Table S11 yields no universal endpoint ranking under the second image prior. DPS gives the best average PSNR on both tasks. Hard projection gives the best LPIPS and exact or nearly exact measurement consistency, while relaxed projection occupies an intermediate point. Thus a correction favored by point fidelity need not be favored by perceptual fidelity or constraint consistency, even when the sampler, observations, initial noise, and test set are controlled. These results distinguish endpoint properties; they complement the trajectory diagnostics that assess bridge optimality.

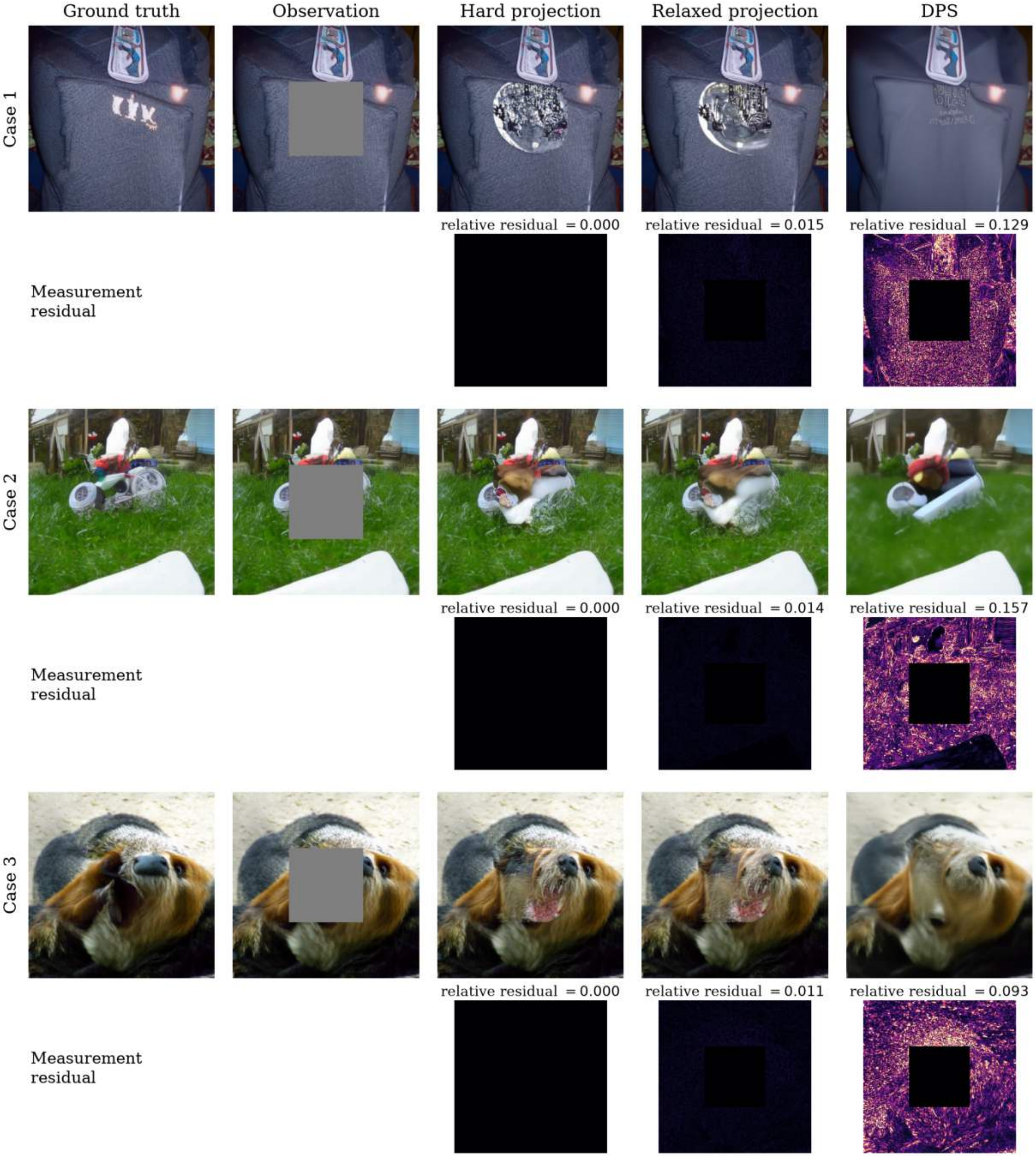


Figure S19: ImageNet prior center inpainting under the shared 1000 step stochastic sampler. Columns show the ground truth, observed condition, and three corrections. Residual maps share a display scale within each case and report the relative measurement residual. Hard and relaxed projection preserve the observation more closely, whereas DPS gives the best average PSNR while changing more observed content.

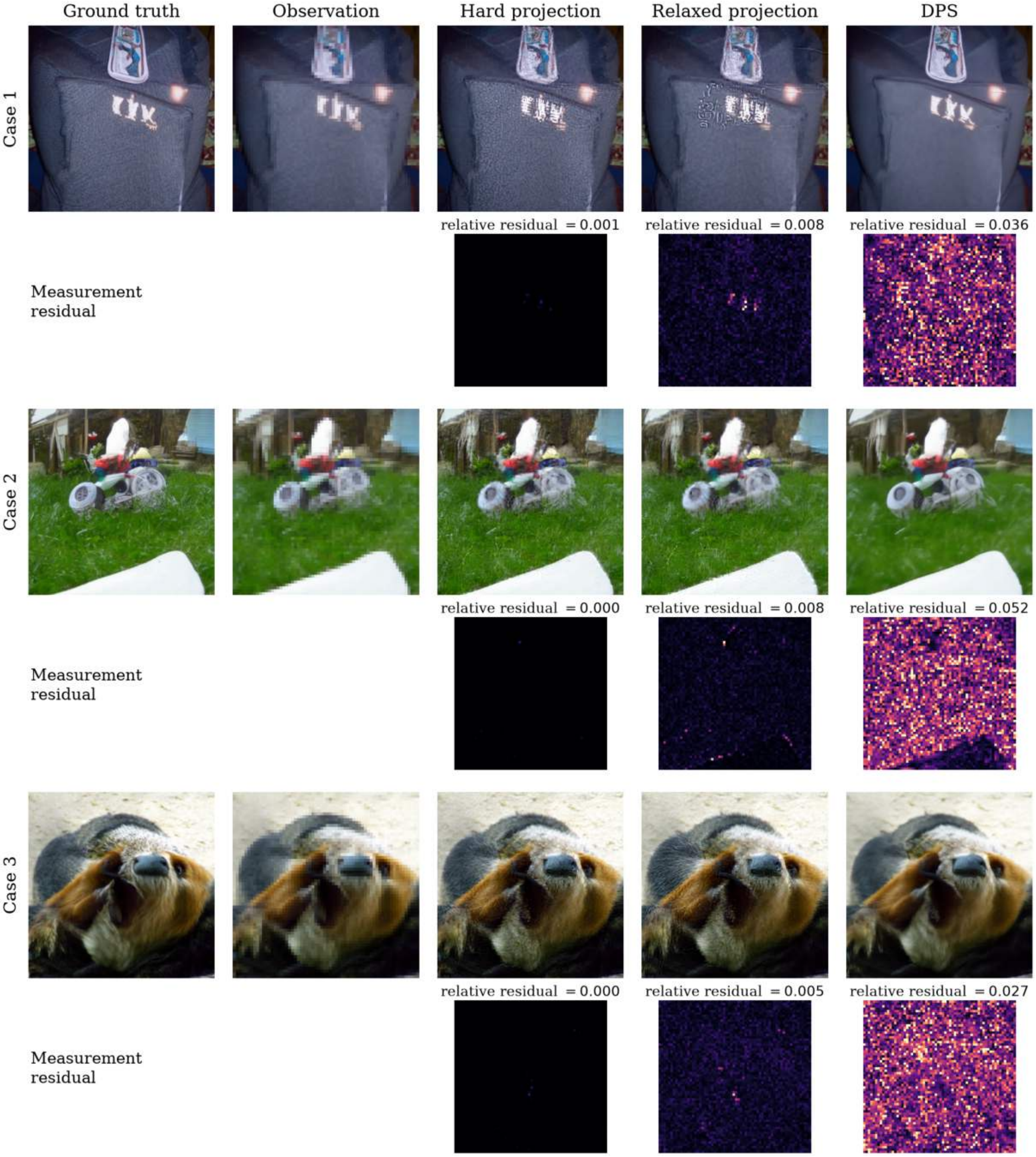


Figure S20: ImageNet prior super resolution with the same layout as Figure S19. DPS gives the best average PSNR, hard projection gives the best LPIPS and measurement consistency, and the residual maps make their different operating points visible.

# S6 PIE Bench Endpoint Stress Test

We evaluate all 700 PIE Bench edits at resolution $512$. The candidates are h Edit with Prompt to Prompt, Edit Friendly with Prompt to Prompt, PnP Inversion with Prompt to Prompt, and LEDITS++ (Hertz et al. 2023). The first three use their released Stable Diffusion 1.4 settings with 50 steps (Rombach et al. 2022). We rerun LEDITS++ with the same Stable Diffusion 1.4 backbone, 50 inversion steps, source guidance $3.5$, edit guidance $10.0$, skip ratio $0.1$, and edit threshold $0.75$. LEDITS++ uses seed $1234 + i$ for image index $i$. Each method produces exactly 700 images.

We use the six metrics released with h Edit: target CLIP similarity, Local CLIP direction agreement, DINO structure distance, LPIPS on the unedited region, SSIM on the unedited region, and PSNR on the unedited region. Target CLIP, Local CLIP, and DINO are defined on all 700 images. The PIE masks for 144 global edits cover the full image and therefore have no unedited complement. Following the metric definition, LPIPS, SSIM, and PSNR on the unedited region are reported on the remaining 556 images, with the same valid set for every method. The released metric models are constructed once per process, and the Local CLIP text direction cache is keyed by the source and target prompt pair rather than reused across different prompts. These implementation changes remove redundant model loading and cross prompt state without changing a metric formula. The official PIE mask is retained for metric evaluation. For the terminal proxy only, its artificial one pixel image frame is removed before constructing the exterior ring.

For an image scaled to $[0, 1]$, define the channel averaged change $d_m(p) = \|x_m(p) - x_0(p)\|_1/3$. The terminal proxy uses

$$
\begin{aligned}
I_m &= \mathrm{mean}_{p \in M}\, d_m(p), \quad O_m = \mathrm{mean}_{p \notin M}\, d_m(p), \\
B_m &= \mathrm{mean}_{p \in G}\, d_m(p).
\end{aligned}
$$

where $G$ is the exterior ring formed by five iterations of four neighbor binary dilation after removing the artificial image frame from $M$. It keeps candidates with $I_m \geq \eta \max_j I_j$ and minimizes $O_m + \alpha B_m$, with $\eta = 0.35$ and $\alpha = 0.6$. Equal scores are resolved by larger $I_m$ and then by the input candidate order. The constants are fixed before metric evaluation. The selected outputs consist of 421 h Edit, 141 Edit Friendly, 78 PnP Inversion, and 60 LEDITS++ images.

| Metric | best fixed | $n$ | proxy gain | lower 95 percent | upper 95 percent |
|---|---|---|---|---|---|
| Target CLIP | LEDITS++ (2024) | 700 | $-0.0084$ | $-0.0112$ | $-0.0055$ |
| Local CLIP | h Edit (2025) | 700 | $-0.0111$ | $-0.0179$ | $-0.0059$ |
| DINO times 100 | h Edit (2025) | 700 | $-0.1251$ | $-0.2793$ | $0.0308$ |
| LPIPS times 100 | h Edit (2025) | 556 | $-0.5198$ | $-0.8239$ | $-0.2486$ |
| SSIM times 10 | h Edit (2025) | 556 | $-0.0556$ | $-0.0846$ | $-0.0279$ |
| PSNR | h Edit (2025) | 556 | $-0.3053$ | $-0.5733$ | $-0.0591$ |

Table S12: Paired comparison of the terminal proxy with the best fixed method for each PIE metric. Gain is signed so that positive is better. The best fixed method is reselected within each of 10000 bootstrap replicates. Bonferroni intervals give 95 percent simultaneous coverage over six metrics. Five intervals are below zero and the DINO interval includes zero.

| $\eta$ | mean rank | CLIP | LPIPS | h Edit (2025) | EF (2024) | PnP (2024) | LEDITS++ (2024) | $\alpha$ | mean rank |
|---|---|---|---|---|---|---|---|---|---|
| 0.00 | 1.872 | 0.255 | 5.152 | 467 | 120 | 76 | 37 | 0.0 | 1.910 |
| 0.35 | 1.940 | 0.256 | 5.617 | 421 | 141 | 78 | 60 | 0.3 | 1.908 |
| 0.60 | 2.218 | 0.261 | 7.175 | 256 | 162 | 126 | 156 | 0.6 | 1.940 |
| 0.80 | 2.607 | 0.263 | 9.167 | 131 | 118 | 131 | 320 | 1.0 | 1.957 |
| 1.00 | 2.929 | 0.264 | 10.963 | 64 | 78 | 106 | 452 | 2.0 | 1.971 |

Table S13: Sensitivity of the terminal proxy. The mean rank averages per image ranks over the metrics defined for that image. The best fixed method, h Edit, has mean rank $1.816$. No threshold or boundary weight in the sweep improves on it.

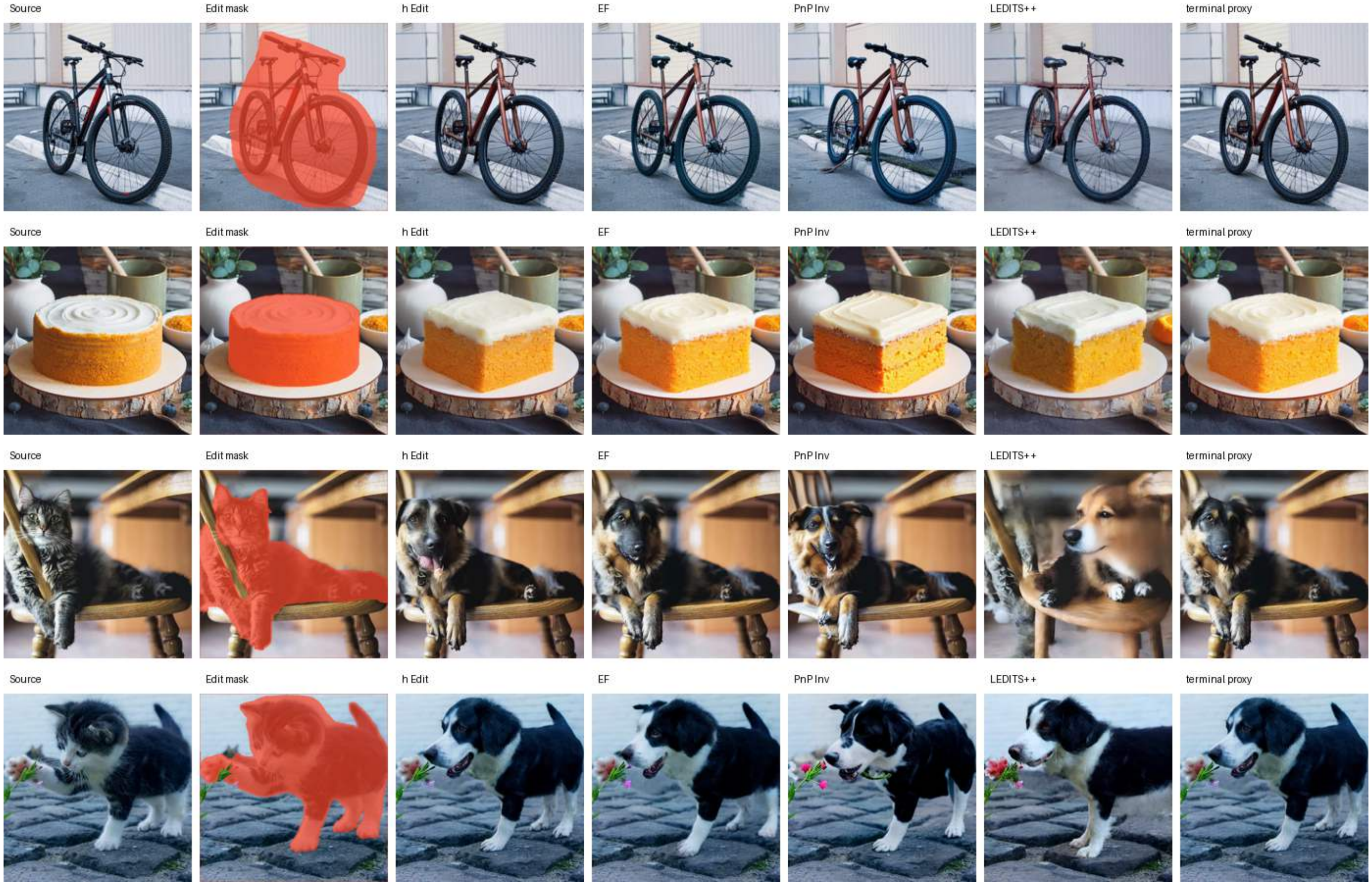


Figure S21: Representative PIE Bench outputs. The edit mask is overlaid in red. The terminal proxy often returns h Edit because it has the smallest average change outside the annotated region. The examples illustrate why this choice preserves content but does not guarantee the strongest semantic edit or the smallest path defect.

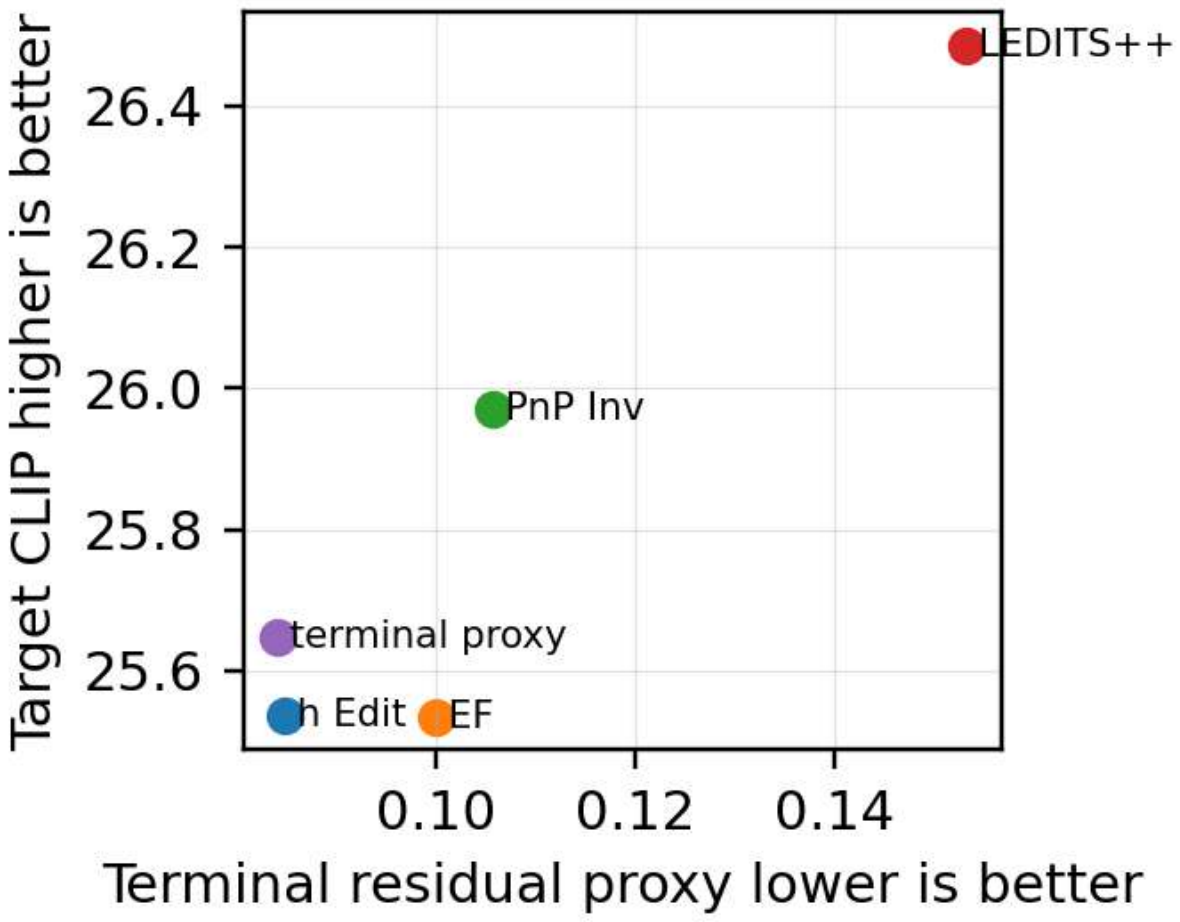


Figure S22: Target CLIP against the mean terminal residual proxy. A lower proxy does not imply stronger semantic editing. The selected mixture remains between h Edit and the more aggressive fixed editors.


\pdfoutline goto page 1 {/Fit} count 1 {Paper}
\pdfoutline goto page 8 {/Fit} {Acknowledgments and References}
\pdfoutline goto page 10 {/Fit} count 7 {Technical Supplement}
\pdfoutline goto page 10 {/Fit} {S1 Unified Variational Setting}
\pdfoutline goto page 10 {/Fit} {S2 Proofs of the Unified Results}
\pdfoutline goto page 14 {/Fit} {S3 Projection as a Positive Noise Special Case}
\pdfoutline goto page 18 {/Fit} {S4 Potential Theory Details}
\pdfoutline goto page 18 {/Fit} {S5 Experimental Details}
\pdfoutline goto page 44 {/Fit} {S6 PIE Bench Endpoint Stress Test}
\pdfoutline goto page 47 {/Fit} {Supplement References}
\end{document}